%% file: main.tex
\documentclass[11pt,a4paper]{article}
\usepackage[a4paper,margin=2.5cm]{geometry}
\usepackage{graphicx}
\usepackage{authblk}
\usepackage{amsmath}
\usepackage{amssymb}
\usepackage{booktabs}
\usepackage{array}
\usepackage{float}
\usepackage[section,above]{placeins}
\usepackage{subcaption}
\usepackage[round]{natbib}
\newif\ifreview
\reviewfalse
\ifreview\usepackage{lineno}\fi
\usepackage[hidelinks,hyperfootnotes=false]{hyperref}

\graphicspath{{figures/}}

\newcommand{\softsep}[1]{\addlinespace[0.6em]}

\title{Synthetic-to-real machine learning enables retrieval of forest leaf area index from UAV LiDAR}

\author[1,2]{Tom~Jaksztat\thanks{Corresponding author: tom.jaksztat@gmx.de}}
\author[2]{Maximilian~Sperlich}
\author[1]{Matthias~Gassilloud}
\author[4,5]{Hannah~Weiser}
\author[4,5]{Bernhard~Höfle}
\author[2]{Simon~Lotz}
\author[1]{Salim~Soltani}
\author[1]{Anna~Göritz}
\author[3]{Julian~Frey}
\author[3,6,7]{Thomas~Seifert}
\author[1,6]{Teja~Kattenborn}

\affil[1]{Chair of Sensor-based Geoinformatics, University of Freiburg, Tennenbacher Str.~4, 79106~Freiburg,~Germany}
\affil[2]{XR Future Forests Lab, University of Freiburg, Tennenbacher Str.~4, 79106~Freiburg,~Germany}
\affil[3]{Chair of Forest Growth and Dendroecology, University of Freiburg, Tennenbacher Str.~4, 79106~Freiburg,~Germany}
\affil[4]{3DGeo Research Group, Institute of Geography, Heidelberg University, Im Neuenheimer Feld~368, 69120~Heidelberg,~Germany}
\affil[5]{Interdisciplinary Center for Scientific Computing (IWR), Heidelberg University, Im Neuenheimer Feld~205, 69120~Heidelberg,~Germany}
\affil[6]{DFG Excellence Cluster EXC 3127 Future Forests, University of Freiburg, Stadtstr.~5, 79104~Freiburg,~Germany}
\affil[7]{Department of Forest and Wood Science, Stellenbosch University, Private Bag X1, Matieland~7602,~South~Africa}

\date{}

\begin{document}

\maketitle
\ifreview
\linenumbers
\fi

\begin{abstract}
\input{sections/abstract}

\end{abstract}

\clearpage
\input{sections/introduction}
\input{sections/methods}
\input{sections/results}
\input{sections/discussion}
\input{sections/conclusion}

\input{sections/appendix}

\input{sections/backmatter}

\bibliographystyle{elsarticle-harv}
\bibliography{references}

\end{document}

%% file: sections/abstract.tex
Leaf area index (LAI) is a key input for modeling radiative transfer through forest canopies and ecosystem processes such as photosynthesis and transpiration.
However, LAI and its vertical profile cannot be measured directly in the field at stand scale.
With advances in procedural growth modeling, synthetic mesh models of trees are becoming more realistic and provide the opportunity to quantify the geometry of tree organs programmatically, including the leaf area.
Ray-tracing-based LiDAR simulators enable the use of such mesh models to acquire realistic, synthetic LiDAR data with known reference LAI.
Here we combine mesh models obtained from \textit{The Grove} with drone-like LiDAR simulations obtained with the laser scanning simulator \textit{HELIOS++} to generate paired LAI labels and point clouds.
We use these synthetic data to train machine learning models for direct LAI retrieval and compare them to a parametric gap-fraction baseline for discrete-return UAV LiDAR.
This comparison is based on real DJI Zenmuse~L2 LiDAR data against a long-term digital hemispherical photo reference in a mixed temperate forest.
Without calibration to field LAI, the best-performing machine learning model trained on synthetic data only outperforms the gap-fraction baseline ($R^2_{1:1}=0.77$ vs. $0.59$; $\mathrm{RMSE}_{1:1}=1.20$ vs. $1.60$ LAI units).
Calibration to local measurements increases the model performances, and the best trained model still outperforms the calibrated gap-fraction baseline ($R^2_\text{fit}=0.85$ vs. $0.65$; $\mathrm{RMSE}_\text{fit}=0.97$ vs. $1.48$ LAI units).
Our results indicate that synthetic data open up promising avenues for training transferable models for robust retrieval of LAI from LiDAR across biomes and sensing systems.

%% file: sections/introduction.tex
\section{Introduction}
\label{sec:intro}
The leaf area and its spatial distribution in tree canopies govern the exchange of radiation, water, and carbon between forest and atmosphere \citep{Law2001, Bonan2008, Stark2012, Sellers1997}.
The most commonly used measure of canopy foliage is the leaf area index (LAI), defined as the one-sided leaf area per unit ground area for flat leaves, or equivalently half the total intercepting area for non-flat elements such as conifer needles \citep{Chen1992}.
LAI is widely used to quantify and assess phenology \citep{Verger2016, Keenan2014}, ecosystem functioning \citep{Gower1999}, vitality \citep{Anderegg2019}, microclimate \citep{vonArx2013}, and radiative transfer and the differentiation of plant functional types \citep{Kattenborn2019, Kattenborn2019a, Jacquemoud2009}.
Accurate LAI over large areas is therefore needed as an input to ecosystem and land-surface models, yet it remains difficult to measure \citep{Breda2003, Tian2021}.

Several direct and indirect field methods exist to measure LAI \citep{Breda2003, Jonckheere2004}.
Direct methods are accurate but confined to small areas, because they require collecting leaves, by destructive harvesting or with litter traps, and determining their area from scans or from dry mass and specific leaf area \citep{Jonckheere2004, Breda2003}.
Litter collection is non-destructive, but it relies on an estimated source area of the litter \citep{Lotz2026}.
Furthermore, LAI measurement from litter yields the full leaf area only in deciduous stands, which shed all leaves annually, whereas evergreen species shed only part of their foliage \citep{Chen1997}.
Indirect optical methods such as hemispherical photography and gap-fraction sensors infer LAI from canopy transmittance under assumptions about the leaf angle distribution \citep{Kremer2026}, foliage clumping and woody material, properties that vary in space and time and are difficult to determine in structurally complex forests \citep{Weiss2004, Breda2003}.
Each optical measurement yields one value integrated over the canopy within the field of view of the instrument \citep{Jonckheere2004}.
None of these field methods therefore scales to large forest areas \citep{Jonckheere2004, Tian2021}.

Hence, LiDAR is increasingly used to estimate LAI over large areas \citep{Tian2021}, because it records the three-dimensional canopy structure directly \citep{Lefsky2002}.
Close-range LiDAR from terrestrial scanners and drones resolves that structure at sub-meter detail \citep{Hosoi2006, Gassilloud2026}, and repeated scans can track changes in canopy density within a stand \citep{Gassilloud2026}.
Parametric LAI retrieval from LiDAR, which inverts a model of light transmission through the canopy, has been approached in two ways: gap-fraction inversion and voxel-based contact frequency.
Gap-fraction inversions apply the Beer--Lambert law \citep{Nilson1971} to the fraction of pulses that penetrate the canopy and yield one area index per plot from airborne or UAV discrete-return data \citep{Morsdorf2006, Richardson2009, Zheng2009}.
Voxel-based contact-frequency methods estimate leaf area density per volume element and so resolve its vertical profile \citep{Hosoi2006, Beland2011, Li2017, Nguyen2022}.
Developed for terrestrial scans and since extended to airborne data \citep{Oshio2015, Vincent2017}, they depend on voxel size and occlusion \citep{Beland2014, Grau2017, Soma2021, Nguyen2022}.
Gap-fraction and contact-frequency retrievals have thus been demonstrated with terrestrial, UAV, and airborne LiDAR.

Despite various advances, parametric LAI retrieval from LiDAR faces several challenges.
Like the optical field methods, gap-fraction inversions and contact-frequency methods infer area from interception, so the quantity they return is not LAI by definition.
It is a \emph{plant} area index (PAI), because the measurement cannot identify an intercepting surface as leaf or wood \citep{Breda2003, Weiss2004, Zhu2020, Zeng2026}.
It is also \emph{effective} wherever the inversion assumes randomly positioned foliage, because real canopies clump into shoots, branches and crowns \citep{Chen1995, Gower1999, Fang2021, Zeng2026}.
Converting it to LAI requires a woody-to-total area ratio and a clumping index \citep{Chen1996, Chen1997}, which the LiDAR measurement does not supply.
Both vary with tree species, forest type and season \citep{Zou2018, Wei2019}, so their uncertainty is a systematic limit of the retrieval.
The inversions further assume a known leaf angle distribution and that a laser pulse samples the canopy as light does, so that footprint, return detection and scan geometry do not bias the gap fraction.
Parametric LAI retrieval therefore routinely requires calibration against field LAI \citep{Morsdorf2006, Vincent2017, Tian2021} and is unlikely to generalize across vegetation types, scan patterns, and sensors \citep{Tian2021, Zeng2026}.

Machine learning offers a complementary way to retrieve LAI, by learning the relationship between LiDAR observations and measured canopy attributes from reference data.
This approach is well established in forest inventory and in empirical LAI retrieval, where regressors relate LiDAR-derived statistics, such as canopy height percentiles, return-density ratios, and cover measures, to attributes measured within the same ground area \citep{Naesset2002, Kunneke2014, Tian2021}.
Random forests, support vector machines, and neural networks have been used to estimate attributes such as stem volume, basal area, and biomass from these predictors \citep{Breiman2001, Latifi2010, Garcia-Gutierrez2015}.
Deep learning extends this framework by learning features directly from raw point clouds \citep{Qi2017a, Qi2017, Thomas2019}, supporting regression and forest inventory tasks directly from three-dimensional geometry \citep{Oehmcke2024, Xiang2024}.
Unlike parametric retrieval, machine learning models, whether based on LiDAR statistics or on raw point clouds, require no explicit leaf angle distribution, clumping factor, or woody fraction, but learn how canopy structure relates to the target variable within the conditions represented by their training data.
Their accuracy and transferability, therefore, depend on the quality, quantity, and diversity of representative training data.
For LAI, however, such data are scarce and of limited diversity, because their reference LAI comes from field methods that do not scale \citep{Tian2021, Kattenborn2021}.

Synthetic three-dimensional tree meshes can supply LAI labels without field measurement, because every leaf of a constructed geometry is modeled explicitly, so that the leaf area, and thus LAI, is known exactly.
Procedural growth models build such geometry from biologically inspired, algorithmic rules \citep{Prusinkiewicz1990, Weber1995, Runions2007, Palubicki2009, Stava2014}, and have been extended to whole ecosystems in which neighboring plants compete for light \citep{Makowski2019}.
Besides the total LAI per ground area, the same geometry can provide labels for the vertical LAI profile.
Representing such vertical profiles can be highly beneficial for modeling ecosystem processes or the radiative transfer of vegetation canopies \citep{Law2001, Naudts2015}.
Hence, synthetic mesh models may not only provide labels at unprecedented scale but also with unprecedented (vertical) representation.

Training machine learning models to estimate LAI requires not only LAI labels but also corresponding LiDAR point clouds, which can be simulated from the same tree meshes.
Unlike LAI labels, which can be calculated directly from the mesh geometry, LiDAR point clouds depend on sensor and platform characteristics and scanning protocols.
Virtual laser scanning therefore traces simulated pulses through the mesh forests and records the returns expected for a specified sensor and acquisition configuration.
Hence, the quality of the simulated LiDAR data as input for machine learning models depends on the nature of the tree meshes as well as on the scanner and simulation settings \citep{Weiser2021, Weiser2026}.
With virtual laser scanning of synthetic tree meshes, labeled training data for machine learning can be generated at a scale that field measurements cannot reach.

Processing chains that scan meshes in simulation to produce training data have already been built for point-cloud classification \citep{Esmoris2024}, individual-tree completion \citep{Bornand2024}, tree and tree-part segmentation \citep{She2026, Bryson2024}, and the regression of wood volume and aboveground biomass \citep{Pourdelan2026}.
For LAI, simulated scenes with known leaf area have served to evaluate voxel-based retrievals \citep{Grau2017, Soma2021}.
Machine learning models for LAI have been trained on simulated full-waveform LiDAR of temperate forest canopies and evaluated on real airborne waveforms after calibration to field LAI \citep{Bhatta2026}, and trained on simulated maize point clouds with transfer learning to measured data \citep{Li2026}.
\citet{Deng2026} paired 3D modeling with end-to-end deep regression for LAI, but simulated hemispherical images rather than point clouds.
None of these studies has tested whether machine learning models trained on simulated point clouds alone can retrieve forest LAI from real UAV LiDAR.

We train machine learning models on simulated point clouds only, to predict the total LAI and the vertical LAI profile, and test the predicted total LAI against field reference LAI on real UAV LiDAR acquisitions.
The synthetic training data are generated using a generic and parametric pipeline, applied here to different species compositions, stand structures and foliation levels.
With this variation, the models learn how canopy structure relates to LAI across a range of forest conditions.
We ask three questions in order:

\begin{enumerate}
  \item \textbf{Model performance on synthetic data:} how accurately do the models predict the LAI of held-out synthetic stands?
  \item \textbf{Model performance on real data:} how accurately do the models predict field reference LAI from real UAV LiDAR?
  \item \textbf{Model performance compared to parametric baseline:} do the learned models outperform the state-of-the-art parametric gap-fraction LAI retrieval from UAV LiDAR?
\end{enumerate}

%% file: sections/methods.tex
\section{Methods}

We train machine learning models on synthetic UAV LiDAR data, simulated with HELIOS++ from The Grove tree meshes of known leaf area (Section~\ref{sec:data}), to predict the vertical LAI profile and the total LAI.
The models learn either from hand-crafted height and density statistics or from the raw point cloud (Section~\ref{sec:models}).
We evaluate them on held-out synthetic stands and on real UAV LiDAR acquisitions, where they are compared with the gap-fraction baseline against field reference LAI, both uncalibrated and linearly calibrated to field references (Section~\ref{sec:eval}).

\subsection{Data}
\label{sec:data}

\subsubsection{Study area for real data: the ECOSENSE forest}
\label{sec:ecosense}

The model transfer from synthetic to real data is evaluated with a dataset acquired at the ECOSENSE research site (Figure~\ref{fig:ecosense-site}), a mixed temperate research forest in the Black Forest at about 521\,m a.s.l. in the South West of Germany \citep{Tesch2026}.
It is a mixed-species stand dominated by European beech (\textit{Fagus sylvatica}), interspersed with Douglas fir (\textit{Pseudotsuga menziesii}), Norway spruce (\textit{Picea abies}), English oak (\textit{Quercus robur}), European silver fir (\textit{Abies alba}), European larch (\textit{Larix decidua}), and Scots pine (\textit{Pinus sylvestris}) among other sporadic species such as silver birch (\textit{Betula pendula}) and sycamore maple (\textit{Acer pseudoplatanus}), with a median height of 28\,m and maximum height of 43\,m.
The heterogeneous canopy makes it a demanding transfer target since the synthetically trained models must generalize to a real, structurally diverse forest.

The ECOSENSE site was surveyed by UAV LiDAR with a DJI Zenmuse~L2 on a DJI Matrice~300 on $38$ dates between April 2024 and June 2026 \citep{Gassilloud2026}.
Each date comprised two flights, flown back to back with identical settings over two adjoining areas and merged into a single point cloud.
Each survey used the same acquisition geometry: 60\,m above ground, 5\,m/s horizontal speed, a non-repetitive scan pattern, and straight, roughly parallel flight lines spaced 13.68\,m apart.
The merged point cloud covers about 17\,ha with an average of $3{,}523$ returns per m$^2$ with $71$\,\% first returns.
The ECOSENSE data are used purely as a transfer and validation target, never as training data.

We combine two field methods for the reference LAI: litter traps, a direct method limited to the period of leaf fall, and digital hemispherical photographs, an indirect method that is quick to repeat at the same positions in every season \citep{Lotz2026}.
Litter traps were installed in autumn 2024 and emptied regularly through the leaf-fall season. 
At each emptying a digital hemispherical photograph (DHP) was taken over the trap, so that the paired litter-trap and DHP measurements establish the correspondence between the two. 
Using these results, we continued the DHP series until 2026 to retrieve a long-term LAI reference at the litter trap positions, hereafter referred to as reference positions.

Of the $24$ reference positions, $15$ lie under purely \emph{deciduous} canopy and $9$ under \emph{mixed/coniferous} canopy (Figure~\ref{fig:ecosense-site}b).
In the mixed/coniferous group the share of conifers, and the species, vary largely across the positions.
The correlation of DHP with the litter traps, and with it the DHP evaluation setting, i.e. the view zenith angle, was only determined below deciduous canopy, since litter traps can only recover the seasonal leaf fall of deciduous trees.
We apply that view zenith angle at the mixed/coniferous positions as well.

A single DHP can only provide a plant area index (PAI), which includes the woody parts of the trees.
Under deciduous canopy, the DHP time series of a position reaches a minimum PAI in each leaf-off season, which can be considered as the woody skeleton of the trees and is subtracted to retrieve LAI.
Under mixed/coniferous canopy no such leaf-off state exists, because the evergreen foliage does not fully senesce.
For these positions we therefore subtract the mean leaf-off minimum of the $15$ deciduous positions of the same season.
That mean is $0.34$ LAI units in 2024/25 and $0.58$ LAI units in 2025/26 (Appendix~\ref{app:leafoff}).
On average the minimum is $6$\,\% (2024/25) and $8$\,\% (2025/26) of the leaf-on maximum of the same position and season, so the offset is small compared with the leaf-on PAI.
Since the transfer to coniferous canopy is relevant for the model application, we accept the uncertainty of that assumption.

Two processing steps turn the continued DHP time series into the long-term harmonized DHP LAI (HDHP-LAI; Figure~\ref{fig:hdhp-series}).
First, the series is harmonized, because the camera exposure changed partway through it, from a fixed exposure time to automatic exposure, and exposure shifts the gap fraction estimated from the photographs \citep{Chianucci2022}.
Second, we subtract the leaf-off minimum of each season, as described above, and do \emph{not} rescale the series onto the litter-trap scale, so the litter traps enter HDHP-LAI only through the view zenith angle.
HDHP-LAI covers $25$ of the $38$ LiDAR acquisition dates, from September 2024 to April 2026, at all $24$ reference positions ($n=600$), whereas the paired litter-trap and DHP measurements of autumn 2024 give two short-term references on $4$ of these dates (Appendix~\ref{app:site-overview}).
We therefore evaluate the trained models and the gap-fraction baseline on real data against HDHP-LAI and report their results against the two short-term references in Appendix~\ref{app:tables-transfer}.

To describe the canopy state on the LiDAR acquisition dates, we group the $25$ dates by the mean HDHP-LAI of the $15$ deciduous positions into a High-LAI season (above $80$\,\% of its maximum, $8$ dates, approximately May to September), a Low-LAI season (below an LAI of $0.5$, $9$ dates, approximately mid-November to March) and LAI transition seasons in between ($8$ dates, approximately April and mid-October to mid-November).

\subsubsection{Synthetic training data}
\label{sec:synth}

\begin{figure}[htbp]
  \centering
  \includegraphics[width=\linewidth]{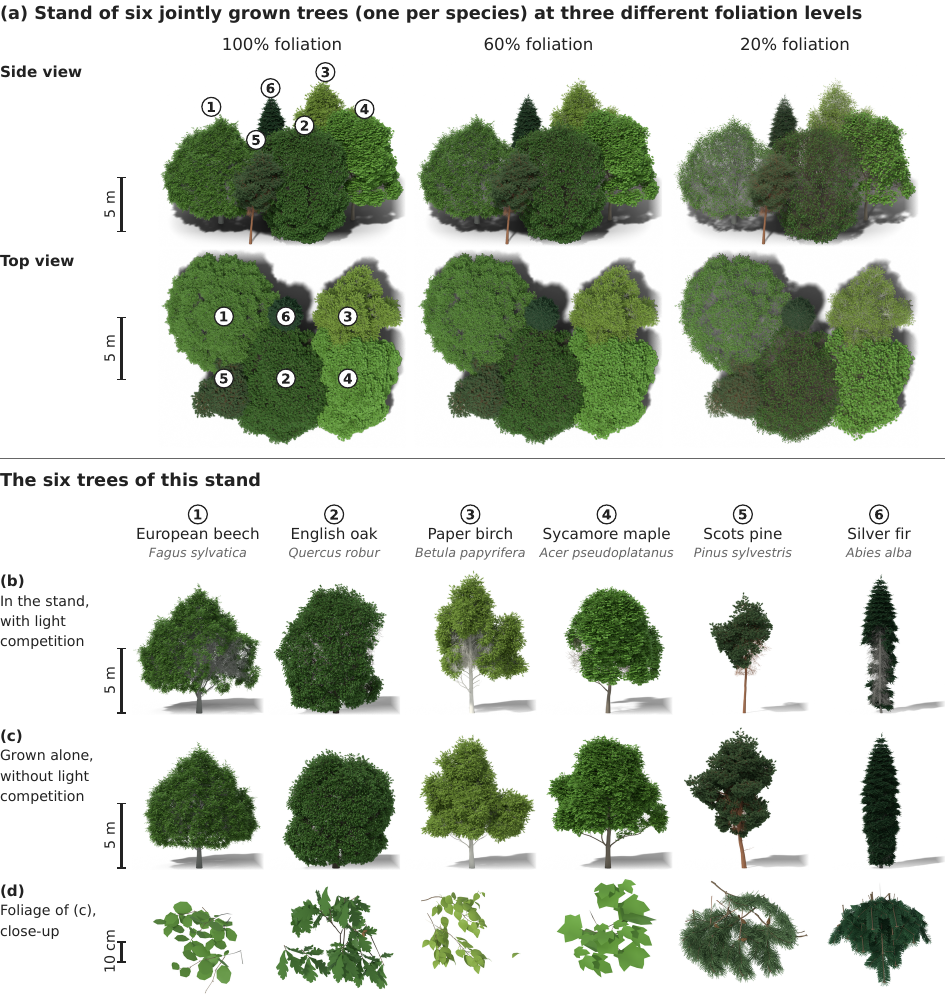}
  \caption{The Grove meshes of the six-species composition of Table~\ref{tab:stand-inventory} at 10\,m target height and side-twig density 50\,\%, minor mesh simplification.
    (a) The stand at 100, 60 and 20\,\% foliation.
    (b) The six trees of the fully foliated stand in (a), grown together under light competition, at heights of $9.7$--$11.0$\,m.
    (c) The same species grown alone with otherwise identical growth parameters, for illustration only and not part of the dataset.
    (d) Close-ups of the foliage of the trees in (c).}
  \label{fig:grove-meshes}
\end{figure}

\paragraph{Tree mesh models.}
The synthetic trees are generated with The Grove \citep{vanKeulenWybren2025}, which grows a tree as an explicit triangle mesh and resolves the stem, the branch skeleton, and every individual leaf as separate geometry (Figure~\ref{fig:grove-meshes}).
The Grove is parametric, so species, growth stage, and side-twig density are set per tree. 
Each species can be produced across a range of heights, crown shapes, and branching structures.
Growth proceeds in discrete cycles called \emph{flushes}. 
At each flush the stem and branch skeleton extends under the simulated light availability, so the woody architecture of a tree follows its species and growth stage.
Foliage is added afterwards from species-matched \emph{The Grove Twig models}, each of which comes with both the woody twig and the leaves attached to it.
Each plant part carries its own material in the exported mesh, so leaves, stems, branches, and fruits can be separated programmatically.

\paragraph{Stand generation.} We simulate various trees grown together in \emph{stands} under light competition to model spatial context in real forests.
The stand set needs to cover a sufficient range of realistic scenarios and structural feature variation so that machine learning models can generalize to real data.
That calls for many stands built to a controlled parameter set.
We drive The Grove from \texttt{growpy} \citep{Sperlich2026}, a Python wrapper that sets the composition and the growth parameters of each stand from a script and so makes the whole set reproducible.
We generate $51$ stands with the parameters of Table~\ref{tab:stand-inventory}, varying species mixture, target height (Figure~\ref{fig:growth-curves}), nearest-neighbor spacing, side-twig density, and foliation.
Six species present in the ECOSENSE forest are modeled: beech, oak, birch, maple, Scots pine, and silver fir.
Douglas fir, Norway spruce and European larch are part of the real canopy but not of The Grove's species presets.
We therefore assume that Scots pine and silver fir span the needle-leaf architecture the models need to see.
Each stand is a cluster of $2$ to $6$ trees in a fixed planar arrangement with nearest-neighbor spacing of $3$--$5$\,m, and the tree $xy$ positions are held fixed within a composition type while heights and foliation vary.
The trees of a stand are grown jointly, so each crown develops under the shade of its neighbors and the stand acquires the asymmetric, gap-filling structure of forests (Figure~\ref{fig:grove-meshes}b and c).
\emph{Foliation}, the leaf density of a stand relative to its fully foliated mesh, is realized by detaching randomly selected leaves after growth (Figure~\ref{fig:grove-meshes}a) and set at fixed levels between $1$ and 75\,\% (Table~\ref{tab:stand-inventory}), which mimics the variability caused by phenology, stress events, genetic variability, or phenotypic plasticity.

Fully foliated synthetic stands carry more leaf area than real forests in full foliage (Appendix~\ref{app:foliation}).
Their median stand LAI of $13.7$ is about twice the seasonal maxima of $6$ to $8$ LAI units typically observed in deciduous forest \citep{Jonckheere2004}, and single 2\,m $\times$ 2\,m columns under The Grove's silver fir reach an LAI of $113$.
We therefore heuristically cap foliation at 75\,\%.
With the cap, the same stand meshes at their highest retained foliation have a median stand LAI of $8.8$ and a column maximum of $68$ LAI units.
That median lies slightly above the referenced range of the seasonal maxima, which we accept because the synthetic stands are closed clusters of trees without the canopy gaps and openings of real forests.

\input{tables/stand_inventory}

\begin{figure}[htbp]
  \centering
  \includegraphics[width=\linewidth]{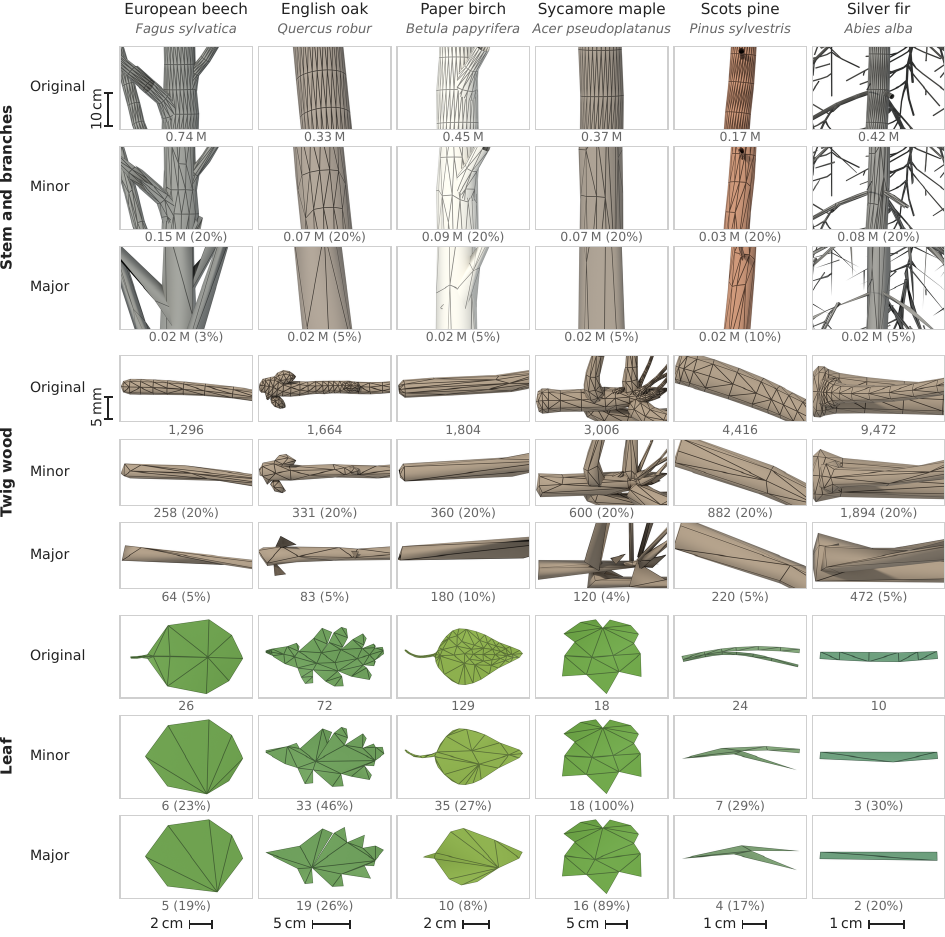}
  \caption{Mesh simplification of the six-species stand at 5\,m target height (Table~\ref{tab:stand-inventory}), from the original mesh to the minor and the major reduction.
    The rows show stem and branches in a 40\,cm $\times$ 25\,cm window centered on the stem at breast height (1.3\,m), the woody twig of The Grove Twig model over the first 3\,cm from its base, where it joins the branch, and a leaf of median size from The Grove Twig model.
    Numbers give the faces of the tree's stem and branches in millions (M), of The Grove Twig model's wood and of the leaf, with the share of the original in parentheses.
    }
  \label{fig:mesh-simplification}
\end{figure}

\paragraph{Mesh simplification.} To keep the virtual laser scanning of whole stands tractable, every stand mesh is simplified to at most 13\,GB.
\texttt{growpy} decimates each plant part separately (Figure~\ref{fig:mesh-simplification}) at one of two settings, a \emph{minor} reduction wherever it keeps a stand under that size and a \emph{major} reduction for stands with large trees (Table~\ref{tab:stand-inventory}).
Leaf decimation is set per species, because the achievable reduction depends on the leaf shape, whose outline sets the interception geometry the virtual scanner samples (Appendix~\ref{app:meshes}).
At the minor reduction, the leaves of a beech drop from a median of $30$ to $6$ faces but keep, summed over the tree, 99\,\% of the leaf area (Figure~\ref{fig:mesh-simplification}; Table~\ref{tab:leaf-area-kept}).
The LAI labels are computed from the same simplified meshes that are scanned, so simplification changes the synthetic canopy but not the correspondence between point cloud and label.

\paragraph{Virtual laser scanning.} Simplified stands are virtually laser-scanned with HELIOS++ \citep{Winiwarter2022}.
The scanner settings and flight path are matched to the real ECOSENSE validation acquisition to make the synthetic training domain mimic the real sensor and flight geometry with $60$\,m above ground at $5$\,m/s along parallel flight lines $13.68$\,m apart, with the non-repetitive scan pattern of the Zenmuse~L2 centered on nadir.
HELIOS++ includes a model of the DJI Zenmuse~L2 flown at ECOSENSE, which simulates the full waveform of every pulse from the physical parameters of the sensor.
Of these parameters, DJI specifies the wavelength, the beam divergence, the pulse rate, the maximum number of returns and the ranging accuracy.
We therefore take the specified values and keep the HELIOS++ default values for the remaining parameters (Appendix~\ref{app:vls}).
The exceptions are the pulse length and the echo-detection window, which we raise from $4$ to $10$\,ns and from $1$ to $2.5$\,ns, because with the default values the minimum range separation between consecutive returns of the same pulse, known as the dead zone \citep{Ussyshkin2011}, is shorter than in the ECOSENSE point clouds (Appendix~\ref{app:vls}).
This adjustment reverse-engineers two instrument parameters that DJI does not specify from the return geometry of the real sensor.

\begin{figure}[htbp]
  \centering
  \includegraphics[width=\linewidth]{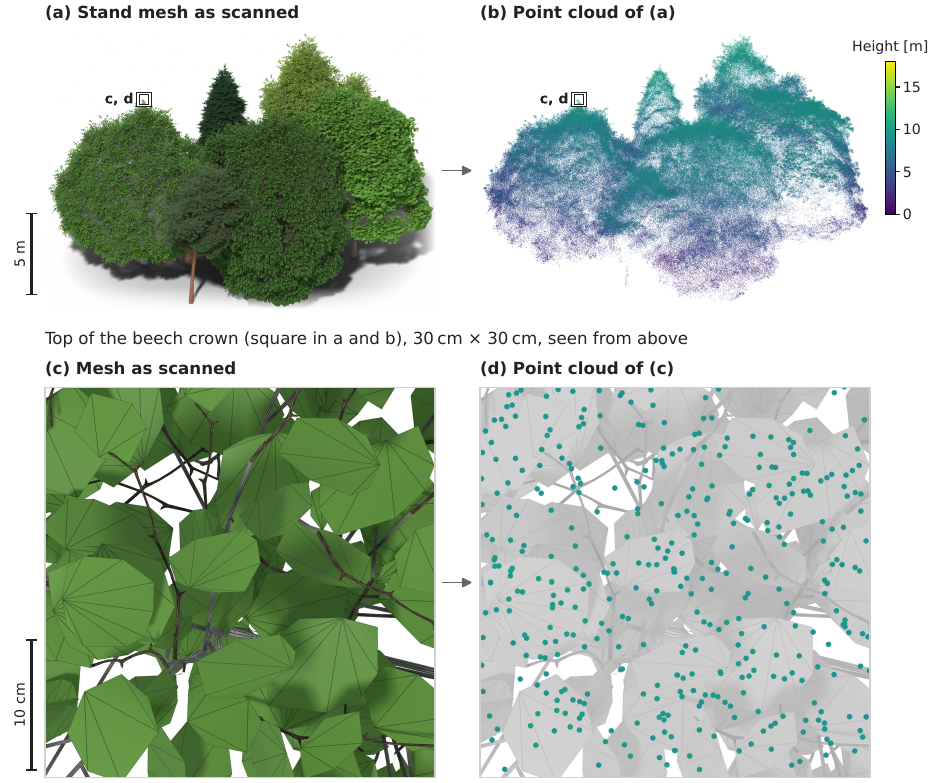}
  \caption{From The Grove mesh to the synthetic point cloud, for the six-species stand of Figure~\ref{fig:grove-meshes}a at 60\,\% foliation, one of the training stands.
    (a) The stand mesh as scanned, after the minor reduction (Figure~\ref{fig:mesh-simplification}), with $117$ million faces.
    (b) The HELIOS++ point cloud of (a) from the same view after ground removal, with $902{,}763$ returns above 1\,m in a 22\,m $\times$ 18\,m area around the stand, colored by height as in Figure~\ref{fig:overview}a.
    (c, d) The top 1\,m of a 30\,cm $\times$ 30\,cm column of the beech crown, seen from above.
    (c) The mesh as scanned, with $5{,}262$ faces.
    (d) The $386$ returns recorded in the column, all of them first returns, drawn over (c).
    Each return lies on its beam at the range of its echo, a median 2\,cm from the nearest mesh surface.}
  \label{fig:mesh-to-point-cloud}
\end{figure}

The result is a set of $51$ synthetic point clouds, one for each of the stand mesh models (Figure~\ref{fig:mesh-to-point-cloud}).
Away from the open stand margins, the synthetic point clouds hold on average $3{,}614$ pulses, counted as first returns, and $6{,}405$ returns per m$^2$, against $3{,}484$ pulses and $4{,}725$ (High-LAI season) to $9{,}429$ (Low-LAI season) returns per m$^2$ around the ECOSENSE reference positions (Appendix~\ref{app:vls}).

\subsubsection{Data processing for training and reference samples}
\label{sec:samples}

\begin{figure}[htbp]
  \centering
  \includegraphics[width=1\linewidth]{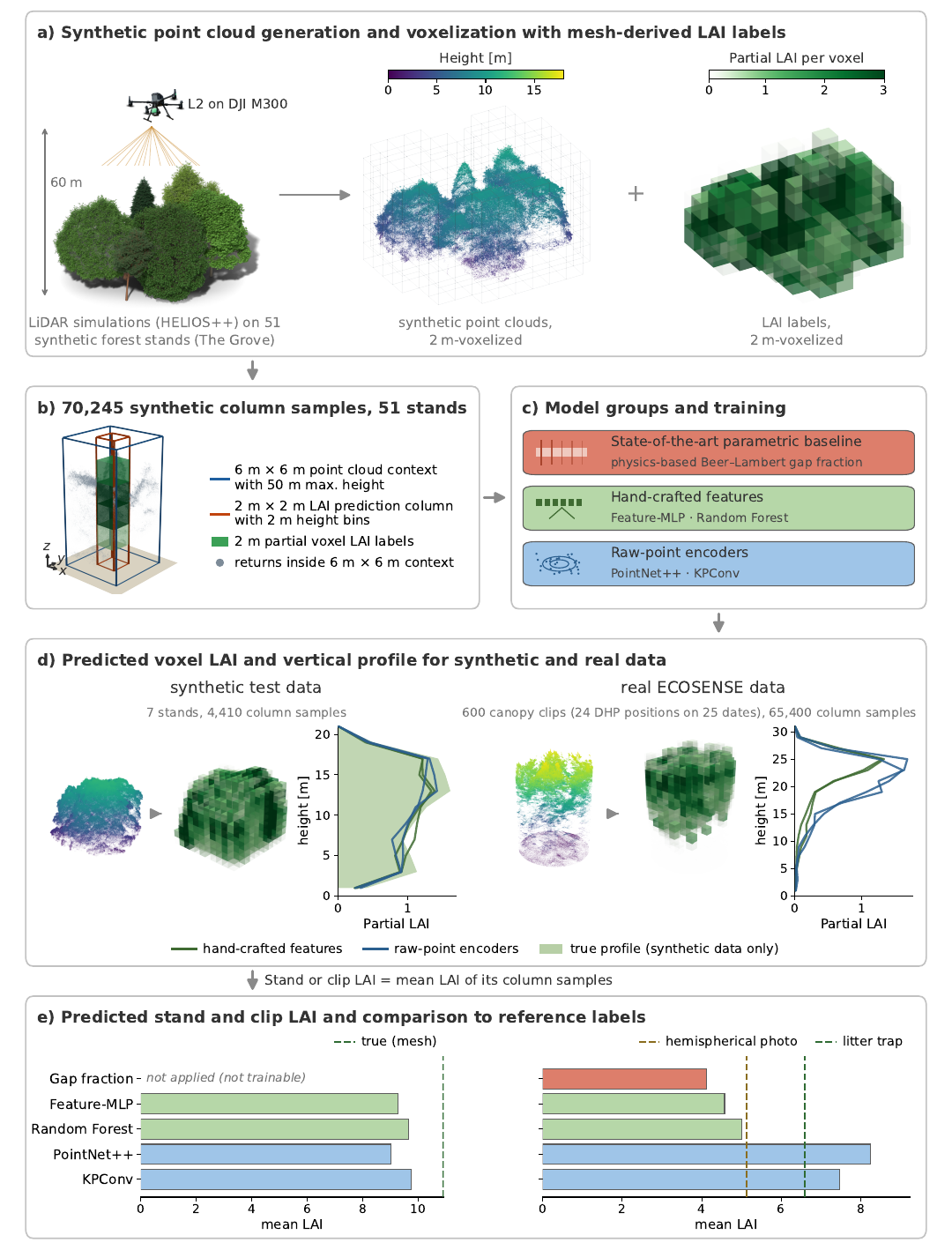}
  \caption{Methods overview.
    (a) HELIOS++ LiDAR simulations of synthetic The Grove stands, shown for the stand of Figure~\ref{fig:mesh-to-point-cloud}.
    (b) Generation of synthetic training samples.
    (c) Machine learning model training and physics baseline models.
    (d) Model predictions of voxel LAI for synthetic and real data.
    (e) Model evaluation on synthetic and real validation data.}
  \label{fig:overview}
\end{figure}

\paragraph{Point cloud tiling for synthetic and ECOSENSE samples.} Synthetic and real point cloud data pass through one tiling pipeline to retrieve consistent model predictors.
The point clouds are tiled on a common voxel grid to form a base for the sample creation (Figure~\ref{fig:overview}a). 
We choose a voxel size of 2\,m since previous studies have shown that a 2\,m grid size is an appropriate choice for leaf and plant area profiles from airborne LiDAR \citep{Almeida2019, Vincent2023}, and it is a reasonable trade-off between spatial resolution and computational feasibility.
Point cloud samples are concatenations from the 2\,m-tiled point clouds to full-column extrusions of a 6\,m $\times$ 6\,m horizontal $xy$ context window from ground to maximum height of $z=50$\,m (Figure~\ref{fig:overview}b).
It is larger than the 2\,m $\times$ 2\,m \emph{prediction column} centered inside it, which is the ground area the sample LAI prediction is aggregated over.
The context window is slid on a 2\,m stride in $x$ and $y$ across the stand as far as it fits into the stand's extent, so at least the outermost 2\,m of a stand enter the samples only as context and never as a prediction column.
To reduce computational load, regularize the training, and normalize point cloud density, we randomly subsample the points of each sample to at most $16{,}384$, for both training and evaluation (Appendix~\ref{app:training}).
The default input channels for the point clouds are the normalized $xyz$ coordinates plus two per-return fields: the number of returns and the return number.
These two fields are standard outputs of the Zenmuse~L2, so they are present on the real acquisitions as well as in the LiDAR simulations.

\paragraph{LAI labels for synthetic training samples.} Mesh leaf area is voxelized on the common 2\,m grid shared with the one of the point cloud tiling, so the two are strictly co-aligned (Figure~\ref{fig:overview}a). 
Only mesh faces whose material is a leaf contribute to that leaf area.
The exported leaves and needles are single-layer polygons without thickness, so leaf area is their one-sided area as in the definition of LAI \citep{Chen1992}.
Each face is assigned to the voxel that contains its center of gravity, with negligible error, because leaf faces measure at most a few centimeters and the voxels 2\,m.

Every synthetic sample requires a reference LAI label for the ground area its prediction refers to, the 2\,m $\times$ 2\,m \emph{prediction column} (Figure~\ref{fig:overview}b).
Because the models should predict a vertical LAI profile, this label is itself a vertical column, with one value per 2\,m height bin $k=1,\dots,25$ from $z=0$ to $z=50$\,m above ground.
The prediction column has a width of one voxel and each height bin a height of one voxel.
The partial LAI $p_k$ of height bin $k$ is the leaf area $A_{\text{leaf},k}$ in m$^2$ of that voxel, divided by the ground area $A_g$ of the prediction column:
\begin{equation}
  p_k \;=\; \frac{A_{\text{leaf},k}}{A_g},
  \qquad
  A_g \;=\; 4\,\mathrm{m}^2 .
  \label{eq:partial-lai}
\end{equation}
The partial LAI values sum to the total LAI of the prediction column
\begin{equation}
  \mathrm{LAI}_\text{tot} \;=\; \sum_{k=1}^{25} p_k .
  \label{eq:label}
\end{equation}

\paragraph{LAI reference data for ECOSENSE samples.} Both litter traps and hemispherical photographs deliver one integrated LAI value per acquisition.
That value describes the canopy as a cone around the measurement position.
\citet{Lotz2026} compared DHP- and litter-trap-derived LAI across view zenith angles (VZA) from $10$ to 90$^{\circ}$ and found the best average correspondence at 20$^{\circ}$ ($R^2=0.88$).
However, the gap-fraction baseline uses the returns near the ground and thus gives one value integrated over the entire vertical profile above a ground area, which requires a cylinder (Section~\ref{sec:baseline}).
Furthermore, the ECOSENSE forest is mostly single-layered with little understory, so most of its foliage lies in the crowns near the canopy top, where the view cone is almost as wide as the cylinder.
We therefore treat each field value as representative of the cylinder of radius $10.9$\,m around the reference position, set by the $20^{\circ}$ VZA at about 30\,m canopy height above the reference position (results of the learned models for the view cone in Appendix~\ref{app:cone}).
Each canopy cylinder touches $109$ samples, so the model value for a (reference position, date) pair is the \emph{mean} LAI predicted for these samples, which is compared with the field reference of that date.

\paragraph{Ground removal.} To avoid effects of ground and undergrowth geometry on the learned models, near-ground returns are removed by a $z<z_\text{min}$ cutoff at $1$\,m.
The synthetic scans are generated relative to a flat virtual ground, so there the cutoff is a single horizontal plane.
At the ECOSENSE forest, however, within each of the canopy cylinders (radius $10.9$\,m) around the 24 reference positions the relief spans up to $5.9$\,m in elevation, which implies a terrain-dependent ground removal.
We therefore reference each sample vertically against a UAV LiDAR-derived $0.1$\,m digital terrain model (DTM).
A sample's $z=0$ is the lowest DTM elevation inside its context window, and the ground is cut 1\,m above the highest DTM elevation of each 1\,m $\times$ 1\,m cell, so the cut follows the terrain.
For synthetic LAI labels, leaf area below 1\,m is excluded from the lowest bin, to match the ground removal of the related point clouds.

\subsubsection{Data augmentation}
\label{sec:augmentation}

The synthetic data set is enlarged by three augmentations.
\emph{Yaw rotation} adds copies of each sample turned about the vertical axis by 90, 180 and 270$^{\circ}$, and \emph{random thinning} adds copies with 10, 20, 30, 40 or 50\,\% of the points discarded.
Both leave the LAI label of a column unchanged, because the label depends neither on the flight-line direction nor on the point density.
The third augmentation, a \emph{height shift} of the tallest stands, extends the height range of the labels, which end at $32$\,m in the synthetic stands, whereas crowns in the ECOSENSE point clouds reach $43$\,m.
Every prediction column of the training and validation stands with a target height of at least $25$\,m receives one copy in which the points and the label profile are shifted upward together, by a random even height of $2$ to $14$\,m in the $30$\,m stands and of $4$ to $20$\,m in the $25$\,m stands.
The shifted copies raise the share of training columns with leaf area at or above $30$\,m from $0.2$ to $14$\,\%, and the highest labels reach $44$ to $46$\,m (Appendix~\ref{app:zshift}).

\subsection{Machine learning models and gap-fraction baseline}
\label{sec:models}

The machine learning models fall into two groups that differ in their received input (Table~\ref{tab:methods}).
The \emph{hand-crafted feature} models receive a fixed set of height and density statistics of the points in a prediction column.
The \emph{raw-point encoders} are deep neural networks that receive the point cloud itself and learn a feature representation of it during training.
Both groups are compared with the \emph{gap-fraction baseline}, a physically based Beer--Lambert inversion that requires no training.
All trained models predict two outputs for each prediction column: the vertical LAI profile, given as the partial LAI of each of the $25$ height bins, and the total LAI (Section~\ref{sec:samples}).
No trained model predicts leaf area above the highest height bin of the prediction column that holds at least three returns, because the point cloud gives no evidence of foliage above the canopy top (Appendix~\ref{app:zshift}).

\begin{table}[htbp]
  \centering
  \small
  \caption{The compared methods.
    The trained models are fit on the synthetic training partition (Appendix~\ref{app:splits}) and predict the vertical LAI profile over $25$ height bins together with the total LAI.
    The gap-fraction baseline is not trained and returns the total LAI only.}
  \label{tab:methods}
  \setlength{\tabcolsep}{4pt}
  \begin{tabular}{>{\raggedright\arraybackslash}p{2.4cm}>{\raggedright\arraybackslash}p{2.5cm}>{\raggedright\arraybackslash}p{4.7cm}>{\raggedright\arraybackslash}p{4.6cm}}
    \toprule
    Group & Method & Input & Learning algorithm \\
    \midrule
    Parametric\newline baseline\newline (not trained) & Gap fraction & all points in the canopy cylinder, without ground removal & none (Beer--Lambert inversion) \\
    \addlinespace[10pt]
    Hand-crafted\newline features\newline (trained) & Feature-MLP & $35$ height and density statistics of the points inside the prediction column & multilayer perceptron \\
    \addlinespace[4pt]
     & Random Forest & as above & random forest regression \\
    \addlinespace[10pt]
    Raw-point\newline encoders\newline (trained) & PointNet++ & $16{,}384$ points of the context window with two return channels & multilayer perceptrons on hierarchically grouped local neighborhoods \\
    \addlinespace[4pt]
     & KPConv & as above & kernel-point convolution on the same neighborhoods \\
    \bottomrule
  \end{tabular}
\end{table}

\subsubsection{Hand-crafted features: Feature-MLP and Random Forest}
\label{sec:m-hand}

The hand-crafted feature models describe all points inside each 2\,m $\times$ 2\,m prediction column by the height and density statistics that area-based LiDAR forest inventories use \citep{Naesset2002, Lefsky2002}.
The $35$ values comprise the point count in total and per height bin, height percentiles, the mean and standard deviation of height, the entropy of the height-bin counts and the fraction of points from pulses with more than one return (Appendix~\ref{app:architectures}).
The statistics are computed for the ground-cut samples, but before the $16{,}384$-point subsampling, so the original point density is considered.
Two learning algorithms are applied to this identical descriptor, a multilayer perceptron (Feature-MLP) and a Random Forest \citep{Breiman2001}.
We use these two algorithms to test whether the difference in the results between the hand-crafted feature models and the raw-point encoders can be attributed to the hand-crafted descriptor or the learning algorithm \citep{Garcia-Gutierrez2015}.
The Random Forest consists of two separate models, one for the total LAI and one for the vertical profile, so its predicted total LAI is not necessarily the sum of its predicted profile, unlike that of the neural models (Figure~\ref{fig:arch-hand}).

\subsubsection{Raw-point encoders: PointNet++ and KPConv}
\label{sec:m-point}

The raw-point encoders learn a feature representation of the canopy directly from the $16{,}384$ points of each sample, using the point coordinates and the two return channels as input.
Both networks resolve local point structure by aggregating point features over nested neighborhoods of increasing size.
PointNet++ \citep{Qi2017} chooses centroids by farthest-point sampling and encodes the points inside a ball around each with a shared multilayer perceptron and max-pooling, in three successive layers.
KPConv \citep{Thomas2019} reuses the sampling and neighborhoods of PointNet++ and replaces the multilayer perceptron within each neighborhood by a rigid kernel-point convolution, so that the two networks differ in the operator applied to a neighborhood (Table~\ref{tab:modelconfigs}).
Both encoders are shown in Figure~\ref{fig:arch-point}.

\subsubsection{Output module and training}
\label{sec:m-training}

The neural models (the Feature-MLP and the raw-point encoders) each consist of an \emph{encoder}, which condenses the input into a feature vector, and an \emph{output module}, which converts that vector into the LAI prediction.
They share the same output module and training procedure, so that differences between them can be attributed to their input and encoder.
The output module, which we refer to as vertical attention, is a small transformer network \citep{Vaswani2017} with one learned query per height bin, following the query-based design introduced for object detection \citep{Carion2020}.
Each of the $25$ queries attends to the feature vector of the encoder and to the other queries, and is converted into the partial LAI $\hat p_k$ of its height bin (Figure~\ref{fig:vertical-attention}).
The predicted total LAI is the sum of these values, $\widehat{\mathrm{LAI}}_\text{tot}=\sum_k \hat p_k$, so the two outputs are consistent by construction.

Training minimizes a weighted sum of two Huber losses, one for the vertical profile and one for the total LAI, with the profile weighted higher to emphasize canopy shape (Appendix~\ref{app:training}).
All models, the Random Forest included, are fit on the same training partition and evaluated on the same test partition.
Architectures, hyperparameters, and the training protocols are given in Appendix~\ref{app:config}.

\subsubsection{Gap-fraction baseline}
\label{sec:baseline}

The established way to estimate LAI from airborne LiDAR is to invert the canopy gap fraction with the Beer--Lambert law \citep{Morsdorf2006, Richardson2009, Zheng2009}.
We use its most recent adaptation to discrete-return UAV LiDAR \citep{Zeng2026} as the gap-fraction baseline against which the learned models are compared.
The gap fraction is the proportion of returns below $1.8$\,m above the terrain \citep[][Eq.~1]{Zeng2026},
\begin{equation}
  P_\mathrm{gap} \;=\; \frac{N(z < 1.8\,\mathrm{m})}{N_\mathrm{total}},
  \label{eq:gap}
\end{equation}
where $N(z<1.8\,\mathrm{m})$ counts the returns below that height, referenced per point to the DTM, and $N_\mathrm{total}$ counts all returns in the canopy cylinder.
The baseline therefore reads the point cloud without the near-ground point removal and delivers an integrated value without a vertical profile.
The Beer--Lambert law converts the gap fraction into an effective plant area index \citep[][Eq.~2]{Zeng2026},
\begin{equation}
  \mathrm{PAI}_\mathrm{eff} \;=\; -\,\frac{\ln P_\mathrm{gap}}{k},
  \qquad k \;=\; \frac{G(\theta)}{\cos\theta},
  \label{eq:invert}
\end{equation}
where $k$ is the extinction coefficient, $\theta$ the zenith angle of the laser beams, taken as the mean absolute scan angle of the returns in the cylinder, and $G(\theta)$ the mean projection of unit leaf area in the beam direction, which is $0.5$ at every angle for the spherical leaf-angle distribution we assume \citep{Campbell1986}.
Across all reference positions and acquisition dates, $\theta$ lies between $20.3^{\circ}$ and $22.3^{\circ}$, so that $k$ ranges from $0.533$ to $0.540$, with a mean of $0.537$.

The effective plant area index differs in two respects from the leaf-only LAI that our learned models predict.
It is \emph{effective} because the inversion assumes randomly distributed foliage, whereas the leaves of real trees are clumped in shoots, branches and crowns, which leads gap-fraction methods to underestimate leaf area \citep{Chen1997}.
It is a \emph{plant} area index because a laser pulse can be intercepted not only by leaves but also by stems, branches, and fruits.
The two corrections combine as in \citet{Chen1996},
\begin{equation}
  \mathrm{LAI} \;=\; (1-\alpha)\,\frac{\mathrm{PAI}_\mathrm{eff}}{\Omega},
  \label{eq:chain}
\end{equation}
where $\Omega$ is the foliage clumping index and $\alpha$ the woody-to-total area ratio.
Neither constant is measured at ECOSENSE, and both vary with season, tree species and forest type \citep{Wei2019, Zou2018, Schraik2023}, so they cannot easily be derived for each acquisition and reference position.
We therefore set $\Omega=0.85$ and $\alpha=0.35$ for all acquisitions and reference positions, values within the ranges reported in the literature \citep{Schraik2023, Zou2018}, although these ranges allow any correction factor $(1-\alpha)/\Omega$ from $0.66$ to $1.62$.
Appendix~\ref{app:baseline} describes the derivation of $k$ and the choice of $\Omega$ and $\alpha$ with a sensitivity analysis for each canopy group.

We do not apply the missed-gap correction with which \citet{Zeng2026} extend this inversion, because it requires the diameter of the laser footprint and the width of the foliage elements, which the point cloud does not record.
The correction could only lower LAI, mainly on the acquisitions from May to September, on which the baseline already underestimates HDHP-LAI, so omitting it is conservative for the uncalibrated and negligible for the calibrated baseline (Appendix~\ref{app:baseline-zeng}).

\subsection{Model evaluation}
\label{sec:eval}

\subsubsection{Evaluation on synthetic and real data}
\label{sec:eval-synth}
\label{sec:eval-real}

Performance on synthetic stands (research question 1, Section~\ref{sec:intro}) is evaluated on the $7$ test stands (Appendix~\ref{app:splits}), whose $490$ prediction columns, each with eight augmentation variants (Section~\ref{sec:augmentation}), give the $4{,}410$ samples over which every synthetic result is computed.
Both outputs, the total LAI and the vertical profile, are evaluated there against the exact labels of the mesh models.
For the vertical profile, the metrics are computed over all $25$ height bins of all samples pooled, so they also reward reproducing the mean vertical distribution of leaf area.

The transfer to real data (research question 2) and the comparison with the gap-fraction baseline (research question 3) are evaluated at ECOSENSE on the total LAI of each canopy cylinder (Section~\ref{sec:samples}), so the vertical profile cannot be validated there.
The field reference HDHP-LAI (Section~\ref{sec:ecosense}) is linearly interpolated to the LiDAR acquisition dates between its first and last campaign, without extrapolation, which gives $n=600$ observations, $24$ reference positions on $25$ dates.
Every result is reported over all $24$ positions, and separately for the $15$ deciduous ($n=375$) and the $9$ mixed/coniferous positions ($n=225$).
Observations of the same location on different dates are not independent, so $n$ overstates the number of independent observations.

\subsubsection{Calibrated and uncalibrated performance}
\label{sec:calibration}

A model trained only on synthetic data, and a baseline method built on literature constants, can both reproduce the variation of LAI at a new site while missing its absolute scale.
Where field LAI measurements exist, such a scale error can be removed by a site-specific calibration, as \citet{Lotz2026} showed for hemispherical-photo LAI at this site.
We therefore report every method uncalibrated, as the performance obtained from the point cloud alone, and calibrated, as the performance attainable once field measurements are available and included for calibration.
Synthetic stands are the training domain, so there is no site-specific scale shift for a calibration to remove, and their calibrated values are reported only for comparison with the ECOSENSE results.
We use the simplest such calibration, an ordinary least squares (OLS) fit of the reference on the predictions with slope and offset.
It is fitted separately for each combination of method, reference and group of positions, over all observations of that combination.
Uncalibrated predictions are evaluated with the coefficient of determination about the $1{:}1$ line, $R^2_{1:1}$, which equals the Nash--Sutcliffe efficiency \citep{Nash1970} and becomes negative when the predictions deviate from the reference more than the reference varies about its mean.
Calibrated predictions are evaluated with $R^2_\text{fit}$, the squared Pearson correlation, which the calibration leaves unchanged.
The errors follow the same notation, with $\mathrm{RMSE}_{1:1}$ about the $1{:}1$ line and $\mathrm{RMSE}_\text{fit}$ after the calibration, and Table~\ref{tab:metrics} defines all metrics.
Because the calibration is fitted on the same observations it is evaluated on, $R^2_\text{fit}$ and $\mathrm{RMSE}_\text{fit}$ are the best agreement any linear calibration reaches on these data, and a calibration fitted to fewer field measurements would be expected to perform worse.
Constant values of $\Omega$ and $\alpha$ can correct the slope of the baseline but not its offset, so the linear calibration with slope and offset favors the calibrated baseline and makes the calibrated comparison conservative.

%% file: tables/stand_inventory.tex
\begin{table}[htbp]
  \centering
  \small
  \caption{Synthetic stand inventory of the training set, one row per composition type at one mesh
    simplification setting.
    \emph{Simplification} is the mesh reduction applied before scanning, chosen per stand so that every whole-stand mesh stayed within the 13\,GB per-object cap.
    LAI is the whole-stand LAI, the leaf area of the stand over the ground area of its bounding box.}
  \label{tab:stand-inventory}
  \setlength{\tabcolsep}{4pt}
  \resizebox{\ifdim\width>\linewidth\linewidth\else\width\fi}{!}{%
  \begin{tabular}{lccccclrc}
    \toprule
    Composition & Trees & Spacing [m] & Target height [m] & Side-twig density [\%] & Simplification & Foliation [\%] & $n$ & LAI (min--max) \\
    \midrule
    2 beech                             & 2 & 5 & 15         & 50         & major & 25, 50, 75         &  3 & 2.2--6.5 \\
    \addlinespace
    2 maple                             & 2 & 5 & 30         & 50         & minor & 33                 &  1 & 8.5 \\
    \addlinespace
    beech + 3 maple                     & 4 & 5 & 22, 25     & 30         & major & 10, 40, 70         &  6 & 1.6--13.9 \\
    \addlinespace
    beech, oak, birch, maple            & 4 & 4 & 10, 15     & 0, 50, 100 & minor & 20, 60             & 12 & 1.5--12.1 \\
    beech, oak, birch, maple            & 4 & 4 & 20, 25     & 50         & major & 20, 60             &  4 & 2.9--8.9 \\
    \addlinespace
    beech + 4 maple                     & 5 & 5 & 20         & 20, 60     & minor & 33, 67             &  4 & 5.5--13.0 \\
    beech + 4 maple                     & 5 & 5 & 30         & 50         & major & 1, 34, 67          &  3 & 0.1--8.9 \\
    \addlinespace
    fir, beech, birch, oak, maple       & 5 & 3 & 15         & 20, 50     & minor & 1, 34, 67          &  6 & 0.1--9.3 \\
    \addlinespace
    beech, oak, birch, maple, fir, pine & 6 & 5 & 5, 10      & 0, 50, 100 & minor & 20, 60             & 12 & 1.1--10.6 \\
    \midrule
    \textbf{Total} & & & & & & & \textbf{51} & 0.1--13.9 \\
    \bottomrule
  \end{tabular}}
\end{table}

%% file: sections/results.tex
\section{Results}

The results follow the three research questions.
First, we compare the predicted total LAI and vertical LAI profile with the exact labels of held-out synthetic stands.
Second, we compare the total LAI predicted from real UAV LiDAR with the field reference HDHP-LAI.
Third, we compare the agreement of the models with HDHP-LAI to that of the gap-fraction baseline.
Here, we show the results of the Feature-MLP and PointNet++, which have the highest model performance on synthetic stands among the hand-crafted feature models and the raw-point encoders, respectively.
Full results of all models including an experiment with the fusion of the hand-crafted features with the raw-point encoders are shown in Appendix~\ref{app:tables}.

\subsection{Model performance on synthetic data}
\label{sec:res-synthetic}

On held-out synthetic stands, PointNet++ has a higher model performance than the Feature-MLP for both the total LAI and the vertical LAI profile, with an $R^2_{1:1}$ of $0.86$ against $0.68$ for the total LAI (Table~\ref{tab:synthetic-main}; Figure~\ref{fig:synthetic-scatter}).
A linear calibration hardly changes these values, so both models predict on the scale of the labels.
The Random Forest and KPConv show the same difference between the hand-crafted feature models and the raw-point encoders (Table~\ref{tab:synthetic}).

\input{tables/main_synthetic}

This difference also holds over the $490$ held-out prediction columns alone, without their eight augmentation variants (Table~\ref{tab:baseonly}).
In a side experiment, both models are retrained without the return channel information, which lowers their model performance, that of the Feature-MLP more than that of PointNet++ (Table~\ref{tab:returnchannels}).

\subsection{Model performance on real data}
\label{sec:res-transfer}

\begin{figure}[htbp]
  \centering
  \includegraphics[width=\linewidth]{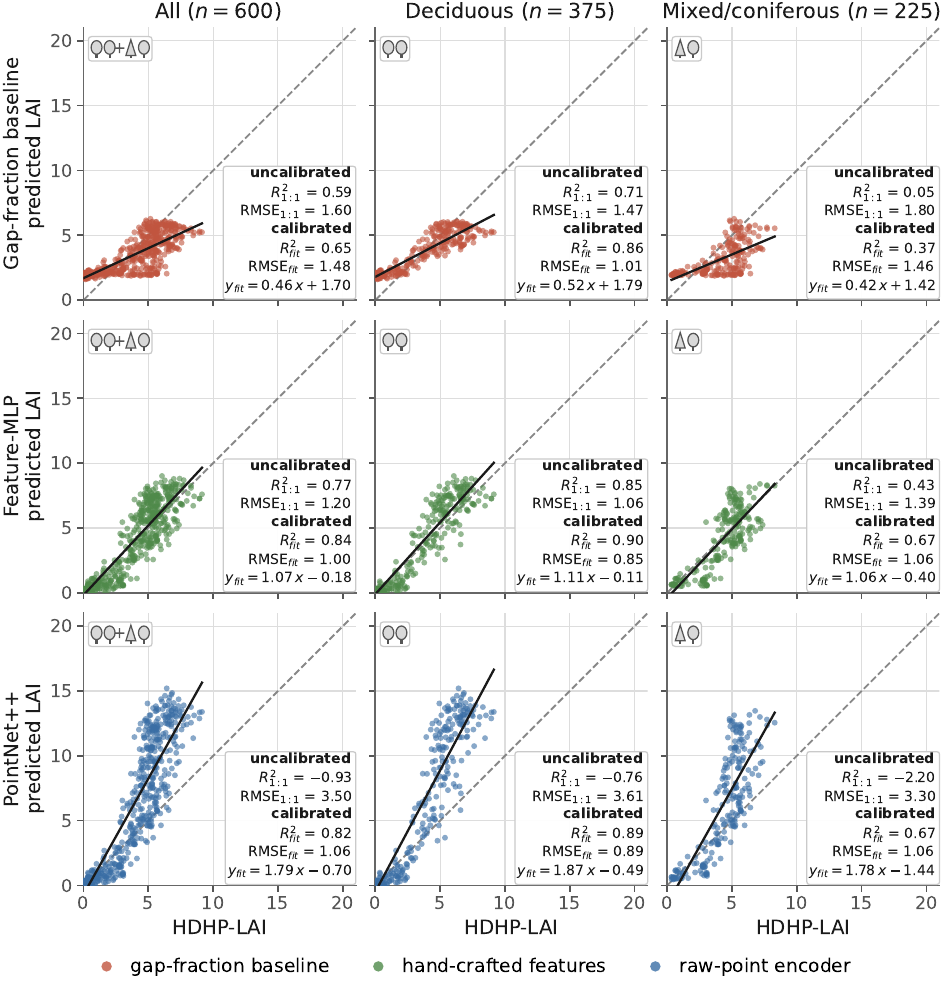}
  \caption{Predicted against measured LAI, \emph{uncalibrated}, for three methods (rows) against HDHP-LAI, over all $24$ reference positions (left column, $n=600$), the $15$ deciduous (middle column, $n=375$) and the $9$ mixed/coniferous positions (right column, $n=225$).
    Dashed is $1{:}1$, solid line the OLS fit of prediction on reference.    Appendix~\ref{app:tables} adds the two short-term references in Figure~\ref{fig:eco-scatter-all} and all nine methods in Figure~\ref{fig:eco-scatter-grid}.}
  \label{fig:eco-scatter}
\end{figure}

Without calibration, the Feature-MLP has a higher model performance on real data than PointNet++, in contrast to the synthetic stands, with an $R^2_{1:1}$ of $0.77$ and $-0.93$ against HDHP-LAI over all $24$ reference positions (Table~\ref{tab:transfer-main}).
PointNet++ overpredicts LAI, increasingly at higher LAI, whereas the predictions of the Feature-MLP lie close to the scale of HDHP-LAI, with OLS slopes of $1.79$ and $1.07$ (Figure~\ref{fig:eco-scatter}).

\input{tables/main_transfer}

With a linear calibration, fitted to HDHP-LAI on the same observations (Section~\ref{sec:calibration}), the Feature-MLP and PointNet++ have a similar model performance, with an $R^2_\text{fit}$ of $0.84$ and $0.82$ (Table~\ref{tab:transfer-main}), so their difference without calibration lies in the scale of the predictions.
The Random Forest and KPConv show the same pattern as the model of their group in both calibration states (Table~\ref{tab:hdhp-groups}).

The Feature-MLP and PointNet++ have a lower RMSE at the $15$ deciduous positions than at the $9$ mixed/coniferous positions, in both calibration states except the uncalibrated PointNet++ (Table~\ref{tab:transfer-main} and Figure~\ref{fig:eco-scatter}).

As on synthetic stands, the models retrained without return channel information have a lower model performance on real data against HDHP-LAI in both calibration states, except the uncalibrated PointNet++ (Appendix~\ref{app:returns}).

\begin{figure}[htbp]
  \centering
  \includegraphics[width=0.77\linewidth]{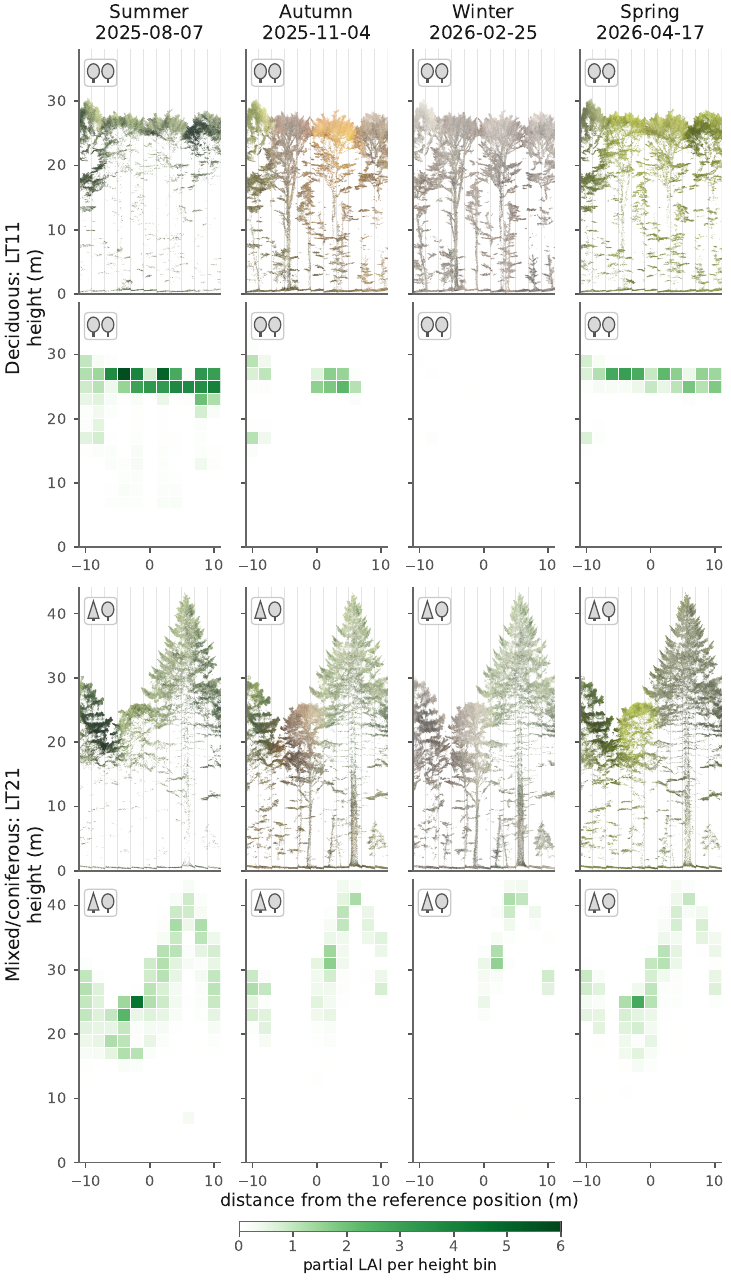}
  \caption{UAV LiDAR returns and predicted vertical LAI profile along 2 m transects through two ECOSENSE reference positions from summer 2025 to spring 2026.
    The upper rows show the returns in the projected RGB colors of the Zenmuse~L2 camera, and the lower rows the calibrated partial LAI per height bin of the Feature-MLP.}
  \label{fig:eco-transects}
\end{figure}

On real data, most of the predicted LAI is located at tree crown height (Figure~\ref{fig:eco-transects}).
Along a transect through the deciduous position LT11, where the crowns reach up to 30\,m, $90$\,\% of the summer LAI of the calibrated Feature-MLP profile lies above $18$\,m, and in winter all prediction columns fall below an LAI of $1.0$.
At the mixed/coniferous position LT21, the columns under an evergreen conifer have a higher LAI in winter than the columns under bare beech crowns.
The transects thus show qualitatively that the predicted LAI lies mainly at crown height and changes with the foliage through the seasons, but not how accurate the profiles are, because no field reference measures the vertical LAI profile.

We developed an interactive LAI canopy viewer to check the point clouds and the model predictions qualitatively and quantitatively (Figure~\ref{fig:lai-viewer}).
It is available at \url{https://tommots.github.io/ml_lidar_lai_viewer/}.
\subsection{Model performance compared to parametric baseline}
\label{sec:res-baseline}

Without calibration, the Feature-MLP has a higher model performance than the gap-fraction baseline, and PointNet++ a lower one, over all $24$ reference positions and at both the deciduous and the mixed/coniferous positions, with an $R^2_{1:1}$ of $0.59$ for the baseline against $0.77$ for the Feature-MLP (Table~\ref{tab:transfer-main}; Table~\ref{tab:transfer-r2}).
The baseline overestimates low and underestimates high LAI (Figure~\ref{fig:eco-scatter}).
Adjusting its correction factor $(1-\alpha)/\Omega$ does not close the difference to the Feature-MLP, because the adopted factor is close to its optimum at the deciduous positions, and the optimal factor at the mixed/coniferous positions does not increase the model performance of the baseline above that of the Feature-MLP (Appendix~\ref{app:baseline-sweep}).

\begin{figure}[htbp]
  \centering
  \includegraphics[width=\linewidth]{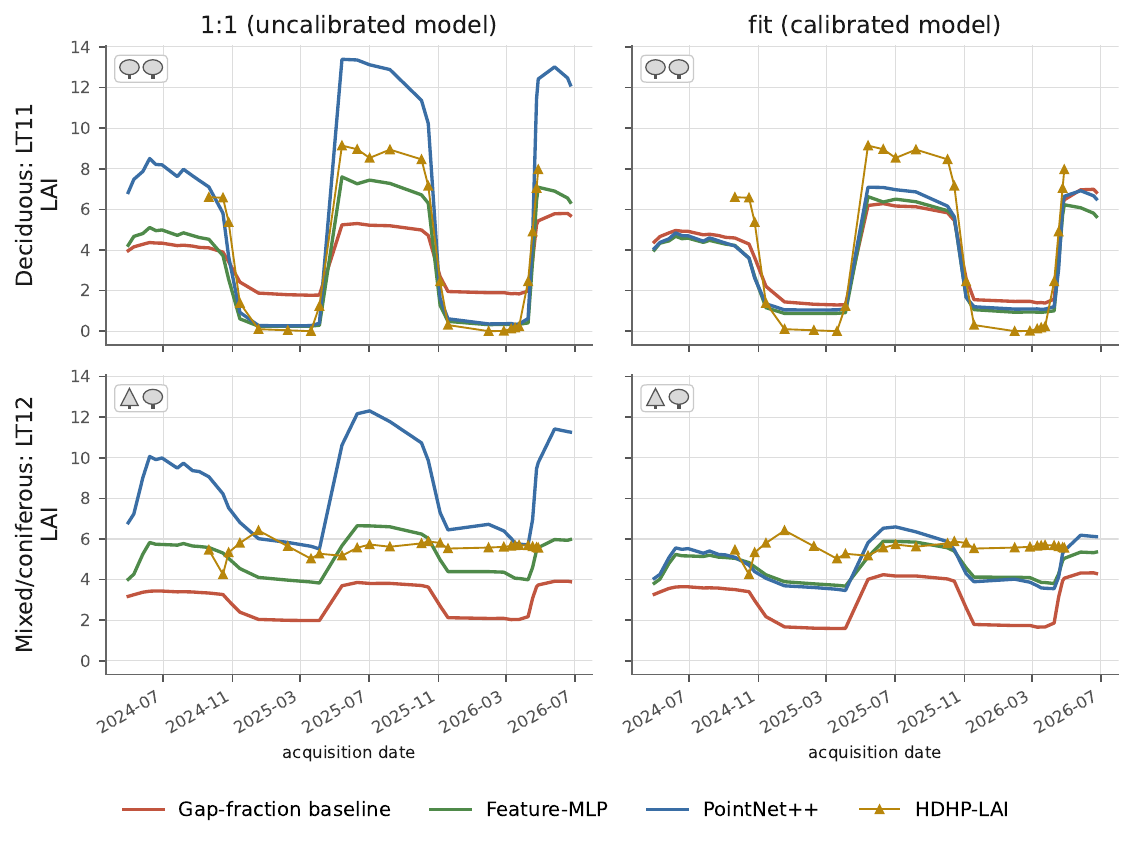}
  \caption{LAI over the full ECOSENSE record at two reference positions: the deciduous position LT11 (top row), with the highest peak HDHP-LAI of all $24$ positions, and the conifer-dominated position LT12 (bottom row).
    The gap-fraction baseline, the Feature-MLP and PointNet++ are shown uncalibrated and calibrated, against HDHP-LAI.
    The calibration is fitted on HDHP-LAI over all $24$ positions and all dates, so the series shown is not fitted to a distinct in-situ reference.}
  \label{fig:eco-timeseries}
\end{figure}

With a linear calibration, the Feature-MLP and PointNet++ have a higher model performance than the baseline, over all $24$ reference positions and in both groups of positions (Table~\ref{tab:transfer-main}).
The difference is smallest at the deciduous positions, with an $\mathrm{RMSE}_\text{fit}$ of $0.85$ and $0.89$ against $1.01$ LAI units for the baseline.
The Random Forest and KPConv compare with the baseline as the model of their group does, in both calibration states (Table~\ref{tab:hdhp-groups}).

After calibration, all nine methods reproduce the seasonal course of HDHP-LAI, which makes up $69$\,\% of its variance (Appendix~\ref{app:season-full}).
The calibrated error of the Feature-MLP and PointNet++ changes little between the LiDAR acquisition dates, whereas that of the baseline is highest on the dates of the Low-LAI season (Figure~\ref{fig:rmse-dates}).
For comparison, predicting the mean HDHP-LAI of a date at every reference position gives an RMSE equal to the standard deviation of HDHP-LAI between the reference positions on that date.
In the High-LAI season, the $\mathrm{RMSE}_\text{fit}$ of all three models is close to or higher than this standard deviation.
In the Low-LAI season, by contrast, the $\mathrm{RMSE}_\text{fit}$ of the Feature-MLP and PointNet++ is about half of this standard deviation.

At single reference positions, the differences between the methods also appear in the seasonal course of LAI (Figure~\ref{fig:eco-timeseries}).
At the deciduous position LT11, the uncalibrated PointNet++ overpredicts HDHP-LAI in the High-LAI season, and the uncalibrated baseline underpredicts in this season and overpredicts in the Low-LAI season.
After calibration, all three methods follow the timing of the seasonal course at LT11, but they stay below HDHP-LAI in the High-LAI season and above it in the Low-LAI season, the baseline the most.
At the conifer-dominated position LT12, HDHP-LAI keeps its level in the Low-LAI season, whereas all three methods predict a decrease in both calibration states.

%% file: tables/main_synthetic.tex
\begin{table}[htbp]
  \centering
  \small
  \caption{Model performance on held-out synthetic test stands ($n=4410$; Section~\ref{sec:eval-synth}). Errors in LAI units, for the profile in partial LAI per height bin. The better value per output is in bold. Table~\ref{tab:synthetic} shows all models.}
  \label{tab:synthetic-main}
  \resizebox{\ifdim\width>\linewidth\linewidth\else\width\fi}{!}{%
  \begin{tabular}{llcccc}
    \toprule
    & & \multicolumn{2}{c}{Uncalibrated} & \multicolumn{2}{c}{Calibrated} \\
    \cmidrule(lr){3-4}\cmidrule(lr){5-6}
    Model & Group & $R^2_{1:1}$ & $\mathrm{RMSE}_{1:1}$ & $R^2_\text{fit}$ & $\mathrm{RMSE}_\text{fit}$ \\
    \midrule
    \multicolumn{6}{l}{\emph{Total LAI}} \\
    Feature-MLP   & hand-crafted features & 0.68 & 3.75 & 0.69 & 3.67 \\
    PointNet++    & raw-point encoder     & \textbf{0.86} & \textbf{2.53} & \textbf{0.86} & \textbf{2.47} \\
    \midrule
    \multicolumn{6}{l}{\emph{Vertical LAI profile}} \\
    Feature-MLP   & hand-crafted features & 0.70 & 0.48 & 0.71 & 0.47 \\
    PointNet++    & raw-point encoder     & \textbf{0.85} & \textbf{0.33} & \textbf{0.85} & \textbf{0.33} \\
    \bottomrule
  \end{tabular}}
\end{table}

%% file: tables/main_transfer.tex
\begin{table}[htbp]
  \centering
  \small
  \caption{Model performance on real data against HDHP-LAI (total LAI), over all $24$ reference positions and by group of positions, each on $25$ dates. Errors in LAI units. Table~\ref{tab:hdhp-groups} shows all methods and metrics. The best value per group is in bold and the second best underlined.}
  \label{tab:transfer-main}
  \resizebox{\ifdim\width>\linewidth\linewidth\else\width\fi}{!}{%
  \begin{tabular}{llcccc}
    \toprule
    & & \multicolumn{2}{c}{Uncalibrated} & \multicolumn{2}{c}{Calibrated} \\
    \cmidrule(lr){3-4}\cmidrule(lr){5-6}
    Model & Group & $R^2_{1:1}$ & $\mathrm{RMSE}_{1:1}$ & $R^2_\text{fit}$ & $\mathrm{RMSE}_\text{fit}$ \\
    \midrule
    \multicolumn{6}{l}{\emph{All $24$ reference positions ($n=600$)}} \\
    Gap fraction  & parametric baseline   & \underline{0.59} & \underline{1.60} & 0.65 & 1.48 \\
    Feature-MLP   & hand-crafted features & \textbf{0.77} & \textbf{1.20} & \textbf{0.84} & \textbf{1.00} \\
    PointNet++    & raw-point encoder     & $-0.93$ & 3.50 & \underline{0.82} & \underline{1.06} \\
    \midrule
    \multicolumn{6}{l}{\emph{$15$ deciduous positions ($n=375$)}} \\
    Gap fraction  & parametric baseline   & \underline{0.71} & \underline{1.47} & 0.86 & 1.01 \\
    Feature-MLP   & hand-crafted features & \textbf{0.85} & \textbf{1.06} & \textbf{0.90} & \textbf{0.85} \\
    PointNet++    & raw-point encoder     & $-0.76$ & 3.61 & \underline{0.89} & \underline{0.89} \\
    \midrule
    \multicolumn{6}{l}{\emph{$9$ mixed/coniferous positions ($n=225$)}} \\
    Gap fraction  & parametric baseline   & \underline{0.05} & \underline{1.80} & \underline{0.37} & \underline{1.46} \\
    Feature-MLP   & hand-crafted features & \textbf{0.43} & \textbf{1.39} & \textbf{0.67} & \textbf{1.06} \\
    PointNet++    & raw-point encoder     & $-2.20$ & 3.30 & \textbf{0.67} & \textbf{1.06} \\
    \bottomrule
  \end{tabular}}
\end{table}

%% file: sections/discussion.tex
\section{Discussion}

This study shows that synthetic tree meshes of known leaf area and their simulated point clouds, generated with a generic and parametric pipeline, can provide the training data for models that retrieve LAI from UAV LiDAR.
Models trained on these data reproduce the seasonal course of LAI on real data and, unlike the gap-fraction baseline, also predict its vertical profile.
Without any field data, the hand-crafted feature models already agree more closely with the field reference than the gap-fraction baseline.
With a linear calibration, all trained models outperform the calibrated gap-fraction baseline.

\subsection{Differences between the trained models and the gap-fraction baseline}
\label{sec:disc-baseline}

The trained models and the baseline differ mainly in the contribution of wood to their predictions.
Because LiDAR records leaves and wood alike, published approaches separate wood from foliage with leaf-on and leaf-off acquisitions of the same stand \citep{Zhu2020} or with a point-wise classification \citep{Esmoris2024}.
Under the bare crowns of the deciduous positions, where almost only wood remains, the trained models predict almost no leaf area, whereas the baseline predicts $1.88$ LAI units, both uncalibrated (Appendix~\ref{app:season-full}).
We attribute these low predictions to training stands of known foliation down to $1$\,\% and to the return information (Appendix~\ref{app:season-full}).
With labels that count only leaf area, the trained models therefore need neither a second acquisition nor a classification.

Two properties of the gap-fraction baseline explain why its predictions overestimate low and underestimate high LAI.
First, the factor $(1-\alpha)/\Omega$ is constant over the year, whereas the share of wood in the intercepting area is largest in the Low-LAI season.
Second, the gap fraction of Eq.~\ref{eq:gap} counts returns, so a pulse with several returns in bare crowns enters the denominator several times.
In the Low-LAI season at the deciduous positions, the effective PAI is therefore $2.47$ when computed from returns but $0.46$ when computed from pulses, which lies within the leaf-off minima of the field series (Appendix~\ref{app:leafoff}).
\citet{Zeng2026} compared the effective PAI computed from returns with field measurements in late summer, when the two forms differ little, and the suitability of such penetration indices is known to depend on site, species and sensor \citep{Tian2021}.
With the gap fraction per pulse, the baseline matches the trained models in $R^2_\text{fit}$ at the deciduous positions, so part of the difference there reflects the definition of the gap fraction (Table~\ref{tab:gap-variants}).
Over all $24$ reference positions, however, the Feature-MLP keeps a higher model performance than every form of the gap fraction, in both calibration states, so the difference from the baseline does not rest on the definition of the gap fraction alone.

The baseline also depends on constants that the point cloud does not supply.
The woody-to-total area ratio ranges from $0.03$ to $0.41$ across earlier studies and differs by up to $56$\,\% between plots of a single species \citep{Zou2018}, the stand-level clumping index spans $0.6$ to $0.9$ across European forests \citep{Schraik2023}, and clumping and leaf angles change over time \citep{Wei2019, Kattenborn2024, Kremer2026}.
At the mixed/coniferous positions, the adopted constants give an uncalibrated $R^2_{1:1}$ of only $0.05$ (Appendix~\ref{app:baseline-sweep}), and in boreal conifer stands the factor alone ranges from $0.75$ to $1.37$ \citep{Fang2021}.
The trained models do not require these constants, because clumping and wood are part of the simulated canopies from which they learn.
They depend instead on the composition of the training data: trained without the foliation cap, the uncalibrated models overpredict LAI on real data more (Table~\ref{tab:subset-full}).
Selecting a subset of the simulated data also changes the performance of biomass models \citep{Schafer2023}.
Both approaches therefore rest on prior knowledge, but differ in how this knowledge is incorporated.
The baseline uses predefined constants, whereas the machine learning models reflect the composition of their training data.

Under full foliage, three of the four machine learning models reproduce spatial variation in LAI more closely than the gap-fraction baseline.
Across the \(24\) reference positions, mean HDHP-LAI during the High-LAI season ranges from \(4.4\) to \(8.2\) LAI units, with consistent spatial patterns across five DHP campaigns in 2025 (Appendix~\ref{app:reference-agreement}).
The spatial correlation between seasonal mean predictions and mean HDHP-LAI reaches \(r=0.47\) for PointNet++, \(0.34\) for KPConv and \(0.33\) for the Random Forest, compared with \(0.19\) for both the gap-fraction baseline and the Feature-MLP (Table~\ref{tab:saturation}).
Although these correlations remain moderate at best and their estimates are uncertain, they suggest that machine learning can help resolve spatial differences in LAI even under closed canopies.

One potential advantage of machine learning under these conditions is the ability to exploit information beyond gap fraction.
As canopy density increases, occlusion progressively reduces the proportion of laser pulses reaching the ground, rendering the gap fraction increasingly insensitive to additional leaf area \citep{Gassilloud2026}.
Across airborne LiDAR studies, such saturation occurs at an average LAI of \(4.2\) \citep{Tian2021}.
The synthetic experiments illustrate the potential of machine learning to overcome some of this limitation.
For a magnitude of spatial variation in LAI comparable to that observed in the field, the expected correlation between gap fraction and known LAI in synthetic stands is only \(|r|=0.26\), whereas the extrapolated correlations for the machine learning models range from \(0.61\) to \(0.82\) (Table~\ref{tab:saturation}).
The smaller advantage of machine learning in the field raises the question of how well the relationships between canopy structure and LAI learned in synthetic forests transfer to real forests.

\subsection{Transfer from synthetic to real data}
\label{sec:disc-transfer}

The domain shift, the difference between simulated and real point clouds, affects the uncalibrated predictions of the machine learning models mainly under foliated canopies, where the raw-point encoders overpredict LAI.
Over all $24$ reference positions, the uncalibrated PointNet++ has a bias of $-0.03$ LAI units in the Low-LAI season, but of $5.53$ LAI units in the High-LAI season, and KPConv shows the same contrast (Appendix~\ref{app:season-full}).
In studies of other forest tasks, models trained on simulated scans of synthetic trees segment leaves and wood in real point clouds almost as accurately as models trained on real data \citep{Esmoris2024}, and tree parts as accurately as models trained on real data from other sites \citep{Bryson2024}.
By contrast, regression models of biomass trained only on simulated point clouds estimate the biomass of real plots with a systematic bias \citep{Schafer2023}, even when they are deep networks trained on tree models that match the tree heights and stand densities of the sites \citep{Pourdelan2026}, and the direction of this bias depends on the simulated trees \citep{Schafer2023a}.
These findings suggest that, for LAI as well, the woody structure of the synthetic trees transfers to real data, whereas the amount of foliage in the simulated crowns sets the scale of the predictions under foliated canopies.

Both machine learning model groups encode the point cloud and are trained on the same synthetic stands, but without calibration, the hand-crafted feature models overpredict LAI less than the raw-point encoders (Table~\ref{tab:hdhp-groups}).
The hand-crafted feature models learn from a fixed set of statistics of the prediction column, including its point density, whereas the raw-point encoders learn their feature representation from a constant number of points of a larger context window (Table~\ref{tab:methods}).
The smaller overprediction of the hand-crafted feature models therefore cannot be attributed to their fixed encoding alone.
The domain shift also affects the hand-crafted feature models.
The small overall bias of the Feature-MLP combines an overprediction in the High-LAI season with an underprediction in the Low-LAI season (Appendix~\ref{app:season-full}), and the most important input of the Random Forest, the multi-return fraction (Appendix~\ref{app:featimp}), differs between simulated and real point clouds (Appendix~\ref{app:returns}).
For the shape of the vertical LAI profile, PointNet++ matches the LAI-weighted mean height of the label profile on the synthetic test stands more closely than the Feature-MLP (Table~\ref{tab:profile-shape}).
On real data, the profile of the Feature-MLP nearly copies the height distribution of the returns, although the upper crown occludes the lower layers \citep{Gassilloud2026}, whereas PointNet++ places more LAI lower in the canopy, which is more plausible but not verified by a field reference.
With real training labels, point networks outperform statistical features for biomass \citep{Oehmcke2024}, which suggests that the synthetic training data limit the raw-point encoders here more than their architecture.

The synthetic stands differ from the real forest in their height and tree structure, two properties that may contribute to the domain shift.
Real crowns reach $43$\,m, whereas the training data contain crowns of this height only as copies of the highest simulated stands at $25$ and $30$\,m whose points and labels are shifted upward (Section~\ref{sec:augmentation}).
These copies may not represent real scans of such tall trees, because at the same flight height above ground, the pulses reach a taller crown from a shorter distance, and therefore at different angles and with a higher intensity.
The copies also keep the allocation between foliage and wood of the $25$ and $30$\,m trees, although in real trees this allocation changes with tree size and species-specific traits \citep[e.g.,][]{Mensah2016}.
In addition, the architecture and leaf area distribution of The Grove trees have not been validated against real trees.
The differences in height and tree structure may therefore explain part of the overprediction that persists under foliated canopies despite the foliation cap.

\subsection{Calibration state and application of the models}
\label{sec:disc-calibration}

Which model suits an application depends on whether field LAI is available for a calibration, because calibrated, the trained models have a similar model performance (Table~\ref{tab:hdhp-groups}), whereas uncalibrated, the raw-point encoders overpredict LAI under foliated canopies (Section~\ref{sec:disc-transfer}).
A few field observations suffice for the linear calibration that the raw-point encoders need.
Fitted at $5$ randomly chosen reference positions on one date of the High-LAI season and one of the Low-LAI season, the calibration gives PointNet++ a median $R^2_{1:1}$ of $0.76$ at all other positions and dates, against $0.82$ when it is fitted and scored on all observations (Table~\ref{tab:calibration-oos}).
For PointNet++ and KPConv, however, this agreement depends more on the dates of the field observations than for the hand-crafted feature models (Appendix~\ref{app:calibration-oos}).

Without field data, the scale of the raw-point encoders can instead be set by a site-level scaling of their predictions, a calibration strategy proposed for models trained on synthetic data \citep{Pourdelan2026}.
Scaled so that their mean over all positions and dates matches that of the baseline, the predictions of PointNet++ reach an $R^2_{1:1}$ of $0.74$, but this result depends on the correction factor $(1-\alpha)/\Omega$ of the baseline, for which the literature allows a wide range (Section~\ref{sec:baseline}; Appendix~\ref{app:calibration-oos}).

\subsection{Challenges and outlook}
\label{sec:challenges}

\paragraph{Tree meshes.}
Future synthetic stands can represent real forests more closely in terms of the vertical leaf distribution of partly foliated crowns, the vegetation below the crowns and the height of the tallest trees.
The foliation levels are set by removing leaves at random with the same probability throughout the crowns (Section~\ref{sec:synth}), so the partly foliated stands keep the shape of the vertical leaf distribution of the fully foliated ones.
In real broadleaved crowns, by contrast, leaves of the lower crown can unfold faster in spring, and senescence progresses from the upper crown downwards in autumn \citep{Zahnd2023}.
This vertical pattern could be approximated by removing leaves with a probability that varies with their height in the crown.
The stands also lack an understory and regeneration, which matter most in multi-layered forests.
Even at this mostly single-layered site, the lower canopy between $1.8$ and $10$\,m, which the crowns occlude under full foliage, relates to the differences in LAI between the deciduous positions.
Measured under the leafless crowns, its optical depth \citep{MacArthur1969} orders these positions similarly to HDHP-LAI of 2025 (Spearman rank correlation $\rho=0.81$; Table~\ref{tab:lower-canopy}).
We did not identify the vegetation of this layer in reference data, so the relation may also arise from a stand property that correlates with its optical depth.
Point clouds of leafless canopies nevertheless add information on the LAI under full foliage.
A lower canopy could be added to the synthetic stands with young trees grown in the shade of the crowns.
Growing taller stands would replace the height-shifted copies, but their meshes would need either more memory for the virtual laser scanning than the budget of this study or a stronger simplification, which might lead to unrealistic leaf areas or woody structures (Appendix~\ref{app:compute}).
Because the stands are generated with a parametric pipeline, the contribution of each of these properties to the domain shift can be tested separately on the same real data.

The architecture and leaf area distribution of The Grove trees may also contribute to the domain shift, and both can be validated against real trees and brought closer to them.
The leaf area distribution of the meshes can be compared with leaf area measured per height class on felled trees \citep{Akerblom2018, Sterba2019}.
The woody architecture can be replaced by quantitative structure models, which consist of cylinders fitted to the stems and branches in leaf-off laser scans of real trees \citep{Calders2018}.
These models, however, reconstruct fine branches less completely with increasing distance from the scanner \citep{Morhart2024}.
Leaves can be added to reconstructed woody architectures at a prescribed leaf area \citep{Akerblom2018, Janoutova2021, Monkkonen2025} or in numbers that depend on the branch diameter \citep{Schindler2024}.
Reconstructed forest plots with added leaves have been scanned with HELIOS++ \citep{Hanousek2025}.
Although the leaf area distribution of such tree models would need the same validation, they would combine a woody architecture reconstructed from real trees with exact LAI labels.

\paragraph{Virtual laser scanning.}
Besides the tree meshes, the virtual laser scanning may contribute to the domain shift through the distribution of returns per pulse.
The simulation reproduces the mean pulse and return density of the real point clouds, but under foliated canopies, simulated pulses reach the ground about twice as often as real pulses at the same LAI and produce two returns about half as often (Figure~\ref{fig:return-statistics}).
These differences suggest that real foliated canopies lie outside the combinations of return statistics in the training data.
Manufacturers do not publish all scanner parameters \citep{Roberts2020, Tian2021}, so beyond the pulse length and the echo-detection window, which we estimated from the dead zone of the real sensor \citep{Ussyshkin2011}, matching the return statistics of real point clouds from the Low-LAI and the High-LAI season could estimate further parameters without any LAI reference.
Comparing real scans of trees with simulated scans of their reconstructions would help separate the errors of the simulator from those of The Grove meshes.

\paragraph{Machine learning models.}
The hand-crafted feature models and the raw-point encoders can respond in opposite directions to the same change of their inputs.
Removing the return information lowers the uncalibrated model performance of the hand-crafted feature models against HDHP-LAI but raises that of the raw-point encoder PointNet++ (Appendix~\ref{app:returns}).
Matching the return statistics of real point clouds or improving the meshes may likewise affect the two groups in opposite directions.
Improvements of the synthetic data therefore have to be tested with both groups and with repeated training to quantify the variation between runs \citep{Pourdelan2026}.

Hand-crafted statistics and raw points can also be combined in one model.
The fused models of this study, which concatenate the hand-crafted statistics with the features of PointNet++, give uncalibrated predictions between those of the Feature-MLP and PointNet++ (Appendix~\ref{app:tables-fusion}).
On the synthetic test stands, the raw-point encoders reproduce the shape of the vertical LAI profile more closely than the hand-crafted feature models (Table~\ref{tab:profile-shape}).
A model could therefore predict the total LAI from the hand-crafted statistics and only this shape from the raw points, so that its total LAI keeps the scale of the hand-crafted feature models by construction.

\paragraph{Field references.}
The field references limit what can be established under evergreen canopies and for the vertical LAI profile.
At the mixed/coniferous positions, the view zenith angle and the woody offset are transferred from the deciduous positions.
At the three conifer-dominated positions, HDHP-LAI keeps its level in the Low-LAI season, whereas the uncalibrated predictions of the gap-fraction baseline and the trained models decline (Table~\ref{tab:evergreen}).
The predictions of the trained models decline even within the view cone of the field references, where almost all crown returns come from evergreen crowns.
Conifers do change seasonally, in needle-to-shoot ratios that optical instruments do not measure \citep{Chen1996} and in the attenuation of a Douglas fir patch of the same UAV series \citep{Gassilloud2026}.
The trained models and the gap-fraction baseline may therefore be closer to the seasonal course than HDHP-LAI at these positions, which would be consistent with the limits of hemispherical photography under needle clumping \citep{Chianucci2012, Leblanc2005}.
Destructive branch sampling upscaled with terrestrial laser scanning \citep{Lotz2026} or repeated shoot sampling \citep{Chen1996} could provide a field reference for evergreen canopies, and destructive sampling of the leaf area per height class \citep{Sterba2019, Almeida2019} could provide one for the vertical LAI profile.

%% file: sections/conclusion.tex
\section{Conclusion}

Synthetic 3D forest data offer a promising way around the scarcity of field reference data that limits the training of machine learning models for LAI retrieval from LiDAR.
Trained only on simulated UAV LiDAR scans of synthetic trees, the hand-crafted feature models agree more closely with the field reference in a real forest than the gap-fraction baseline, both uncalibrated.
By contrast, the raw-point encoders, which have a higher model performance on synthetic stands, overpredict LAI under foliated canopies, where the domain shift between simulated and real point clouds mainly affects the predictions.
With a linear calibration, for which a few field observations suffice, all trained models agree more closely with the field reference than the calibrated gap-fraction baseline.
Under full foliage, most machine learning models capture spatial variation in LAI more closely than the gap-fraction baseline, although resolving differences in LAI under closed canopies remains challenging for both approaches.

Because the training data are generated with a generic and parametric pipeline, models for other sensors and forest types can be trained on new simulations instead of new field labels.
Validating them, however, requires real data beyond the one temperate forest and the one sensor tested here.
The simulations also provide labels for the vertical LAI profile, which is difficult to measure in the field, but the predicted profiles still need an independent reference on real data.
Besides this validation on real data, future research may focus on making the synthetic forests more realistic, in particular the leaf area distribution and gap structure of the crowns, the understory, and coniferous trees.
Such forests in turn call for a computationally more efficient simulation, from the tree meshes to the virtual laser scanning.

%% file: sections/appendix.tex
\clearpage
\appendix
\makeatletter
\setlength{\@fptop}{0pt}
\setlength{\@fpsep}{8pt plus 2pt}
\setlength{\@fpbot}{0pt plus 1fil}
\makeatother
\renewcommand\thefigure{\thesection.\arabic{figure}}
\renewcommand{\thetable}{\thesection.\arabic{table}}

\section{Study area: the ECOSENSE forest}
\label{app:site}
\setcounter{figure}{0}
\setcounter{table}{0}

\subsection{Location, reference positions and field instruments}
\label{app:site-overview}

\begin{figure}[htbp]
  \centering
  \includegraphics[width=0.85\linewidth]{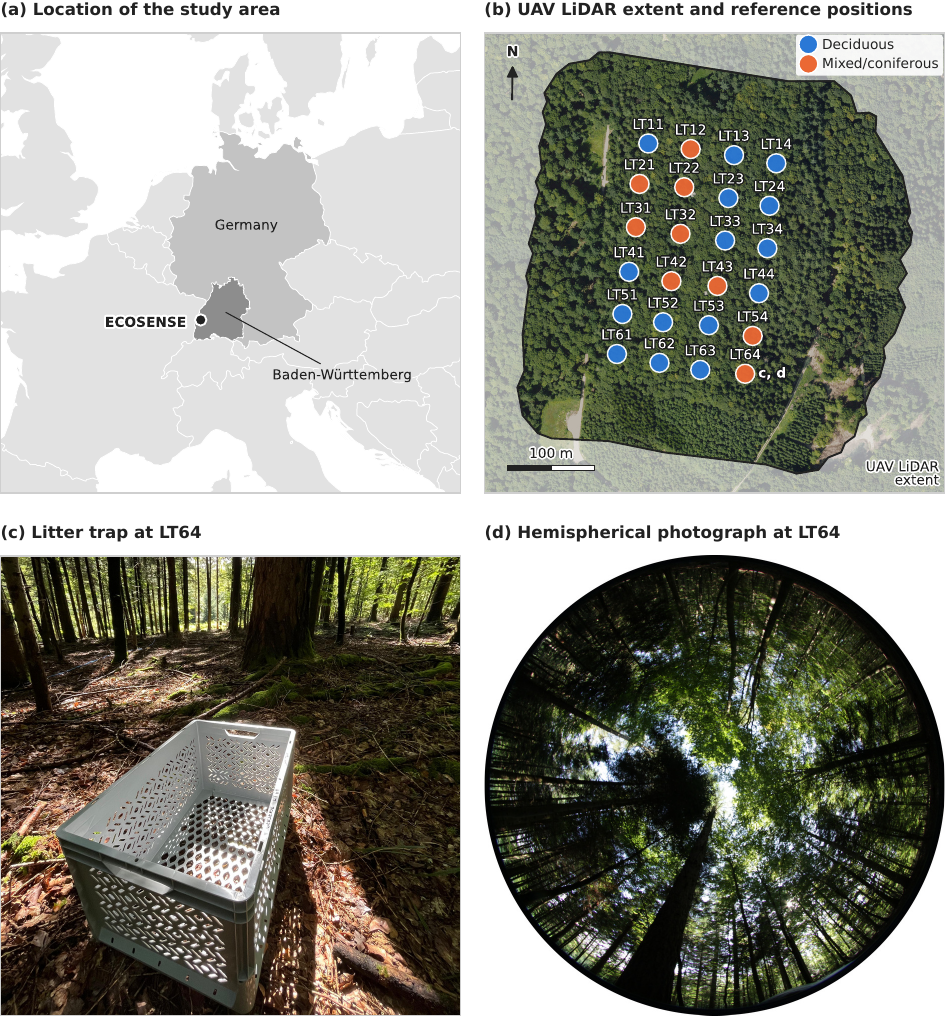}
  \caption{Study area, UAV LiDAR extent, reference positions, and field LAI methods of the ECOSENSE forest.
    (a) Location of the ECOSENSE forest (48.27$^{\circ}$\,N, 7.88$^{\circ}$\,E) in Baden-W\"urttemberg, Germany.
    (b) Extent of the merged UAV LiDAR point cloud of 2024-09-20 on an aerial orthophoto, with the $24$ reference positions, $15$ under deciduous and $9$ under mixed/coniferous canopy, on a nominal 50\,m grid \citep{Lotz2026}.
    Circles mark the canopy cylinders of $10.9$\,m radius over which the predictions are averaged (Section~\ref{sec:samples}).
    (c) Litter trap of 40\,cm $\times$ 60\,cm $\times$ 30\,cm \citep{Lotz2026} at LT64.
    (d) Digital hemispherical photograph (DHP) taken over the litter trap at LT64 on 2024-09-20.
    Orthophoto (DOP20, modified): LGL-BW (2026), dl-de/by-2-0 (www.govdata.de/dl-de/by-2-0), www.lgl-bw.de.}
  \label{fig:ecosense-site}
\end{figure}

Figure~\ref{fig:ecosense-site} shows the study area with the extent of the UAV LiDAR data, the $24$ reference positions and the two field LAI methods (Section~\ref{sec:ecosense}).

The litter traps and hemispherical photographs of Figure~\ref{fig:ecosense-site}c and d yield the two short-term references of autumn 2024.
Litter-trap LAI (LT-LAI, $n=60$) converts the leaf litter collected over the 2024 leaf-fall season to leaf area per unit ground area \citep{Lotz2026}.
Litter traps do not capture the foliage of evergreen conifers, so LT-LAI is used at the $15$ deciduous positions only.
Hemispherical-photo LAI (DHP-LAI, $n=96$) comes from the photographs taken over each trap at every emptying, so it is paired with LT-LAI date for date.
It is processed with a clumping correction and with a leaf-off woody minimum subtracted, each deciduous position's own and the mean of the deciduous positions at the mixed/coniferous ones, which brings it close to a leaf-only quantity \citep{Lotz2026}.
Both series remain the basis of HDHP-LAI: the comparison with LT-LAI set the view zenith angle of the DHP evaluation \citep{Lotz2026}, and DHP-LAI checks the harmonization of HDHP-LAI (Appendix~\ref{app:hdhp-series}).

\subsection{Leaf-off offsets of the field reference}
\label{app:leafoff}

The $9$ mixed/coniferous positions receive the mean leaf-off minimum of the $15$ deciduous positions as their woody offset (Table~\ref{tab:leafoff}; Section~\ref{sec:ecosense}), because the minimum does not scale with the canopy: at the deciduous positions, the 2025/26 minimum shows no relation to the leaf-on maximum of the same season ($R^2=0.011$, $p=0.70$).
The minimum is higher in 2025/26 than in 2024/25 at all $15$ deciduous positions, a rise between two consecutive leaf-off seasons that is unlikely to be woody growth, and optical estimates of the woody-to-total area ratio are known to deviate from destructive measurements \citep{Zou2018}.

\input{tables/leafoff_offsets}

\subsection{HDHP-LAI series of the reference positions}
\label{app:hdhp-series}

\begin{figure}[htbp]
  \centering
  \includegraphics[width=\linewidth]{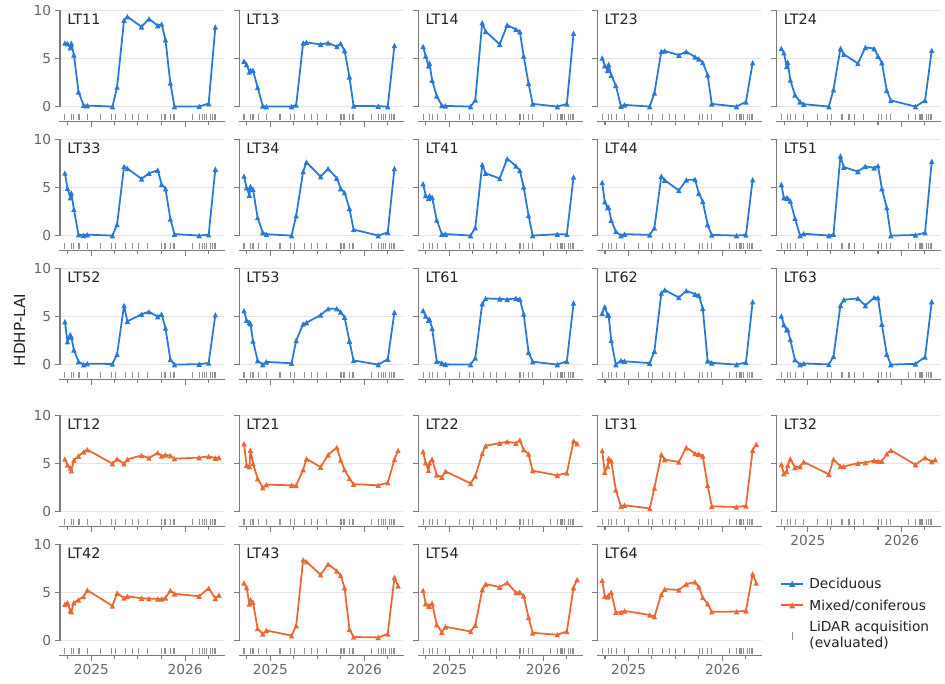}
  \caption{HDHP-LAI series of the $24$ reference positions in the ECOSENSE forest, the $15$ deciduous positions in the upper three rows and the $9$ mixed/coniferous positions in the lower two.
    Markers give HDHP-LAI on the $22$ DHP campaigns from 2024-09-20 to 2026-04-28, plus 2026-05-12 at the mixed/coniferous positions, and lines give the linear interpolation by which HDHP-LAI is paired with the LiDAR acquisition dates.
    Ticks below each series mark the LiDAR acquisition dates between its first and last campaign, on which HDHP-LAI enters the evaluation ($n=600$, $24$ positions on $25$ dates).
    The leaf-off minimum of each season is subtracted (Section~\ref{sec:ecosense}; Table~\ref{tab:leafoff}).}
  \label{fig:hdhp-series}
\end{figure}

At the $15$ deciduous positions, HDHP-LAI follows leaf-out and leaf fall (Figure~\ref{fig:hdhp-series}), and at three of the $9$ mixed/coniferous positions, LT31, LT43 and LT54, it also falls below $1$ LAI unit in the Low-LAI season, whereas at the other six it keeps a high level.

The camera switched from a fixed exposure time to automatic exposure partway through the series to avoid over-exposure under bright sky, and the harmonization puts both parts of the series on one scale (Section~\ref{sec:ecosense}).
We check that the harmonization preserves the measurement scale by comparing HDHP-LAI with DHP-LAI on the $8$ DHP campaigns of autumn 2024 that the two series share.
Regressing DHP-LAI on HDHP-LAI through the origin, pooled over $120$ paired position-date observations at the $15$ deciduous positions between 2024-09-20 and 2024-12-18, returns a factor of $0.98$, so HDHP-LAI runs about $2$\,\% above DHP-LAI.
The harmonization therefore preserves the measurement scale without a correction factor.

\subsection{Agreement between the field references}
\label{app:reference-agreement}

Against LT-LAI ($n=60$, $15$ deciduous positions on $4$ dates), DHP-LAI reaches an $R^2_{1:1}$ of $0.77$, similar to the uncalibrated Feature-MLP and Random Forest and higher than the gap-fraction baseline (Table~\ref{tab:transfer}).
Between the reference positions of one date, their correlation is lowest on 2024-09-20 and rises during leaf fall (Table~\ref{tab:reference-agreement}).

Under full foliage, HDHP-LAI shows consistent differences between the reference positions.
Over the five campaigns from 2025-05-21 to 2025-10-01, its intraclass correlation between the $24$ reference positions (two-way, consistency, single campaign) is $0.82$, with a $95$\,\% interval of $0.68$ to $0.90$ from a bootstrap of the positions.
The intraclass correlation is the share of the variance of HDHP-LAI within a single campaign that is common to all five campaigns.
The campaign of 2024-09-20 correlates with the mean of these campaigns at only $r=0.43$, which suggests that the low correlation of DHP-LAI with LT-LAI on that date is specific to that campaign rather than to the field reference under full foliage.

\input{tables/reference_agreement}

\section{Synthetic mesh generation settings}
\label{app:meshes}
\setcounter{figure}{0}
\setcounter{table}{0}

\begin{figure}[htbp]
  \centering
  \includegraphics[width=\linewidth]{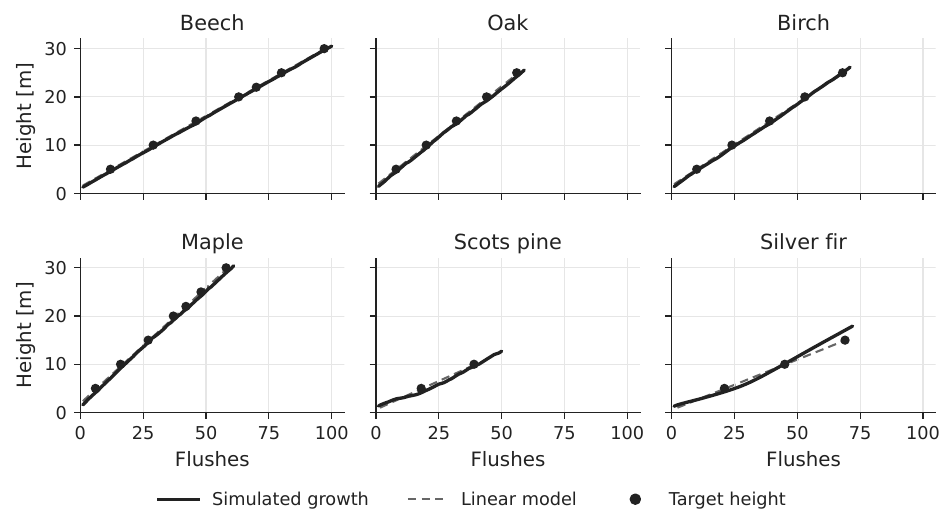}
  \caption{Height against the number of flushes for the six species of the synthetic stands (Table~\ref{tab:stand-inventory-all}).
    The simulated growth is that of one tree per species grown alone in The Grove, beyond the largest count of its species.
    The linear models are fitted to its first $50$ flushes ($49$ recorded for oak) and give the number of flushes for the target heights of the stands; they count flushes from zero and round down, so within that range they assign up to five flushes fewer than the simulated tree needed.}
  \label{fig:growth-curves}
\end{figure}

\texttt{growpy} sets the number of flushes of each tree from its target height with a linear model per species, fitted to the simulated growth of one tree of that species grown alone in The Grove (Figure~\ref{fig:growth-curves}).
Trees that need fewer flushes start correspondingly later, so that all trees of a stand finish together, and the generation log of every stand records the largest count as its number of simulated flushes.
Above the heights that the single trees reached in $50$ flushes, from $11.6$\,m for silver fir to $25.1$\,m for maple, the models are extrapolated, up to $97$ flushes for beech at $30$\,m.
Simulated further, the single trees are between $1.0$\,m below and $2.1$\,m above the target heights at the assigned counts; the largest difference is that of silver fir, whose height growth speeds up over the flushes.
Each meter of target height adds between $2.1$ flushes for maple and $4.8$ for silver fir.
Unlike the height growth of real trees, which slows with age, the simulated height growth hardly slows up to the largest counts.
This growth is a property of The Grove's simulation and not of the linear models that \texttt{growpy} fits to it: in The Grove, a vigorous branch grows by a fixed length in every flush \citep{vanKeulenWybren2025}.

\texttt{growpy} builds every branch of the grown trees, without a minimum branch thickness or age (\texttt{build\_cutoff\_thickness} and \texttt{build\_cutoff\_age} of 0), so no twig, and no leaf on it, is lost with a skipped branch.
Every stand mesh is simplified at one of two settings, a minor and a major reduction, which differ in the mesh resolution and in the share of faces kept per plant part (Table~\ref{tab:meshsettings}; Section~\ref{sec:synth}).
The plant parts follow the naming of \texttt{growpy}, in which \emph{bark} is the stem and the branches and \emph{wood} the woody part of The Grove Twig models, and only the leaf faces enter the LAI labels.

\begin{table}[htbp]
  \centering
  \small
  \caption{Mesh simplification settings, as the share of faces kept per plant part and the resolution as the number of vertices around the tree base.
    Table~\ref{tab:stand-inventory} shows the setting of each stand, chosen so that every stand mesh stays within the 13\,GB cap per object (Section~\ref{sec:synth}).}
  \label{tab:meshsettings}
  \begin{tabular}{lccccccc}
    \toprule
    & \multicolumn{3}{c}{Minor reduction} & & \multicolumn{3}{c}{Major reduction} \\
    \cmidrule(lr){2-4}\cmidrule(lr){6-8}
    Species & bark & wood & leaf & & bark & wood & leaf \\
    \midrule
    Beech       & 0.20 & 0.20 & 0.20 & & 0.05 & 0.05 & 0.15 \\
    Oak         & 0.20 & 0.20 & 0.40 & & 0.10 & 0.05 & 0.25 \\
    Birch       & 0.20 & 0.20 & 0.20 & & 0.10 & 0.10 & 0.06 \\
    Maple       & 0.20 & 0.20 & 1.00 & & 0.10 & 0.04 & 0.90 \\
    Scots pine  & 0.20 & 0.20 & 0.30 & & 0.20 & 0.05 & 0.15 \\
    Silver fir  & 0.20 & 0.20 & 0.40 & & 0.10 & 0.05 & 0.20 \\
    \midrule
    Fruit (all species) & \multicolumn{3}{c}{0.20} & & \multicolumn{3}{c}{0.05} \\
    Resolution [vertices] & \multicolumn{3}{c}{32} & & \multicolumn{3}{c}{16} \\
    \bottomrule
  \end{tabular}
\end{table}

The share of leaf faces kept is set per species, because The Grove tessellates leaf models at different densities and the achievable reduction depends on the leaf shape.
A simple elliptical birch leaf keeps as little as 6\,\% of its faces, whereas a lobed maple leaf keeps most of them (Table~\ref{tab:meshsettings}).
At the minor reduction, the needles of a silver fir drop from a median of $10$ to $3$ faces and keep 99.8\,\% of their area.

The minor reduction keeps more than $99$\,\% of the leaf area of every species, and the major reduction keeps $96$ to $101$\,\% for the four species of the stands it was applied to (Table~\ref{tab:leaf-area-kept}; Figure~\ref{fig:mesh-simplification}).

\input{tables/mesh_leaf_area}

\section{Virtual laser scanning settings}
\label{app:vls}
\setcounter{figure}{0}
\setcounter{table}{0}

Table~\ref{tab:vls} lists the settings of the simulated Zenmuse~L2 and their sources (Section~\ref{sec:synth}).
HELIOS++ models a circular beam whose divergence is the full angle at the $1/e^2$ intensity points, so the minor axis of the specified $0.2\,\mathrm{mrad} \times 0.6\,\mathrm{mrad}$ beam, taken as full width at half maximum, enters as $0.34$\,mrad.
The scan script that applies these settings in HELIOS++ is released with the code of this study (Code and data availability).

\input{tables/vls_parameters}

We estimated the dead zone, which the pulse length and the echo-detection window set in HELIOS++ (Section~\ref{sec:synth}), as the 1st percentile of the range separation between consecutive returns of the same pulse.
In $16$ ECOSENSE point clouds, from four deciduous positions on two dates of each season, it was $1.13$\,m, and between $1.12$ and $1.19$\,m in every point cloud.
The original scans of the $73$ synthetic stands, with the default $4$\,ns pulse and $1$\,ns window, gave only $0.36$ to $0.41$\,m.
In a trial on two of these stands, with the window kept at a quarter of the pulse length as in the default setting, only the $10$\,ns pulse among $8$, $10$ and $12$\,ns came within $0.02$\,m of the real dead zone, and all $73$ stands were rescanned with it, which gave $1.05$ to $1.24$\,m.

\begin{figure}[htbp]
  \centering
  \includegraphics[width=\linewidth]{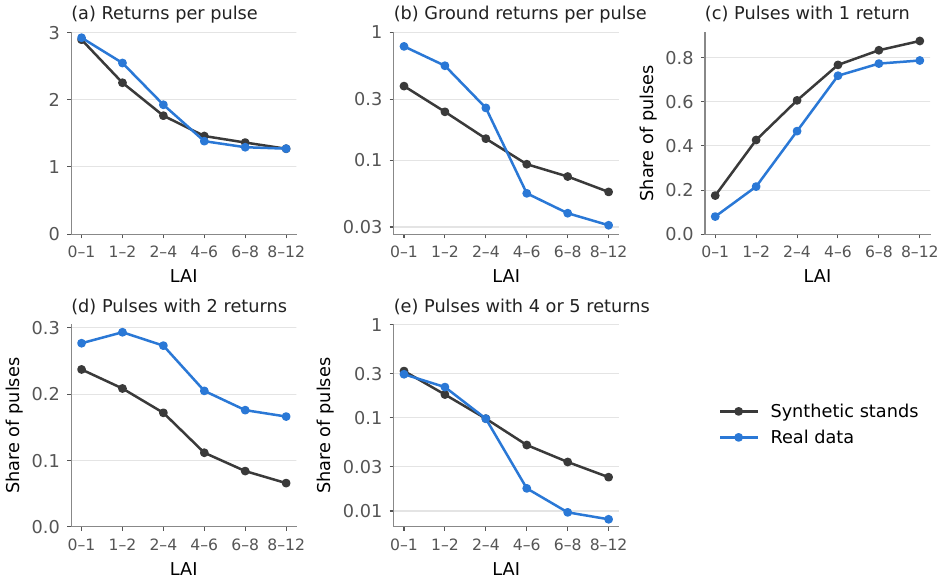}
  \caption{Return statistics per pulse by LAI, for the interior prediction columns of the synthetic stands, binned by their label LAI, and the $15$ deciduous ECOSENSE positions, binned by the HDHP-LAI of each position-date.
    An LAI below $1$ corresponds mostly to dates of the Low-LAI season, and an LAI above $4$ mostly to dates of the High-LAI season.}
  \label{fig:return-statistics}
\end{figure}

The number of returns per pulse did not enter the choice of the pulse length and therefore serves as a check (Figure~\ref{fig:return-statistics}).
With the interior synthetic prediction columns (defined below) binned by their LAI label and the samples of the deciduous ECOSENSE positions by HDHP-LAI, the default pulse produced $15$ to $28$\,\% more returns per pulse than the real sensor in every LAI bin.
The $10$\,ns pulse lies within $6$\,\% of the real sensor below an LAI of $1$ and above an LAI of $4$, and $8$ to $12$\,\% below it in between, an LAI range that the ECOSENSE acquisitions cover mainly in the LAI transition seasons.
The distribution of returns per pulse still differs: under foliated canopies, the simulation produces more single-return and fewer two-return pulses than the real sensor, and in leaf-off canopies fewer ground returns per pulse, which is consistent with leafless synthetic wood that is more opaque than real wood.

\begin{figure}[htbp]
  \centering
  \includegraphics[width=\linewidth]{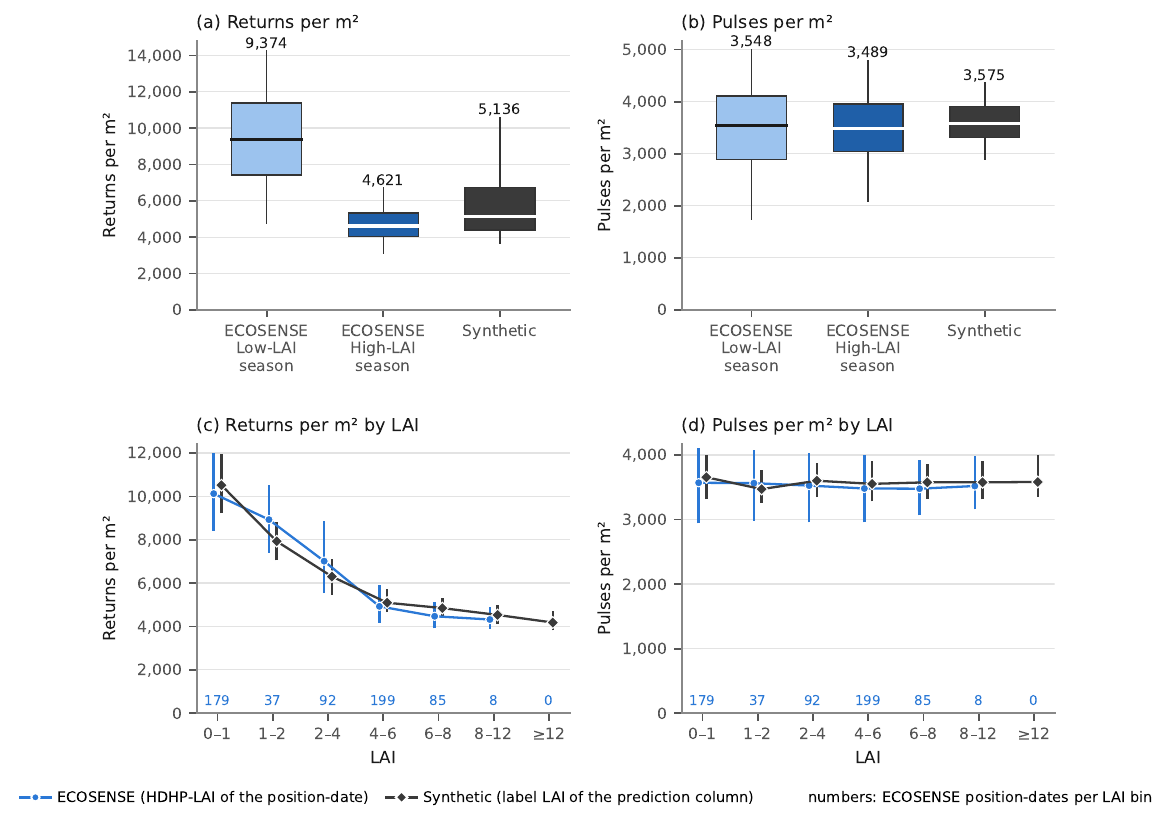}
  \caption{Point density of the synthetic and the real ECOSENSE point clouds per 2\,m $\times$ 2\,m prediction column, counting all returns and the pulses as first returns.
    (a, b) Distributions over the ECOSENSE columns of the $11$ dates of the Low-LAI and the $21$ dates of the High-LAI season ($24$ reference positions, $109$ columns each) and over the $2{,}185$ interior columns of $64$ synthetic stands.
    Boxes span the interquartile range and whiskers the 5th to 95th percentile, and the line and the value mark the median.
    (c, d) Medians (markers) and interquartile ranges (bars) per LAI bin, with the synthetic columns binned by their label LAI and the ECOSENSE columns by the HDHP-LAI of their position-date.
    The numbers at the bottom give the ECOSENSE position-dates per bin ($n=600$).}
  \label{fig:point-density}
\end{figure}

The synthetic point clouds have the pulse density of the ECOSENSE acquisitions and, at matched LAI, also their return density (Figure~\ref{fig:point-density}).
Both are counted per prediction column, around each ECOSENSE reference position and in the interior columns of the synthetic stands.
The interior columns lie at least $6$\,m ($8$\,m in stands with a target height of $25$\,m or more) from open canopy, because the margins of the synthetic tree clusters are open on one side, whereas the ECOSENSE columns lie in closed forest, and the nine stands with a target height of $5$\,m hold none.
In every LAI bin, the synthetic pulse density lies within $3$\,\% of the real one, and from an LAI of $0$ to $12$, the median synthetic return density lies within $11$\,\% of the real one.
Because this binning pairs the leaf area of a 2\,m column with the effective, plot-scale HDHP-LAI, which includes wood, it supports the common decline of the return density with LAI more than the agreement in any single bin.

At a constant pulse density, the return density of the ECOSENSE point clouds doubles from the High-LAI to the Low-LAI season (Figure~\ref{fig:point-density}).
Because HDHP-LAI covers only $25$ of the $38$ dates, the seasons of this comparison are assigned from the mean LAI of the gap-fraction baseline over the $15$ deciduous positions on each date, which agrees with the assignment of Section~\ref{sec:ecosense} on $23$ of the $25$ dates with HDHP-LAI.
The synthetic flight path reproduces the pulse density around the reference positions, which is higher than over the whole $17$\,ha survey of Section~\ref{sec:ecosense}, with $3{,}483$ against $2{,}486$ pulses per m$^2$ on 2024-09-20.

\section{Model and training configuration}
\label{app:config}
\setcounter{figure}{0}
\setcounter{table}{0}

The configurations of all trained models are chosen empirically (Table~\ref{tab:modelconfigs}), so a hyperparameter search on validation stands that cover the height range of the real forest may improve their model performance.

\subsection{Model architectures}
\label{app:architectures}

\begin{figure}[htbp]
  \centering
  \includegraphics[width=\linewidth]{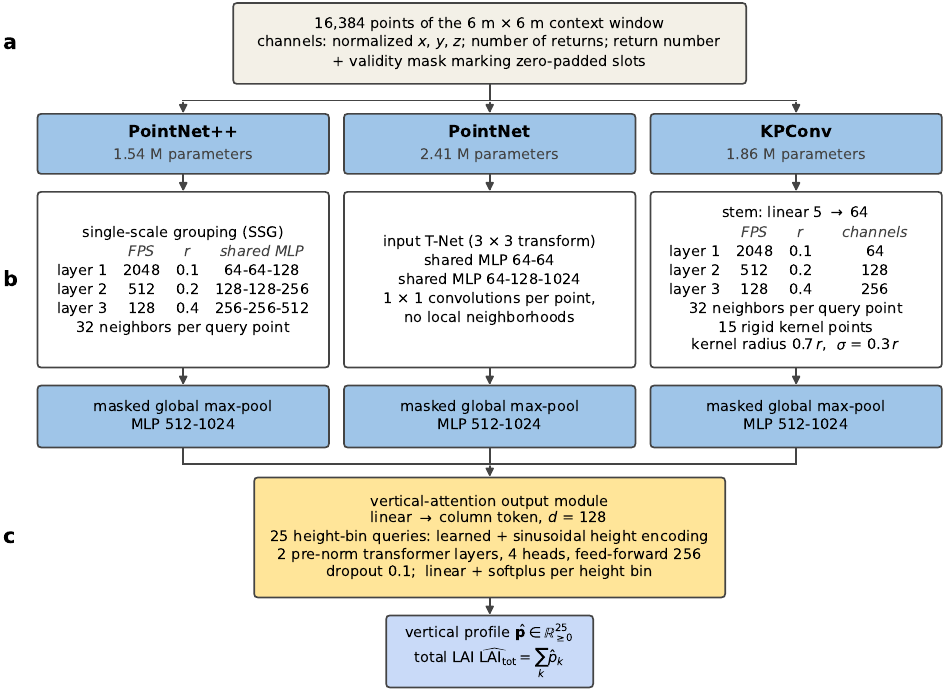}
  \caption{The raw-point encoders: the shared input in (a), the three encoder operators in (b) and the shared output module in (c), shown in detail in Figure~\ref{fig:vertical-attention}.
    FPS is farthest-point sampling, and the radii are in the anisotropic normalized frame of Appendix~\ref{app:architectures}.}
  \label{fig:arch-point}
\end{figure}

\begin{figure}[htbp]
  \centering
  \includegraphics[width=\linewidth]{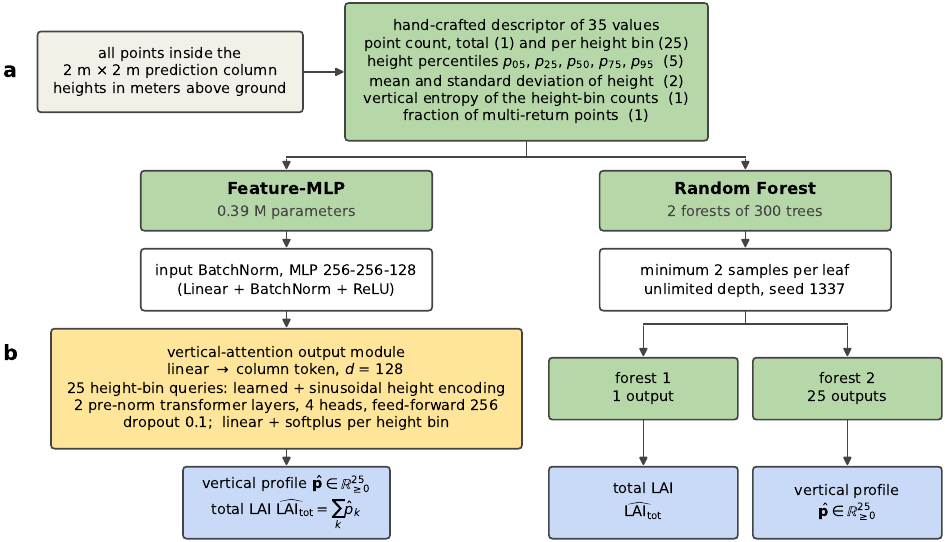}
  \caption{The hand-crafted feature models: the 35-dimensional descriptor in (a) and the two learning algorithms fitted on it in (b).
    The descriptor is built in meters above ground, so it is invariant to the per-sample normalization of the point inputs, and the Random Forest fits the total and the profile with two separate forests.}
  \label{fig:arch-hand}
\end{figure}

Figures~\ref{fig:arch-point} and~\ref{fig:arch-hand} show the two model groups, and Table~\ref{tab:modelconfigs} lists the input, the encoder or learning algorithm and the trained size of every compared model.

PointNet \citep{Qi2017a}, trained as a control and reported only in the appendix, applies a shared multilayer perceptron to every point and pools the result into one global feature, so unlike PointNet++ \citep{Qi2017} it does not consider local point structure.
The comparison is built on PointNet++, because leaf area is organized locally, in foliage clumped in shoots, branches and crowns \citep{Chen1997}.
PointNet has a lower model performance than PointNet++ on synthetic stands, and on real data both have a negative uncalibrated $R^2_{1:1}$ against HDHP-LAI and calibrated $R^2_\text{fit}$ values within $0.02$ of each other against every reference (Tables~\ref{tab:synthetic} and~\ref{tab:transfer}).

\begin{figure}[htbp]
  \centering
  \includegraphics[width=\linewidth]{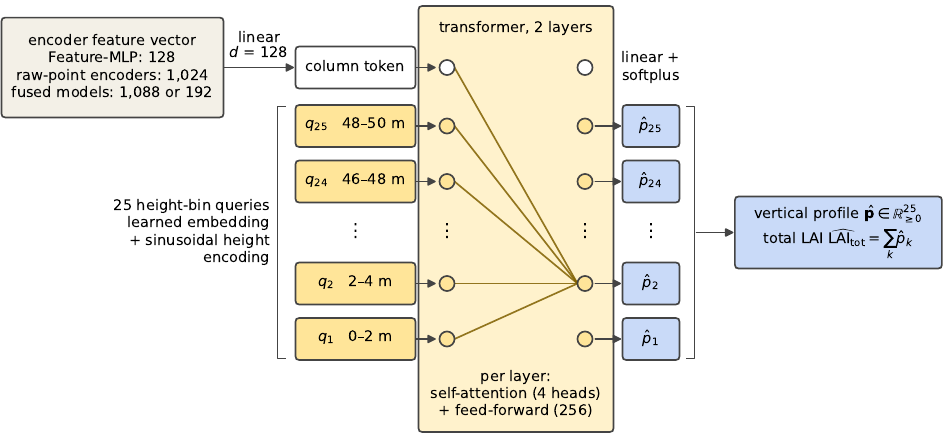}
  \caption{The vertical-attention output module shared by all neural models (Section~\ref{sec:m-training}).
    The feature vector of the encoder is linearly projected to a column token of $d=128$ values.
    Each of the $25$ height bins enters as a query, the sum of a learned embedding and a sinusoidal encoding of the bin height, which is identical for every sample.
    Two transformer layers, each with self-attention over all $26$ tokens (4 heads) and a feed-forward network (256 units), update the tokens jointly.
    In self-attention, each token is updated with a weighted combination of all tokens, with weights computed from the tokens themselves, as drawn for the query of bin 2.
    A linear map and a softplus function, a smooth approximation of $\max(0,x)$, convert each updated query into the non-negative partial LAI $\hat p_k$ of its bin, and the total LAI is their sum.}
  \label{fig:vertical-attention}
\end{figure}

All neural models share one output module (Section~\ref{sec:m-training}, Figure~\ref{fig:vertical-attention}), so their architectures differ only in what feeds it.
PointNet++ and KPConv also share the three-stage downsampling schedule, the neighbor count and the global stage (Figure~\ref{fig:arch-point}), so that their comparison isolates the encoder operator.
We use the single-scale variant of PointNet++, because the multi-scale variant was introduced chiefly to handle non-uniform point density \citep{Qi2017}, and the fixed-size $16{,}384$-subsampling already equalizes the point count of every sample.
The radii are given in the normalized model frame, whose horizontal unit is the 6\,m context width and whose vertical unit is the 50\,m column height, so a neighborhood ball of radius $r$ spans $6r$\,m horizontally and $50r$\,m vertically.

The descriptor of the hand-crafted feature models consists of $35$ values: the total point count, the point count in each of the $25$ height bins, the 5th, 25th, 50th, 75th and 95th height percentiles, and the mean and standard deviation of height (Figure~\ref{fig:arch-hand}a).
Two further values describe the canopy structure, the Shannon entropy of the height-bin counts, which measures how evenly the returns are spread over height, and the fraction of points from pulses with more than one return, a proxy for canopy penetration.

\input{tables/model_configs}

\subsection{Fusion of hand-crafted features and PointNet++}
\label{app:fusion}

The fused models test whether a model that receives both the hand-crafted descriptor and the raw points combines the model performance of PointNet++ on synthetic stands with the uncalibrated model performance of the hand-crafted feature models on real data (Section~\ref{sec:challenges}).

\begin{figure}[htbp]
  \centering
  \includegraphics[width=\linewidth]{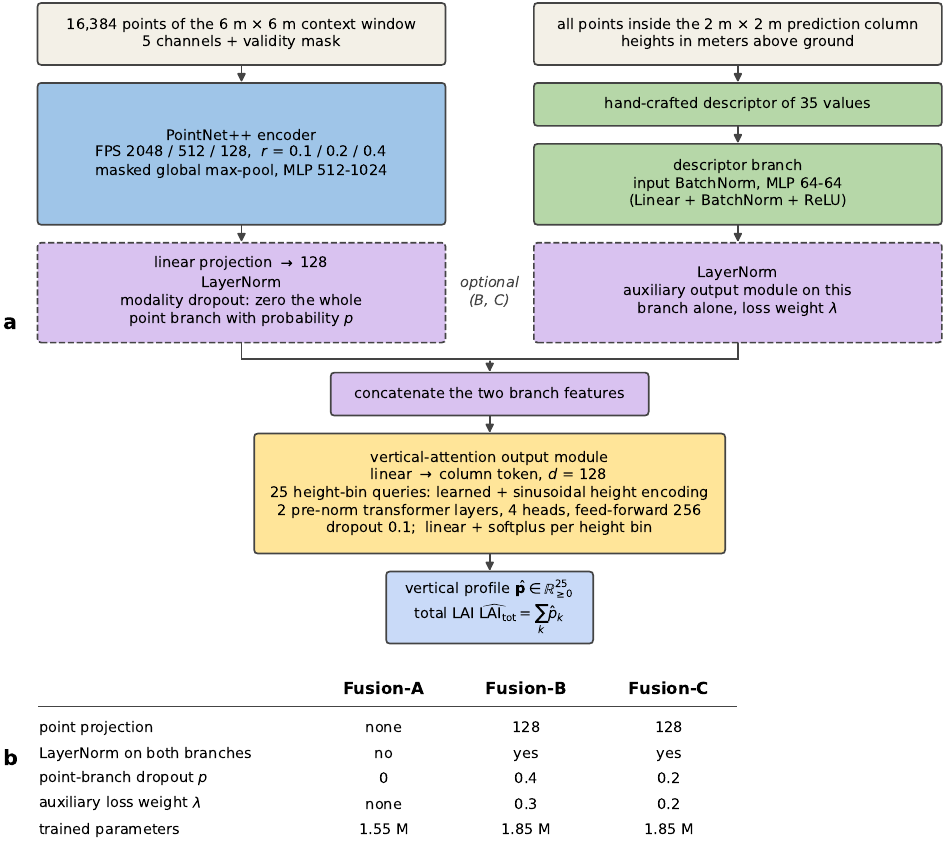}
  \caption{The fused models: late fusion of the PointNet++ global feature with the encoded descriptor in (a), and the three configurations in (b), with dashed boxes for the stages that Fusion-B and Fusion-C add.
    The point branch is the PointNet++ encoder of Figure~\ref{fig:arch-point}, and the descriptor of Figure~\ref{fig:arch-hand} is encoded by a smaller multilayer perceptron than in the Feature-MLP.}
  \label{fig:arch-fusion}
\end{figure}

The fused model concatenates the global feature of the unchanged PointNet++ encoder (Section~\ref{sec:m-point}) with the hand-crafted descriptor (Section~\ref{sec:m-hand}), encoded by a two-layer perceptron of width $64$, before the shared output module (Figure~\ref{fig:arch-fusion}).
Fusion-A is this plain concatenation, whereas Fusion-B and Fusion-C add a projection of the point feature, layer normalization of both branches, dropout on the whole point branch and an auxiliary output module on the descriptor branch alone.
Fusion-B and Fusion-C differ only in the dropout rate and the weight of the auxiliary loss (Table~\ref{tab:modelconfigs}), so they form a regularization sweep rather than two architectures (results in Appendix~\ref{app:tables-fusion}).

\subsection{Stand-level data splits}
\label{app:splits}

The synthetic stands are split into training, validation, and test partitions at the \emph{stand} level, in nominal $70/15/15$\,\% proportions, realized as $36/8/7$ of the $51$ stands.
Splitting by stand prevents leakage, because samples are extracted on a sliding window and neighboring prediction columns within a stand overlap in their context windows, so no prediction column from a stand appears in more than one partition.
The augmentation variants enter the split with their parent stand for independent partitions.

\subsection{Training protocol}
\label{app:training}

All neural models share one protocol, so that differences between them are attributable to the encoder or the feature set.
Optimization uses AdamW (learning rate $5\times10^{-4}$, weight decay $10^{-4}$) for 40 epochs at batch size 32 on each of two GPUs, so 64 samples per step, with a cosine learning-rate schedule, a 5-epoch linear warm-up, and a floor at 1\,\% of the peak rate.
Training runs in \texttt{bfloat16} mixed precision with gradient clipping at a global norm of 5.0, and an exponential moving average of the weights (decay 0.999) is maintained and used for evaluation.

The loss on both outputs is a Huber loss ($\delta=0.2$), which is quadratic for deviations up to $\delta$ and linear beyond.
The two terms are weighted $5{:}2$ in favor of the vertical profile, with the total LAI compared as $\log(1+x)$, which accommodates its long-tailed distribution and values of zero, and the profile compared on the untransformed values.
Height bins above the canopy top are down-weighted by a factor of $20$ instead of masked, so that the many empty bins of a short stand do not dominate the gradient.
Every epoch passes once over all training samples in random order, so the skewed distribution of total LAI enters the loss unweighted.
The configuration files also specify inverse-frequency weights over ten LAI strata, which the two-GPU training of every reported model replaces with this uniform sampling.

Samples with fewer than $16{,}384$ returns are filled to length with zeros, which are flagged and ignored in the model training and evaluation.
That filling is needed for about $2$\,\% of the synthetic test samples and for $0.1$\,\% of the real ECOSENSE samples.

\subsection{Height shift and canopy-top mask}
\label{app:zshift}

The height shift moves the points and the partial LAI of a prediction column upward by the same even number of meters, so that the label moves by whole height bins and stays aligned with the points (Section~\ref{sec:augmentation}).
Each of the $2{,}374$ columns of the seven training and two validation stands with a target height of $25$ or $30$\,m receives one shifted copy, with the canopy tops kept at or below $46$\,m, so that $855$ of the $6{,}043$ training columns hold leaf area at or above $30$\,m, against $7$ of $4{,}174$ without the shift.
With the three rotations and five thinnings of every column, the shifted copies raise the training partition from $37{,}566$ to $54{,}387$ samples, whereas the test partition of $4{,}410$ samples is not shifted.

The canopy-top mask sets the partial LAI of every height bin above the highest bin of the prediction column that holds at least three returns to zero, with the returns counted over all points of the sample before the $16{,}384$-point subsampling.
In the neural models the mask acts inside the forward pass, so the loss is computed on the masked profile and the predicted total LAI is the sum of its bins.
The Random Forest masks its predicted profile and keeps the prediction of its total-LAI model, which it sets to zero only when no bin of the column holds three returns.
The mask removes practically no leaf area from the synthetic labels, of which a share of $4\times10^{-7}$ lies in the masked bins.

\section{Gap-fraction baseline parameters}
\label{app:baseline}
\setcounter{figure}{0}
\setcounter{table}{0}

\subsection{Beam zenith angle and extinction coefficient}
\label{app:baseline-k}

Following \citet{Zeng2026}, the beam zenith angle $\theta$ is measured from the scan angle that the LAS files record for every return (Section~\ref{sec:baseline}), and nadir incidence ($k=0.5$) instead of the measured angle would overstate LAI by about $7$\,\%.
The spherical leaf-angle distribution behind $G(\theta)=0.5$ is also the assumption of \citet{Zeng2026}, so both retrievals estimate the same quantity.
This leaf-angle distribution is nonetheless the least certain of the assumptions, because $k$ ranges from $0.54$ for a spherical to $1.0$ for a planophile distribution at this beam angle, and retrieving $k$ from the LiDAR data itself \citep{Ma2017} is beyond the scope of this comparison.

\subsection{Plot-scale inversion}
\label{app:baseline-bulk}

The inversion is applied once per cylinder, to the gap fraction of the whole canopy.
A layered inversion after \citet{MacArthur1969} would apply Eq.~\ref{eq:invert} to the gap fraction below each height layer and take the differences between successive layers as a vertical profile, but its per-layer estimates sum exactly to the plot-scale value of Eq.~\ref{eq:invert}, so it would not change the comparison.

\subsection{Clumping index and woody-to-total area ratio}
\label{app:baseline-constants}

The adopted $\alpha=0.35$ lies within the $0.03$ to $0.41$ reported across earlier studies \citep{Zou2018}, and $\Omega=0.85$ within the $0.6$ to $0.9$ of stand-level indices measured by terrestrial laser scanning in $38$ boreal, hemiboreal and temperate European stands \citep{Schraik2023}.
Temperate deciduous stands lie toward the lower end of this range, which also excludes clumping finer than the $20$\,cm scale at which it was resolved, so a dense beech canopy is likely more clumped than $\Omega=0.85$ assumes.
\citet{Lotz2026} corrected hemispherical photographs at this site for clumping, and the corrected retrieval tracked the litter traps closely once the view zenith angle was restricted to $20^{\circ}$ ($R^2=0.88$), which supports a clumping correction here but does not fix a value of $\Omega$.
We do not estimate $\alpha$ from the plant area of each position in the Low-LAI season, because this requires a leaf-off flight over a deciduous canopy and is therefore not generally applicable.

\subsection{Sensitivity to the clumping index and the woody-to-total area ratio}
\label{app:baseline-sweep}

\begin{figure}[htbp]
  \centering
  \includegraphics[width=\linewidth]{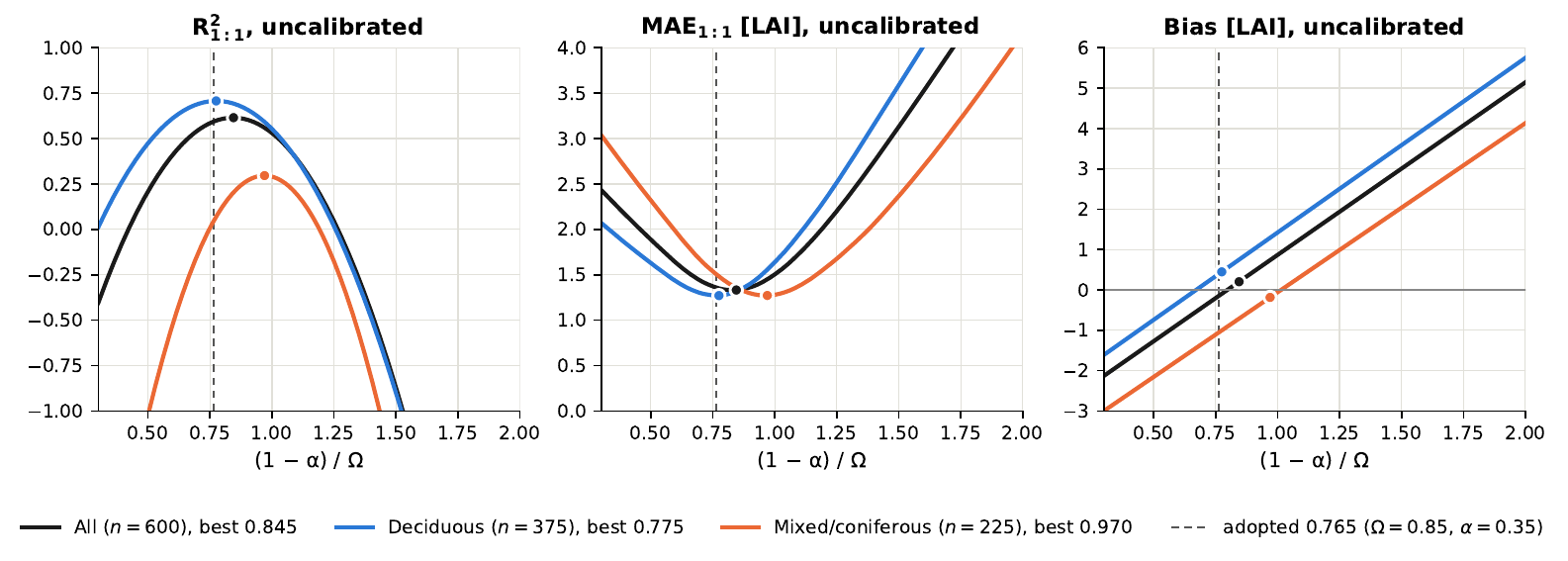}
  \caption{Uncalibrated gap-fraction baseline against HDHP-LAI as a function of the correction factor $(1-\alpha)/\Omega$, over all $24$ reference positions ($n=600$), the $15$ deciduous ($n=375$) and the $9$ mixed/coniferous positions ($n=225$), each on $25$ dates.
    Dots mark the best factor of each group, the dashed line the adopted $0.765$ ($\Omega=0.85$, $\alpha=0.35$).
    Bias is mean(prediction $-$ reference) in LAI units.}
  \label{fig:gapfactor}
\end{figure}

Only the product $(1-\alpha)/\Omega=0.765$ enters Eq.~\ref{eq:chain}, so the two constants cannot be separated, and the sensitivity analysis varies that product from $0.300$ to $2.000$ against HDHP-LAI, separately for each group of positions (Table~\ref{tab:gapfactor}, Figure~\ref{fig:gapfactor}).

At the $15$ deciduous positions, the adopted factor is close to the best one, and tuning it would raise the uncalibrated $R^2_{1:1}$ of the baseline by less than $0.001$ (Table~\ref{tab:gapfactor}).
At the $9$ mixed/coniferous positions, the best factor of $0.970$ corresponds to $\Omega=0.67$ at the adopted $\alpha$, or to $\alpha=0.18$ at the adopted $\Omega$.
A larger factor there is consistent with the stronger stand-level clumping of conifer forests \citep{Schraik2023} and with a woody-to-total area ratio below the adopted $0.35$, such as the $0.08$ reported for a Douglas fir stand \citep{Gower1999}, but these data do not separate clumping from woody area.
The best factor also lies close to the mean $(1-\alpha)/\Omega$ of $1.00$ that \citet{Fang2021} reports for boreal conifer stands, with $\Omega$ measured above the shoot scale.
The best factor of a group is a compromise between its reference positions, because the factor that removes the mean bias of a single position ranges from $0.69$ to $1.51$ among the nine mixed/coniferous positions, against $0.51$ to $0.92$ among the $15$ deciduous positions.
Each best factor is fitted to the reference it is scored against, so it is an upper bound on the uncalibrated baseline, and in all three groups this bound is below the uncalibrated $R^2_{1:1}$ of the Feature-MLP (Table~\ref{tab:gapfactor}).

Because the product enters Eq.~\ref{eq:chain} as a constant factor, as does $G(\theta)$ in Eq.~\ref{eq:invert}, the linear calibration of Section~\ref{sec:calibration} absorbs it exactly, and the calibrated metrics of the baseline do not depend on $\Omega$, $\alpha$ or $G(\theta)$ within a group of positions.
Separate constants for the two groups would, by contrast, change the calibrated metrics over all $24$ reference positions, because no single factor would then rescale both groups.

\input{tables/gap_fraction_factor}

\subsection{Missed-gap correction}
\label{app:baseline-zeng}

The missed-gap correction of \citet{Zeng2026} applies the gap-size distribution theory of \citet{Chen1995} separately to the gaps between and within tree crowns, fits both parts in each canopy cylinder to the gap fractions of the first returns and of all returns, and is weighted by $w=\max(1-\mathrm{NPQI},0)$, where the Normalized Penetration Quality Index (NPQI) is computed from the numbers of first, second and later returns.
Besides these returns, the correction needs three inputs that the LAS files do not record: the footprint diameter $\lambda_f$, the crown width $W_c$ and the width $W_l$ of the foliage elements.
For $\lambda_f$, we evaluate both the equal-area diameter of $4.2$\,cm of the footprint reported for these flights, $2.4\,\mathrm{cm} \times 7.2\,\mathrm{cm}$ at $60$\,m, and the $2.1$\,cm that the specified beam divergence alone gives \citep{Gassilloud2026}, because \citet{Zeng2026} derive their footprints from the beam divergence alone.
We take $W_c=3.04$\,m from \citet{Zeng2026} and $W_l=11$\,cm, the middle of the $10$ to $12$\,cm that they fitted against field LAI in a broad-leaved forest, about twice the $5$\,cm of their measured leaves.
Because the foliage elements at the mixed/coniferous positions are conifer shoots, with measured characteristic widths of $3$ to $6$\,cm in boreal stands \citep{Chen1996}, we also evaluate a single-leaf element width of $5$\,cm (Table~\ref{tab:missedgap}).
The crown width is immaterial at the reported footprint, because $6$ or $10$\,m instead of $3.04$\,m changes no predicted LAI by more than $0.001$ LAI units.

The correction acts mainly under foliage: its weight $w$ is positive at every reference position on every acquisition from May to September, at about half of the canopy cylinders in April, October and November, and on no acquisition from December to March.
On the $5$ of these acquisitions within the HDHP-LAI record ($n=120$, $24$ reference positions), the baseline without the correction already has an uncalibrated bias of $-1.10$ LAI units against HDHP-LAI, which the correction increases to between $-1.22$ and $-1.44$ LAI units.
Every input set therefore lowers the uncalibrated $R^2_{1:1}$ and raises the $\mathrm{MAE}_{1:1}$ in both canopy groups against HDHP-LAI and DHP-LAI, and at the deciduous positions against LT-LAI.
Unlike the factor $(1-\alpha)/\Omega$ (Appendix~\ref{app:baseline-sweep}), the correction varies between canopy cylinders, so the linear calibration does not absorb it, but it changes the calibrated $R^2_\text{fit}$ by at most $0.011$ against any reference.
At the $15$ deciduous positions, the correction with the larger footprint would raise the calibrated $R^2_\text{fit}$ of the baseline against HDHP-LAI from $0.86$ to $0.87$, still below the $0.90$ of the Feature-MLP.

\input{tables/missed_gap}

\subsection{Return-based and pulse-based gap fraction}
\label{app:gap-variants}

Besides the adopted gap fraction, which counts returns (Eq.~\ref{eq:gap}), three definitions are evaluated under the adopted constants (Table~\ref{tab:gap-variants}): returns weighted by the inverse of the number of returns of their pulse, returns below $1.8$\,m per pulse, with the pulses counted as first returns, and first returns alone.
In the Low-LAI season at the $15$ deciduous positions, a pulse has $2.94$ returns on average, and the effective PAI is $2.47$ from all returns but $0.46$ per pulse, whereas in the High-LAI season, at $1.30$ returns per pulse, the two forms differ little.
With the gap fraction per pulse, the bias of the baseline in the Low-LAI season at these positions falls from $1.74$ to $0.20$ LAI units.
The constants were not adapted to each definition, so the uncalibrated metrics reflect both the definition and the adopted factor, whereas $R^2_\text{fit}$ does not depend on the factor.

\input{tables/gap_variants}

\section{Side experiments}
\label{app:side}
\setcounter{figure}{0}
\setcounter{table}{0}

\subsection{View-cone evaluation}
\label{app:cone}

The view-cone evaluation aggregates the predictions of the four trained models over the $20^{\circ}$ view cone of the field references instead of the canopy cylinder (Section~\ref{sec:samples}).
The cone has a vertical axis and its apex at the camera, assumed $1.0$\,m above the DTM at the reference position, and a 2\,m height bin of a prediction column counts as inside it if its center lies above the camera and within $20^{\circ}$ of the axis.
Because only the $109$ prediction columns of the canopy cylinder enter, the cone is truncated to the cylinder from about $30$\,m above the camera.
The cone LAI is the sum over the 2\,m layers above the camera of the mean partial LAI of the bins inside the cone, which is the LAI of a horizontally uniform canopy with the mean leaf area density of the cone at every height.
The profile of each Random Forest column is rescaled to its total LAI, because the Random Forest predicts the two with separate forests, and the gap-fraction baseline, which has no vertical profile, keeps the cylinder.

Within the view cone, the calibrated $R^2_\text{fit}$ against HDHP-LAI is higher than in the cylinder for PointNet++ and KPConv, whereas the uncalibrated $R^2_{1:1}$ is lower for every trained model (Table~\ref{tab:cone}).
The calibrated increase comes from the mixed/coniferous positions, where the $R^2_\text{fit}$ of PointNet++ rises from $0.67$ to $0.71$.
Uncalibrated within the cone, the Feature-MLP keeps a higher $R^2_{1:1}$ than the baseline against all three references, whereas the Random Forest matches the baseline against HDHP-LAI and falls below it against DHP-LAI.
Calibrated within the cone, the Feature-MLP and the Random Forest have an $R^2_\text{fit}$ against DHP-LAI similar to that of the baseline, whereas against LT-LAI the $R^2_\text{fit}$ of all four trained models is at least that of the baseline.

The cone scores depend more on the half-angle, varied from $15$ to $30^{\circ}$, than on the camera height, varied from $0.5$ to $1.5$\,m, which changes $R^2_\text{fit}$ against HDHP-LAI by at most $0.008$.
From $30$ to $15^{\circ}$, the uncalibrated $R^2_{1:1}$ of the Feature-MLP against HDHP-LAI decreases from $0.77$ to $0.72$, whereas the calibrated $R^2_\text{fit}$ of the Feature-MLP and PointNet++ increases to $0.85$.
Without the rescaling, the profiles of the Random Forest would sum to $0.57$ LAI units more than its total-LAI prediction on average.

\input{tables/cone_vs_cylinder}

\subsection{Training with fully foliated stands}
\label{app:foliation}

The full stand set (Table~\ref{tab:stand-inventory-all}) adds the $22$ fully foliated stands to the $51$ training stands of Table~\ref{tab:stand-inventory}, which raises the leaf area of the stands and of the samples (Table~\ref{tab:datasets}).
The full set was split by stand in the same nominal proportions as the training set, as $51/11/11$ of its $73$ stands (Appendix~\ref{app:splits}).

\input{tables/stand_inventory_all}

\input{tables/dataset_subsets}

The foliation cap raises the uncalibrated $R^2_{1:1}$ and the calibrated $R^2_\text{fit}$ and lowers the $\mathrm{MAE}_\text{fit}$ of every model against every reference, and it lowers the overprediction of the Random Forest and PointNet++ (Table~\ref{tab:subset-full}).
The bias of the Feature-MLP is small on both stand sets and shifts downward with the cap, for example from $0.48$ to $0.08$ LAI units against HDHP-LAI.
On both stand sets, the two hand-crafted feature models have a higher uncalibrated $R^2_{1:1}$ than PointNet++ against every reference.
We therefore adopt the foliation cap for every reported model, which lowers the leaf density of the training stands but retains the crown structure of all six species, deciduous and coniferous alike (Section~\ref{sec:synth}).

\input{tables/subset_selection_full}

\subsection{Return-channel ablation}
\label{app:returns}

The two per-point return channels and the multi-return fraction of the descriptor, which form the return information of the inputs, differ between the simulated and the real point clouds (Table~\ref{tab:returndist}).
With each real sample binned by the LT-LAI of its reference position and date, the source pulse of an average point has the same number of returns in both domains over all bins, but fewer in the simulation below an LAI of $2$ and slightly more at an LAI of $5$ to $6$.
The simulation also has about a third more points from five-return pulses and a lower multi-return fraction of the descriptor.

\input{tables/return_distributions}

The Feature-MLP, the Random Forest and PointNet++ were retrained without any return information, neither the per-point channels nor the multi-return fraction (Table~\ref{tab:returnchannels}).
The removal changes the uncalibrated transfer of the two model groups in opposite directions.
Against HDHP-LAI, the uncalibrated $R^2_{1:1}$ falls from $0.77$ to $0.23$ for the Feature-MLP, whereas that of PointNet++ rises from $-0.93$ to $-0.05$.
On synthetic stands, the removal lowers the $R^2_{1:1}$ of the two hand-crafted feature models much more than that of PointNet++.
Against DHP-LAI and LT-LAI, every model changes in the same direction as against HDHP-LAI, except the uncalibrated $R^2_{1:1}$ and $\mathrm{MAE}_{1:1}$ of PointNet++ against DHP-LAI, which change little.
We therefore keep the return information for every reported model, because its removal lowers the uncalibrated model performance of the hand-crafted feature models and the calibrated $R^2_\text{fit}$ of all three models against HDHP-LAI.

\input{tables/return_channels}

\subsection{Seasonal course at the mixed/coniferous positions}
\label{app:evergreen}

The camera of the Zenmuse~L2 colors the returns, and these colors, which no method uses, give a check of the evergreen share that is independent of the LAI retrievals.
The evergreen share is the share of the returns above $15$\,m over the local ground with a green-dominant color on two dates of the Low-LAI season, in the canopy cylinder and in the $20^{\circ}$ view cone (Table~\ref{tab:evergreen}), and it is at most $0.11$ at the deciduous positions.
Over the $9$ mixed/coniferous positions, the ratio of the LAI in the Low-LAI season to that in the High-LAI season correlates with the evergreen share in the cylinder at $r=0.89$ to $0.98$ for HDHP-LAI and for every method of Table~\ref{tab:evergreen}.

\input{tables/evergreen}

\subsection{Differences between the reference positions in the High-LAI season}
\label{app:high-lai}

In the High-LAI season, differences between the reference positions make up $70$\,\% of the variance of HDHP-LAI, with a standard deviation of the position means of $0.87$ LAI units.
The predictions of the gap-fraction baseline, the Feature-MLP and the Random Forest correlate with HDHP-LAI at only $0.19$ to $0.38$ over all observations of this season, so that even without bias their $R^2_{1:1}$ would be negative.

To separate the saturation of the LiDAR signal from other causes, Table~\ref{tab:saturation} shows the correlation that each method would reach with the known LAI of the synthetic stands for differences in LAI as large as those between the reference positions in the High-LAI season.
On the synthetic stands not used in training, with labels of $4$ to $9$ LAI units, the prediction of each evaluation unit is regressed on its label, and the correlation follows from the slope $b$ and the residual standard deviation $s_e$ as $r=|b|\sigma/\sqrt{b^2\sigma^2+s_e^2}$, with $\sigma=0.87$ LAI units the standard deviation of the position means of HDHP-LAI in this season.
The units are single prediction columns, blocks of $9\times9$ columns and the $109$ columns of the canopy cylinder.
Few of these stands contain a whole cylinder, so for the trained models $s_e^2$ is extrapolated from the square units as $s_e^2(n)=A+Bn^{-g}$ over the number $n$ of columns, with a fitted exponent $g$ and with $g=1$, whereas for the gap fraction, which needs no trained model, the cylinders of all synthetic stands enter directly.

\input{tables/saturation}

The optical depth of the lower canopy is $\ln\left((N_g+N_l)/N_g\right)$ after \citet{MacArthur1969}, where $N_g$ counts the returns below $1.8$\,m above the DTM and $N_l$ the returns from there up to $z=10$\,m in the height frame of the samples (Section~\ref{sec:samples}), pooled over the $109$ prediction columns of the canopy cylinder and the $9$ dates of the Low-LAI season.
At the $15$ deciduous positions, the optical depth correlates with LT-LAI of both dates and with HDHP-LAI of 2025, but not with DHP-LAI of 2024-09-20 (Table~\ref{tab:lower-canopy}), and these three correlations remain significant after a Holm adjustment of the permutation $p$ over $16$ tests ($p=0.007$ to $0.017$).
The $16$ tests pair the four references with the optical depth of the lower canopy, the share of the returns at $2$ to $8$\,m, the $95$th height percentile of the returns and the gap-fraction baseline, and none of the other $13$ is significant.
When any two positions are left out, the correlation is at least $0.65$, and when the $95$th height percentile is controlled, the partial correlation is $0.63$ to $0.72$.
At the $9$ mixed/coniferous positions, the correlation with HDHP-LAI of 2025 is $0.33$ ($p=0.39$).
In leave-one-position-out cross-validation at the deciduous positions, the optical depth of the lower canopy alone predicts HDHP-LAI of 2025 with $R^2=0.43$, against $-0.46$ to $-0.06$ for the High-LAI-season prediction of each trained model and of the baseline alone.
In the High-LAI season, $4$\,\% of the returns at the deciduous positions lie below $10$\,m, against $33$\,\% in the Low-LAI season.

\input{tables/lower_canopy}

\subsection{Vertical profile shape}
\label{app:profile-shape}

Table~\ref{tab:profile-shape} compares the shape of the predicted profile with two quantities of the same point clouds, neither of which measures leaf area: the height distribution of the returns, which occlusion biases toward the upper canopy, and the cumulative gap-fraction profile of the layered inversion (Appendix~\ref{app:baseline-bulk}), whose accuracy for discrete-return data has not been established.
On the synthetic test stands, the table shows the mean absolute error of the mean height of the profile against that of the labels, over the columns with at least $0.5$ LAI units.

\input{tables/profile_shape}

\subsection{Calibration with few field observations}
\label{app:calibration-oos}

Because the calibrated results of the main text are fitted on the observations they are scored on (Section~\ref{sec:calibration}), Table~\ref{tab:calibration-oos} shows the agreement when the calibration is fitted on some observations and scored on the others.
Over the draws with $5$ positions on one date of the High-LAI and one of the Low-LAI season, the $10$th percentile of the $R^2_{1:1}$ is $0.36$ for the gap-fraction baseline, $0.72$ to $0.74$ for the hand-crafted feature models and $0.64$ to $0.65$ for PointNet++ and KPConv.
For PointNet++ and KPConv, the $R^2_{1:1}$ depends more on the dates of the calibration than for the hand-crafted feature models and is lowest when the calibration is fitted on the dates of 2024/25 and scored on the later dates.
The scaling to the mean of the baseline inherits its correction factor $(1-\alpha)/\Omega$: with a factor of $1.00$ instead of the adopted $0.765$, the $R^2_{1:1}$ of PointNet++ falls from $0.74$ to $0.28$.

\input{tables/calibration_oos}

\section{Full results}
\label{app:tables}
\setcounter{figure}{0}
\setcounter{table}{0}

The tables of this appendix extend Tables~\ref{tab:synthetic-main} and~\ref{tab:transfer-main} of the main text to the Random Forest and KPConv, the PointNet control (Appendix~\ref{app:architectures}), the three fusion configurations (Appendix~\ref{app:fusion}), the two short-term references, LT-LAI and DHP-LAI, and the MAE.

\subsection{Performance metrics}
\label{app:metrics}

Table~\ref{tab:metrics} defines the performance metrics of all results.
Of the two errors, the main text reports the RMSE, which the least-squares calibration minimizes and therefore never raises.

\begin{table}[htbp]
  \centering
  \small
  \caption{Performance metrics}
  \label{tab:metrics}
  \setlength{\tabcolsep}{4pt}
  \begin{tabular}{p{3.0cm}>{\raggedright\arraybackslash}p{8.6cm}p{2.6cm}}
    \toprule
    Metric & What it measures & Calibration state \\
    \midrule
    $R^2_{1:1}$ & Coefficient of determination about the $1{:}1$ line (Nash--Sutcliffe efficiency); penalizes scatter and a wrong scale, and can be negative & uncalibrated \\
    \addlinespace[4pt]
    $R^2_\text{fit}$ & Squared Pearson correlation; unchanged by the linear calibration & calibrated \\
    \addlinespace[4pt]
    $\mathrm{MAE}_{1:1}$, $\mathrm{RMSE}_{1:1}$ & Mean absolute error and root mean square error about the $1{:}1$ line, in LAI units & uncalibrated \\
    \addlinespace[4pt]
    $\mathrm{MAE}_\text{fit}$, $\mathrm{RMSE}_\text{fit}$ & The same errors after applying the linear calibration & calibrated \\
    \addlinespace[4pt]
    Slope $a$ & OLS slope of the prediction regressed on the reference, the reverse direction of the calibration; $a>1$ marks overprediction that grows with LAI, $a<1$ predictions compressed toward the mean & uncalibrated \\
    \addlinespace[4pt]
    Bias & Mean of prediction minus reference, in LAI units & uncalibrated \\
    \bottomrule
  \end{tabular}
\end{table}

\subsection{Model performance on synthetic data}
\label{app:tables-synthetic}

Table~\ref{tab:synthetic} and Figure~\ref{fig:synthetic-scatter} show the model performance and the predictions of the eight trained models on the synthetic test stands, for the total LAI and the vertical LAI profile.

\input{tables/appendix_synthetic}

\begin{figure}[htbp]
  \centering
  \includegraphics[width=\linewidth]{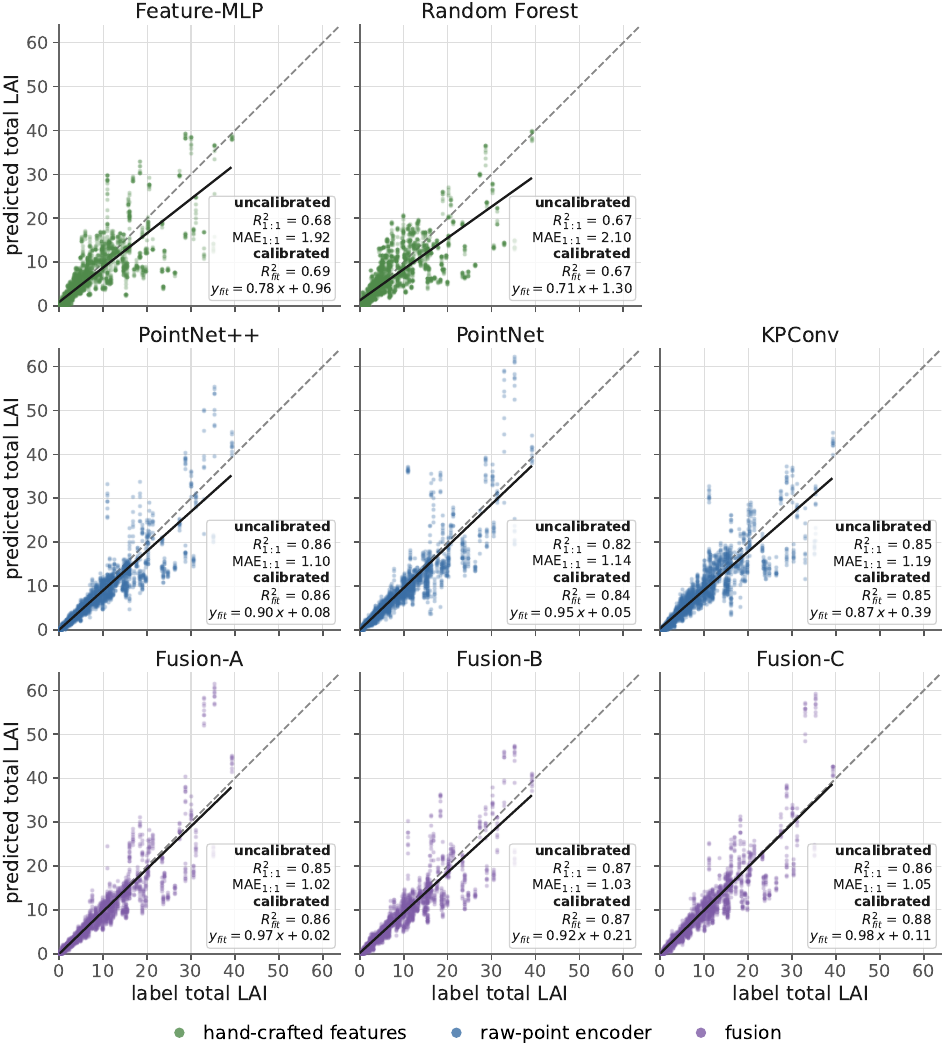}
  \caption{Predicted against label total LAI, \emph{uncalibrated}, for the eight trained models on the synthetic test stands ($n=4{,}410$ prediction columns, the $490$ base columns with eight augmentation variants each).
    Dashed is $1{:}1$, solid the OLS fit of prediction on label.
    All panels share one scale with a locked aspect.}
  \label{fig:synthetic-scatter}
\end{figure}

\begin{figure}[htbp]
  \ContinuedFloat
  \centering
  \includegraphics[width=\linewidth]{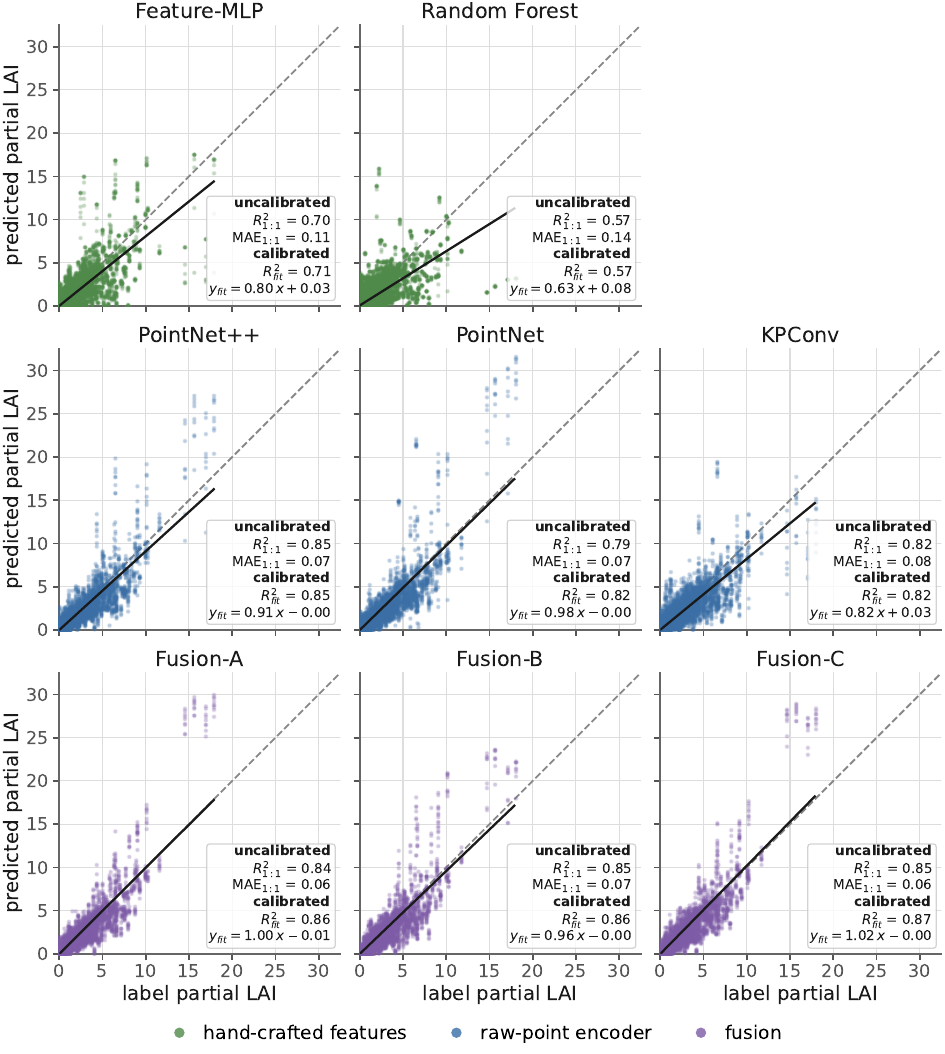}
  \caption[]{Continued: partial LAI per height bin of the vertical LAI profile ($n=110{,}250$ height bins of the same prediction columns).}
\end{figure}

Scoring the $490$ base prediction columns alone, without the eight augmentation variants of each (Section~\ref{sec:eval-synth}), changes the synthetic $R^2_{1:1}$ of every model by at most $0.02$, so the raw-point encoders and the fused models keep a higher $R^2_{1:1}$ than the two hand-crafted feature models (Table~\ref{tab:baseonly}).

\input{tables/synthetic_base_only}

\subsection{Model performance on real data}
\label{app:tables-transfer}

Table~\ref{tab:transfer} shows the model performance on real data against all three field references in both calibration states, as agreement, MAE and RMSE.

\begin{figure}[htbp]
  \centering
  \includegraphics[width=\linewidth]{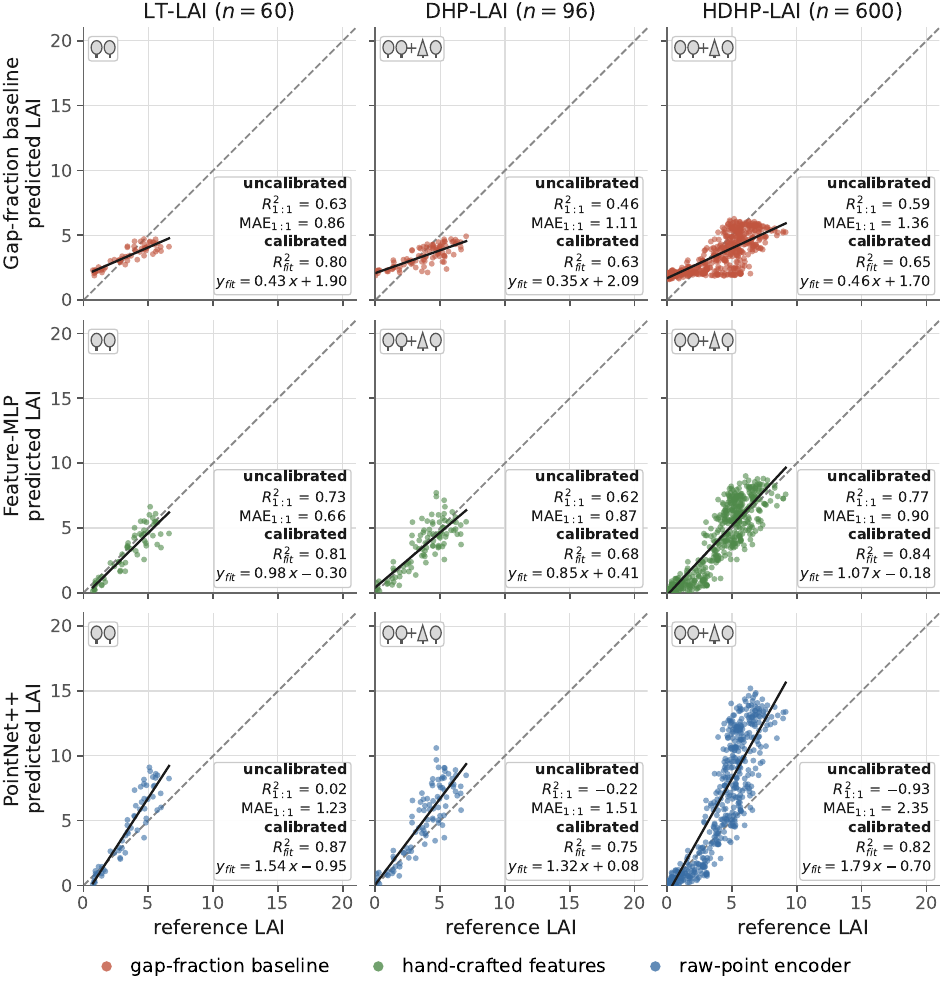}
  \caption{Predicted against measured LAI, \emph{uncalibrated}, for three methods (rows) and the three ECOSENSE references (columns), extending Figure~\ref{fig:eco-scatter} to the two short-term references.
    LT-LAI covers the $15$ deciduous positions, DHP-LAI and HDHP-LAI all $24$, as the tree symbols in the upper-left corner of each panel mark.
    Dashed is $1{:}1$, solid the OLS fit of prediction on reference.
    All nine panels share one scale with a locked aspect, and the sample counts are in the column headings.}
  \label{fig:eco-scatter-all}
\end{figure}

Uncalibrated, the model performance against the two short-term references, DHP-LAI ($n=96$, $24$ reference positions on $4$ dates in autumn 2024) and LT-LAI ($n=60$, the $15$ deciduous positions on $4$ dates), shows the same pattern as against HDHP-LAI, with a higher $R^2_{1:1}$ for the two hand-crafted feature models than for the gap-fraction baseline and a lower one for the raw-point encoders (Table~\ref{tab:transfer}, Figure~\ref{fig:eco-scatter-all}).
Calibrated, which of the four trained models has the highest $R^2_\text{fit}$ depends on the field reference, and all four have a higher $R^2_\text{fit}$ than the baseline against every reference, except the Feature-MLP against LT-LAI, whose $R^2_\text{fit}$ is similar.

\begin{table}[htbp]
  \centering
  \small
  \caption{Model performance on real data against the three field references: agreement in (a), MAE in (b) and RMSE in (c), the errors in LAI units.
    The calibrated columns apply the same linear calibration to every method, the gap-fraction baseline included (Section~\ref{sec:calibration}).
    $n=96$ for DHP-LAI and $n=600$ for HDHP-LAI over all $24$ reference positions on $4$ and $25$ dates, and $n=60$ for LT-LAI over the $15$ deciduous positions on $4$ dates.}
  \label{tab:transfer}

  \begin{subtable}{\linewidth}
    \centering
    \small
    \caption{Agreement, as $R^2$. $R^2_{1:1}$ is the coefficient of determination about the
      identity line and $R^2_\text{fit}$ the calibration-invariant correlation.}
    \label{tab:transfer-r2}
    \resizebox{\ifdim\width>\linewidth\linewidth\else\width\fi}{!}{%
  \begin{tabular}{llcccccc}
    \toprule
    & & \multicolumn{3}{c}{$R^2_{1:1}$ (uncalibrated)} & \multicolumn{3}{c}{$R^2_\text{fit}$ (calibrated)} \\
    \cmidrule(lr){3-5}\cmidrule(lr){6-8}
    Model & Group & DHP-LAI & LT-LAI & HDHP-LAI & DHP-LAI & LT-LAI & HDHP-LAI \\
    \midrule
    Gap fraction  & parametric baseline   & 0.46 & 0.63 & 0.59 & 0.63 & 0.80 & 0.65 \\
    \softsep{8}
    Feature-MLP   & hand-crafted features & \textbf{0.62} & \underline{0.73} & \textbf{0.77} & 0.68 & 0.81 & \underline{0.84} \\
    Random Forest & hand-crafted features & \underline{0.55} & \textbf{0.75} & \underline{0.68} & 0.68 & 0.85 & \textbf{0.85} \\
    PointNet++    & raw-point encoder  & $-0.22$ & 0.02 & $-0.93$ & \underline{0.75} & \underline{0.87} & 0.82 \\
    PointNet      & raw-point encoder  & $-0.21$ & 0.05 & $-0.49$ & 0.73 & 0.86 & 0.83 \\
    KPConv        & raw-point encoder  & 0.06 & 0.20 & $-0.28$ & 0.73 & 0.85 & 0.82 \\
    Fusion-A      & fusion             & 0.11 & 0.35 & $-0.35$ & 0.74 & 0.85 & \underline{0.84} \\
    Fusion-B      & fusion             & 0.34 & 0.56 & $-0.05$ & \textbf{0.77} & \textbf{0.88} & \textbf{0.85} \\
    Fusion-C      & fusion             & $-0.03$ & 0.23 & $-0.54$ & \underline{0.75} & \underline{0.87} & \underline{0.84} \\
    \bottomrule
  \end{tabular}}
  \end{subtable}

  \vspace{0.4em}

  \input{tables/transfer_error}

  \vspace{0.4em}

  \input{tables/transfer_rmse}
\end{table}

Table~\ref{tab:hdhp-groups} extends Table~\ref{tab:transfer-main} to every method and to all metrics, against HDHP-LAI over all $24$ positions and per group of positions.
Every method has a higher $R^2_{1:1}$ and $R^2_\text{fit}$ at the deciduous than at the mixed/coniferous positions, whereas the $\mathrm{RMSE}_{1:1}$ of the raw-point encoders and the fused models is higher at the deciduous positions.
The higher $R^2$ at the deciduous positions largely reflects their seasonal range, because differences between the LiDAR acquisition dates make up $93$\,\% of the variance of HDHP-LAI there against $41$\,\% at the mixed/coniferous positions, whereas the $\mathrm{RMSE}_\text{fit}$ of the Feature-MLP differs less between the groups.

\input{tables/hdhp_groups}

Figure~\ref{fig:eco-scatter-grid} extends the scatter of Figure~\ref{fig:eco-scatter} to all nine methods against HDHP-LAI, with one column per group of positions.

\begin{figure}[htbp]
  \centering
  \includegraphics[width=\linewidth]{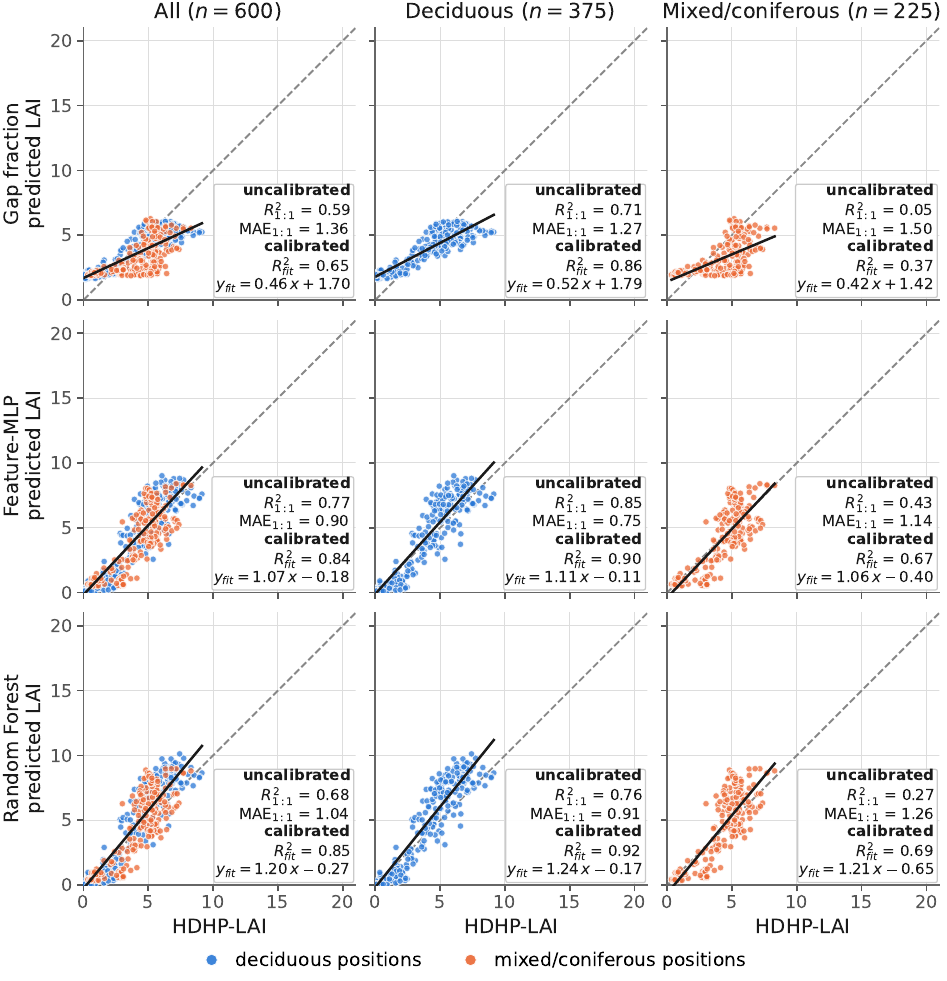}
  \caption{Predicted against measured LAI, \emph{uncalibrated}, for all nine methods (rows) against HDHP-LAI, over all $24$ reference positions ($n=600$), the $15$ deciduous ($n=375$) and the $9$ mixed/coniferous positions ($n=225$), each on $25$ dates, with the points colored by group of positions.
    Dashed is $1{:}1$, solid the OLS fit of prediction on reference, and $R^2_\text{fit}$ is calibrated within each group.
    All panels share one scale with a locked aspect.}
  \label{fig:eco-scatter-grid}
\end{figure}

\begin{figure}[htbp]
  \ContinuedFloat
  \centering
  \includegraphics[width=\linewidth]{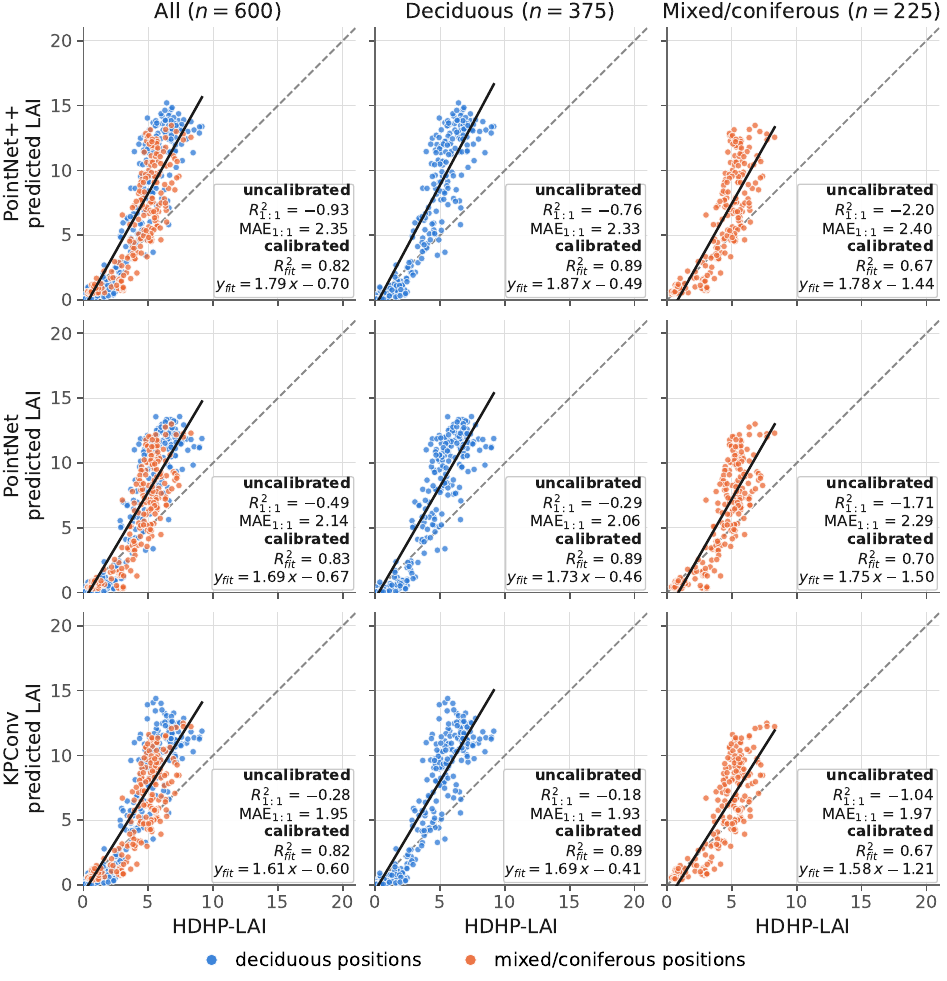}
  \caption[]{Continued: PointNet++, PointNet and KPConv.}
\end{figure}

\begin{figure}[htbp]
  \ContinuedFloat
  \centering
  \includegraphics[width=\linewidth]{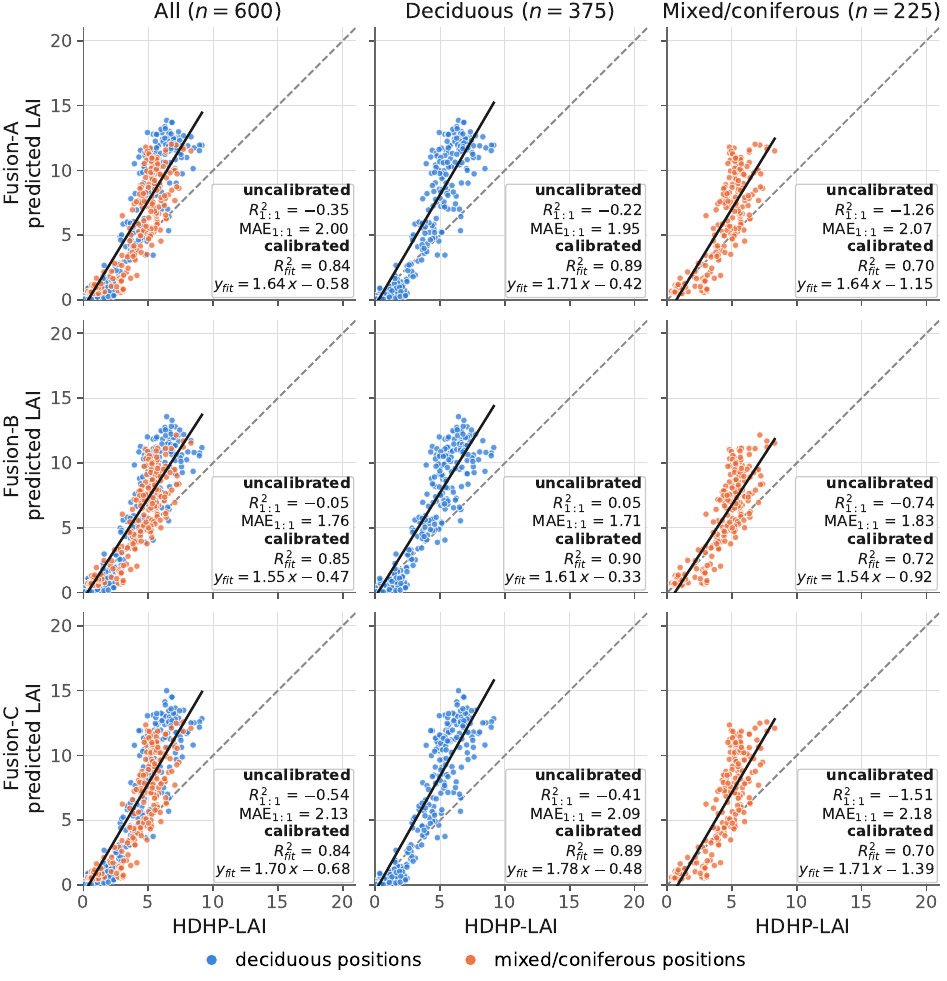}
  \caption[]{Continued: the three fusion configurations.}
\end{figure}

\subsection{Model performance over the LiDAR acquisition dates}
\label{app:season-full}

\begin{figure}[htbp]
  \centering
  \includegraphics[width=\linewidth]{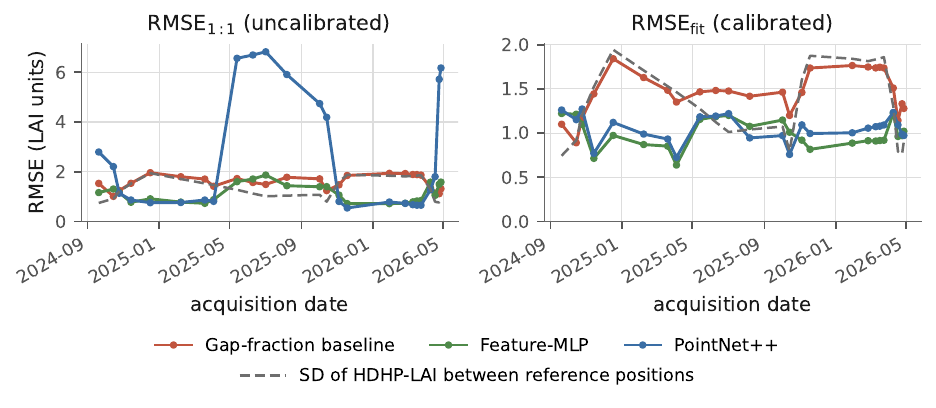}
  \caption{RMSE against HDHP-LAI over all $24$ reference positions on each of the $25$ LiDAR acquisition dates, \emph{uncalibrated} (left) and \emph{calibrated} (right), for the gap-fraction baseline, the Feature-MLP and PointNet++.
    The calibration is fitted on HDHP-LAI over all $24$ positions and all dates.
    Both panels also show the standard deviation (SD) of HDHP-LAI between the reference positions on each date, which equals the RMSE of predicting the mean HDHP-LAI of the date at every reference position.}
  \label{fig:rmse-dates}
\end{figure}

Differences between the $25$ LiDAR acquisition dates make up $69$\,\% of the variance of HDHP-LAI, and after calibration all nine methods reproduce this seasonal course, with an $R^2_\text{fit}$ of at least $0.94$ over the date means.
Figure~\ref{fig:rmse-dates} shows the RMSE of the gap-fraction baseline, the Feature-MLP and PointNet++ on each date, together with the standard deviation of HDHP-LAI between the reference positions.

In the Low-LAI season at the $15$ deciduous positions, the uncalibrated trained models predict almost no leaf area, at most $0.17$ LAI units on average against $0.15$ LAI units for HDHP-LAI, whereas the baseline predicts $1.88$ LAI units.
Without the return information (Appendix~\ref{app:returns}), the bias in the Low-LAI season over all $24$ reference positions rises from $-0.27$ to $1.60$ LAI units for the Feature-MLP and from $-0.26$ to $3.19$ LAI units for the Random Forest.

Uncalibrated, the three raw-point encoders overpredict HDHP-LAI over all $24$ reference positions by $4.34$ to $5.53$ LAI units in the High-LAI season, but have almost no bias in the Low-LAI season.
The Feature-MLP overpredicts much less in the High-LAI season, by $0.93$ LAI units, and slightly underpredicts in the Low-LAI season.

\subsection{Fusion configurations}
\label{app:tables-fusion}

On synthetic stands, the three fusion configurations of Appendix~\ref{app:fusion} have a model performance similar to that of the raw-point encoders (Table~\ref{tab:synthetic}).
On real data, the uncalibrated $R^2_{1:1}$ of all three is negative against HDHP-LAI, and that of Fusion-C also against DHP-LAI (Table~\ref{tab:transfer}).
The descriptor branch reduces the scale error of the encoder without removing it, because the OLS slopes of the three configurations against HDHP-LAI, $1.55$ to $1.70$, lie between the $1.07$ of the Feature-MLP and the $1.79$ of PointNet++, closer to PointNet++.
Uncalibrated, the predictions of the fused models therefore lie between those of their two branches.
Calibrated, Fusion-B has a higher $R^2_\text{fit}$ than PointNet++ and the Feature-MLP against every reference and the same $R^2_\text{fit}$ as the Random Forest against HDHP-LAI ($0.85$).
The finding concerns late concatenation and does not rule out other ways of combining the two inputs.

\subsection{Feature importance of the Random Forest}
\label{app:featimp}

\begin{figure}[htbp]
  \centering
  \includegraphics[width=\linewidth]{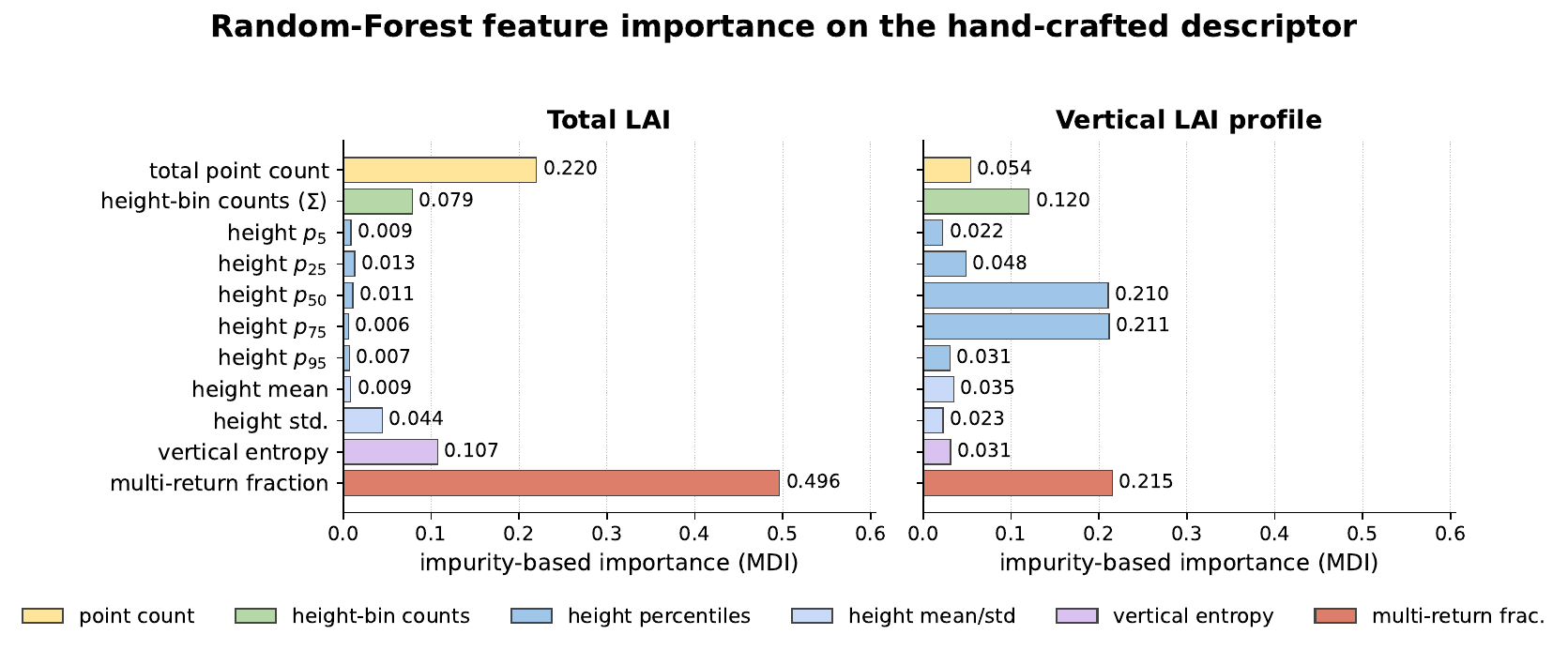}
  \caption{Impurity-based (MDI) feature importance of the Random Forest over the 35-dimensional hand-crafted descriptor (Section~\ref{sec:m-hand}), for its total-LAI regressor (left) and its profile regressor (right).
    Each panel sums to $1$ and the two share an $x$ axis; the $25$ height-bin counts are pooled into one bar.
    Fitted on the synthetic training split ($n=54{,}387$).}
  \label{fig:featimp}
\end{figure}

The Random Forest uses different features for total LAI and for the vertical LAI profile, which it predicts with two separate regressors (Figure~\ref{fig:featimp}).
For total LAI, three features account for more than three quarters of the importance: the fraction of multi-return points, the total point count and the vertical entropy of the height-bin counts.
For the vertical profile, the five height percentiles together account for about half of the importance, followed by the multi-return fraction.
The importances describe the fitted Random Forest and do not establish which canopy properties determine LAI.

\subsection{Interactive LAI canopy viewer}
\label{app:viewer}

\begin{figure}[H]
  \centering
  \includegraphics[width=\linewidth]{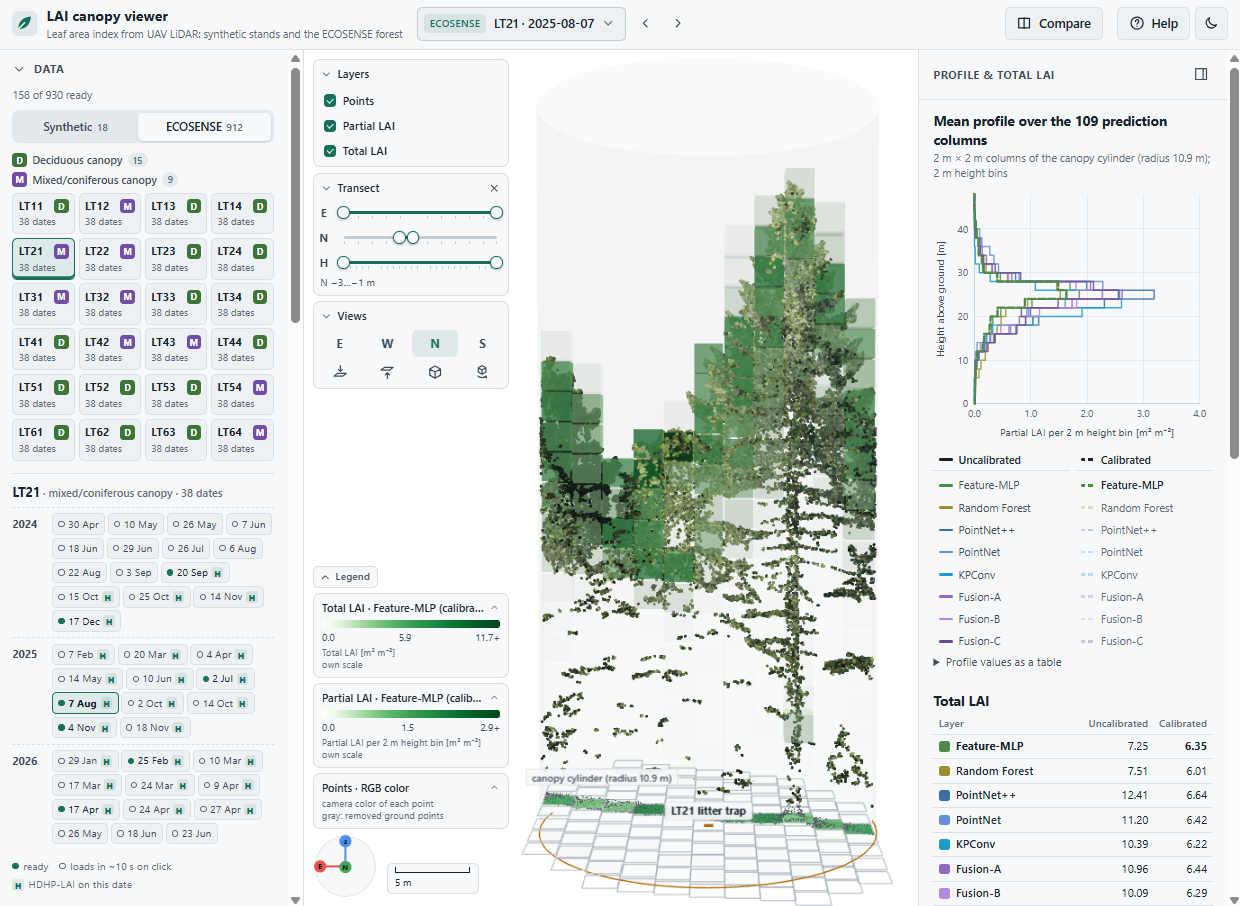}
  \caption{Interactive LAI viewer, here with the partial voxel LAI and the total column LAI of the calibrated Feature-MLP model on the real point cloud at reference position LT21 on 2025-08-07, cut to a transect of 2\,m depth.
    The left panel selects the reference positions, flight date, the models, layers and visualization options. The right panel gives the mean vertical LAI profile and the total LAI of all models, uncalibrated and calibrated, next to the field references.
   }
  \label{fig:lai-viewer}
\end{figure}

Figure~\ref{fig:lai-viewer} shows the interactive LAI canopy viewer of Section~\ref{sec:res-transfer}.

\FloatBarrier

\section{Computing environment}
\label{app:compute}
\setcounter{figure}{0}
\setcounter{table}{0}

All computations ran on one server with an AMD EPYC 9554 processor and NVIDIA RTX A6000 GPUs with $48$\,GB of memory each, within a budget of $40$ CPU cores, $500$\,GB of RAM and two GPUs.

The trees were grown with The Grove 2.2 in Blender 5.0.1 through a development version of \texttt{growpy} (tag \texttt{archive/main\_tom-2026-05-11}, commit \texttt{4eaa04e2}), without the yield-table calibration of its release \citep{Sperlich2026}, and the stands were scanned with the development version of HELIOS++~3.0 of 18 March 2026 (commit \texttt{6fca32ff}), with $40$ threads per scan.
The memory of the scans limited the size of the stand meshes (Section~\ref{sec:synth}), because the peak memory of a scan was $32$ to $58$ times the file size of its mesh, up to $485$\,GB, whereas no scan took longer than $0.6$\,h.

The neural models were trained with PyTorch 2.5.1 and CUDA 12.1 under Python 3.11 on two GPUs in data-parallel mode, which took $2.3$ to $10.5$\,h per model.
The Random Forest was fitted with scikit-learn 1.8.0 on $40$ CPU cores.

%% file: tables/leafoff_offsets.tex
\begin{table}[htbp]
\centering
\small
\caption{Leaf-off minimum of the plant area index at the $15$ deciduous positions per season, against the leaf-on maximum of the same season. The mean minimum of a season is the woody offset subtracted from the plant area of the nine mixed/coniferous positions, and the 2026 season, which has not reached leaf-off, reuses the 2025/26 value. The leaf-on maximum is the seasonal maximum of HDHP-LAI plus the position's own minimum, so both are plant area of the evaluated series. The 2024/25 series starts on 2024-09-20, after the seasonal peak, so its maxima understate the peak. The short-term DHP-LAI is corrected with the value on its reference date instead. Values in PAI units, and the offset share is the minimum as a percentage of the maximum of the same position.}
\label{tab:leafoff}
\setlength{\tabcolsep}{4pt}
\resizebox{\ifdim\width>\linewidth\linewidth\else\width\fi}{!}{%
\begin{tabular}{lrcccccc}
\toprule
 & & \multicolumn{3}{c}{Leaf-off minimum} & \multicolumn{2}{c}{Leaf-on maximum} & Offset share (\%) \\
\cmidrule(lr){3-5}\cmidrule(lr){6-7}\cmidrule(lr){8-8}
Series, season & Positions & Mean & SD & Range & Mean & Range & Mean (range) \\
\midrule
HDHP, 2024/25 & 15 & 0.34 & 0.16 & 0.06--0.81 & 5.96 & 4.72--7.01 & 6 (1--12) \\
HDHP, 2025/26 & 15 & 0.58 & 0.25 & 0.27--1.36 & 7.74 & 6.44--9.96 & 8 (3--15) \\
DHP, 2024-12-16 & 15 & 0.54 & 0.20 & 0.37--1.13 & & & \\
\bottomrule
\end{tabular}}
\end{table}

%% file: tables/reference_agreement.tex
\begin{table}[htbp]
  \centering
  \small
  \caption{Correlation with LT-LAI between the $15$ deciduous positions on each of the $4$ dates of the litter-trap series, and over all $60$ observations.}
  \label{tab:reference-agreement}
  \resizebox{\ifdim\width>\linewidth\linewidth\else\width\fi}{!}{%
  \begin{tabular}{lcccccccc}
    \toprule
    & \multicolumn{2}{c}{Mean} & \multicolumn{6}{c}{Pearson $r$ with LT-LAI} \\
    \cmidrule(lr){2-3}\cmidrule(lr){4-9}
    Date & LT-LAI & DHP-LAI & DHP-LAI & Gap fraction & Feature-MLP & Random Forest & PointNet++ & KPConv \\
    \midrule
    2024-09-20 & 5.22 & 5.49 & 0.13 & $-0.31$ & $-0.08$ & $-0.03$ & 0.23 & 0.09 \\
    2024-10-15 & 4.57 & 4.23 & 0.43 & $-0.39$ & 0.07 & 0.25 & 0.50 & 0.43 \\
    2024-10-25 & 3.15 & 3.03 & 0.69 & 0.45 & 0.43 & 0.52 & 0.68 & 0.67 \\
    2024-11-14 & 1.12 & 0.81 & 0.80 & 0.55 & 0.64 & 0.72 & 0.68 & 0.72 \\
    \midrule
    All dates & 3.52 & 3.39 & 0.91 & 0.89 & 0.90 & 0.92 & 0.93 & 0.92 \\
    \bottomrule
  \end{tabular}}
\end{table}

%% file: tables/mesh_leaf_area.tex
\begin{table}[htbp]
  \centering
  \small
  \caption{Leaf area kept by the mesh simplification, as the percentage of the original leaf area of each tree, at the minor and the major reduction (Table~\ref{tab:meshsettings}).
    The trees are those of Figure~\ref{fig:mesh-simplification}, with each The Grove Twig model counted as often as it is copied into the tree.
    Values above 100\,\% mean that the simplified leaves are larger than the original ones.}
  \label{tab:leaf-area-kept}
  \begin{tabular}{lcc}
    \toprule
    & \multicolumn{2}{c}{Leaf area kept [\%]} \\
    \cmidrule(lr){2-3}
    Species & Minor reduction & Major reduction \\
    \midrule
    Beech       & 99.09 & 97.78 \\
    Oak         & 99.68 & 100.85 \\
    Birch       & 99.51 & 96.00 \\
    Maple       & 100.00 & 100.07 \\
    Scots pine  & 99.95 & 89.50 \\
    Silver fir  & 99.77 & 79.06 \\
    \bottomrule
  \end{tabular}
\end{table}

%% file: tables/vls_parameters.tex
\begin{table}[htbp]
  \centering
  \small
  \caption{Settings of the virtual laser scanning with HELIOS++, used for all $73$ stands: the HELIOS++ model of the DJI Zenmuse~L2 and the flight geometry of the ECOSENSE acquisitions.
    \emph{Specification} is the published sensor specification, \emph{ECOSENSE} the setting of the real flights (Section~\ref{sec:ecosense}), \emph{HELIOS++} the default value of the HELIOS++ model of the L2, and \emph{set from data} a value estimated from the dead zone of the ECOSENSE point clouds (Appendix~\ref{app:vls}).}
  \label{tab:vls}
  \begin{tabular}{l>{\raggedright\arraybackslash}p{6.3cm}l}
    \toprule
    Parameter & Value & Source \\
    \midrule
    Scan pattern & non-repetitive, three Risley prisms, six channels & ECOSENSE, HELIOS++ \\
    Wavelength & 905\,nm & Specification \\
    Beam divergence & 0.34\,mrad at $1/e^2$, from $0.2\,\mathrm{mrad} \times 0.6\,\mathrm{mrad}$ & Specification \\
    Pulse rate & 240\,kHz, six channels at 40\,kHz each & Specification \\
    Maximum returns per pulse & 5 & Specification \\
    Ranging accuracy & 2\,cm & Specification \\
    Minimum range & 2\,m & HELIOS++ \\
    Beam sample quality & 3 & HELIOS++ \\
    Pulse length & 10\,ns (default: 4\,ns) & Set from data \\
    Echo-detection window & 2.5\,ns (default: 1\,ns) & Set from data \\
    \midrule
    Flight height above ground & 60\,m & ECOSENSE \\
    Flight speed & 5\,m/s & ECOSENSE \\
    Line spacing & 13.68\,m & ECOSENSE \\
    Scanner orientation & nadir, with the scanner mount rotated by $-90^\circ$ about $x$ (default: $175^\circ$) on the platform \texttt{copter\_linearpath} & ECOSENSE \\
    \bottomrule
  \end{tabular}
\end{table}

%% file: tables/model_configs.tex
\begin{table}[htbp]
\centering
\footnotesize
\setlength{\tabcolsep}{3pt}
\caption{Configuration of every compared model. Radii are in the normalized frame whose $xy$ unit is the 6\,m context width. Size is the trained parameter count (forest size for the Random Forest).}
\label{tab:modelconfigs}
\begin{tabular}{>{\raggedright\arraybackslash}p{0.12\linewidth} >{\raggedright\arraybackslash}p{0.12\linewidth} >{\raggedright\arraybackslash}p{0.13\linewidth} >{\raggedright\arraybackslash}p{0.24\linewidth} >{\raggedright\arraybackslash}p{0.19\linewidth} >{\raggedright\arraybackslash}p{0.08\linewidth}}
\toprule
Model & Group & Input & Encoder or learning algorithm & Fusion settings & Size \\
\midrule
Feature-MLP & hand-crafted features & 35-d descriptor & hidden layers 256-256-128 & -- & 0.39\,M \\
\addlinespace[4pt]
Random Forest & hand-crafted features & 35-d descriptor & 300 trees\newline min.\ 2 samples per leaf & -- & 300 trees \\
\addlinespace[9pt]
PointNet++ & raw-point encoder & 16{,}384 points & 3 SA layers (SSG)\newline radii 0.1, 0.2, 0.4 & -- & 1.54\,M \\
\addlinespace[4pt]
PointNet & raw-point encoder & 16{,}384 points & global max-pool, no local hierarchy\newline global MLP 512-1024 & -- & 2.41\,M \\
\addlinespace[4pt]
KPConv & raw-point encoder & 16{,}384 points & 3 stages, radii 0.1, 0.2, 0.4\newline 15 kernel points & -- & 1.86\,M \\
\addlinespace[9pt]
Fusion-A & fusion & 16{,}384 points and 35-d descriptor & 3 SA layers (SSG)\newline radii 0.1, 0.2, 0.4 & plain concatenation & 1.55\,M \\
\addlinespace[4pt]
Fusion-B & fusion & 16{,}384 points and 35-d descriptor & 3 SA layers (SSG)\newline radii 0.1, 0.2, 0.4 & point projection 128\newline layer normalization\newline point dropout 0.4\newline auxiliary head, weight 0.3 & 1.85\,M \\
\addlinespace[4pt]
Fusion-C & fusion & 16{,}384 points and 35-d descriptor & 3 SA layers (SSG)\newline radii 0.1, 0.2, 0.4 & point projection 128\newline layer normalization\newline point dropout 0.2\newline auxiliary head, weight 0.2 & 1.85\,M \\
\bottomrule
\end{tabular}
\end{table}

%% file: tables/gap_fraction_factor.tex
\begin{table}[htbp]
\centering
\small
\caption{Uncalibrated gap-fraction baseline against HDHP-LAI for the adopted correction factor $(1-\alpha)/\Omega$ and for the factor that maximizes $R^2_{1:1}$ within each group of positions, searched from $0.300$ to $2.000$ in steps of $0.005$. Bias is mean(prediction $-$ reference) in LAI units. The last column gives the uncalibrated Feature-MLP for comparison.}
\label{tab:gapfactor}
\setlength{\tabcolsep}{4pt}
\resizebox{\ifdim\width>\linewidth\linewidth\else\width\fi}{!}{%
\begin{tabular}{lrccccccc}
\toprule
 & & \multicolumn{3}{c}{Adopted ($\Omega=0.85$, $\alpha=0.35$)} & \multicolumn{3}{c}{Best for the group} & Feature-MLP \\
\cmidrule(lr){3-5}\cmidrule(lr){6-8}\cmidrule(lr){9-9}
Positions & $n$ & $(1-\alpha)/\Omega$ & $R^2_{1:1}$ & Bias & $(1-\alpha)/\Omega$ & $R^2_{1:1}$ & Bias & $R^2_{1:1}$ \\
\midrule
All & 600 & 0.765 & 0.59 & $-0.14$ & 0.845 & 0.62 & 0.20 & 0.77 \\
Deciduous & 375 & 0.765 & 0.71 & 0.40 & 0.775 & 0.71 & 0.45 & 0.85 \\
Mixed/coniferous & 225 & 0.765 & 0.05 & $-1.05$ & 0.970 & 0.30 & $-0.19$ & 0.43 \\
\bottomrule
\end{tabular}}
\end{table}

%% file: tables/missed_gap.tex
\begin{table}[htbp]
\centering
\small
\caption{Gap-fraction baseline against HDHP-LAI at ECOSENSE over all $24$ reference positions ($n=600$, $25$ dates), without and with the missed-gap correction of \citet{Zeng2026}, computed with a crown width of $3.04$\,m. $\lambda_f$ is the footprint diameter and $W_l$ the foliage element width. $\Delta$LAI is the mean change of the predicted LAI over the $17$ acquisitions from May to September at the $15$ deciduous ($255$ canopy cylinders) and the $9$ mixed/coniferous positions ($153$ canopy cylinders), in LAI units. Bias is mean(prediction $-$ reference) in LAI units.}
\label{tab:missedgap}
\setlength{\tabcolsep}{4pt}
\resizebox{\ifdim\width>\linewidth\linewidth\else\width\fi}{!}{%
\begin{tabular}{lccccccccc}
\toprule
 & & & \multicolumn{2}{c}{$\Delta$LAI, May--September} & \multicolumn{3}{c}{Uncalibrated} & \multicolumn{2}{c}{Calibrated} \\
\cmidrule(lr){4-5}\cmidrule(lr){6-8}\cmidrule(lr){9-10}
Correction & $\lambda_f$ (cm) & $W_l$ (cm) & Deciduous & Mixed/coniferous & $R^2_{1:1}$ & $\mathrm{MAE}_{1:1}$ & Bias & $R^2_\text{fit}$ & $\mathrm{MAE}_\text{fit}$ \\
\midrule
Not applied & -- & -- & -- & -- & 0.59 & 1.36 & $-0.14$ & 0.65 & 1.23 \\
Reported footprint & 4.2 & 11 & $-0.32$ & $-0.25$ & 0.56 & 1.43 & $-0.26$ & 0.66 & 1.21 \\
Divergence-only footprint & 2.1 & 11 & $-0.11$ & $-0.09$ & 0.58 & 1.38 & $-0.18$ & 0.66 & 1.22 \\
Single-leaf element width & 4.2 & 5 & $-0.83$ & $-0.66$ & 0.47 & 1.58 & $-0.47$ & 0.66 & 1.20 \\
\bottomrule
\end{tabular}}
\end{table}

%% file: tables/gap_variants.tex
\begin{table}[htbp]
  \centering
  \small
  \caption{Gap-fraction baseline against HDHP-LAI with four definitions of the gap fraction and the adopted constants. Computed over the $109$ prediction columns of each canopy cylinder, which changes the adopted form slightly from Table~\ref{tab:transfer-main}. Errors in LAI units.}
  \label{tab:gap-variants}
  \resizebox{\ifdim\width>\linewidth\linewidth\else\width\fi}{!}{%
  \begin{tabular}{lcccccc}
    \toprule
    Gap fraction & $R^2_{1:1}$ & $\mathrm{RMSE}_{1:1}$ & Bias & Slope & $R^2_\text{fit}$ & $\mathrm{RMSE}_\text{fit}$ \\
    \midrule
    \multicolumn{7}{l}{\emph{All $24$ reference positions}} \\
    All returns (adopted) & 0.59 & 1.61 & $-0.14$ & 0.46 & 0.65 & 1.49 \\
    Returns weighted by 1 / number of returns & 0.67 & 1.45 & 0.18 & 0.59 & 0.69 & 1.40 \\
    Ground returns per pulse & 0.53 & 1.72 & $-1.08$ & 0.64 & 0.73 & 1.31 \\
    First returns & $-1.16$ & 3.70 & 3.05 & 0.38 & 0.32 & 2.07 \\
    \emph{Feature-MLP} & 0.77 & 1.20 & 0.08 & 1.07 & 0.84 & 1.00 \\
    \midrule
    \multicolumn{7}{l}{\emph{$15$ deciduous positions}} \\
    All returns (adopted) & 0.71 & 1.47 & 0.41 & 0.52 & 0.87 & 1.00 \\
    Returns weighted by 1 / number of returns & 0.75 & 1.35 & 0.69 & 0.66 & 0.87 & 0.98 \\
    Ground returns per pulse & 0.81 & 1.20 & $-0.59$ & 0.71 & 0.89 & 0.91 \\
    First returns & $-1.20$ & 4.04 & 3.63 & 0.47 & 0.61 & 1.69 \\
    \emph{Feature-MLP} & 0.85 & 1.06 & 0.21 & 1.11 & 0.90 & 0.85 \\
    \midrule
    \multicolumn{7}{l}{\emph{$9$ mixed/coniferous positions}} \\
    All returns (adopted) & 0.04 & 1.81 & $-1.04$ & 0.42 & 0.36 & 1.47 \\
    Returns weighted by 1 / number of returns & 0.25 & 1.60 & $-0.66$ & 0.53 & 0.41 & 1.41 \\
    Ground returns per pulse & $-0.61$ & 2.34 & $-1.89$ & 0.60 & 0.47 & 1.34 \\
    First returns & $-1.74$ & 3.05 & 2.07 & 0.24 & 0.06 & 1.78 \\
    \emph{Feature-MLP} & 0.43 & 1.39 & $-0.14$ & 1.06 & 0.67 & 1.06 \\
    \bottomrule
  \end{tabular}}
\end{table}

%% file: tables/cone_vs_cylinder.tex
\begin{table}[htbp]
  \centering
  \small
  \caption{Model performance on real data in the canopy cylinder and within the $20^{\circ}$ view cone of the field references, against HDHP-LAI over all $24$ reference positions on $25$ dates ($n=600$). The gap-fraction baseline keeps the cylinder, and the calibration is fitted separately for cylinder and cone. Errors are in LAI units, and the $\text{fit}$ subscript marks the calibrated value.}
  \label{tab:cone}
  \resizebox{\ifdim\width>\linewidth\linewidth\else\width\fi}{!}{%
  \begin{tabular}{llcccc}
    \toprule
    Model & Aggregation & $R^2_{1:1}$ & $R^2_\text{fit}$ & $\mathrm{MAE}_{1:1}$ & $\mathrm{MAE}_\text{fit}$ \\
    \midrule
    Gap fraction  & canopy cylinder & 0.59 & 0.65 & 1.36 & 1.23 \\
    \addlinespace
    Feature-MLP   & canopy cylinder & \textbf{0.77} & \textbf{0.84} & \textbf{0.90} & 0.83 \\
    Feature-MLP   & view cone       & 0.74 & \textbf{0.84} & 0.93 & \textbf{0.81} \\
    \addlinespace
    Random Forest & canopy cylinder & \textbf{0.68} & \textbf{0.85} & \textbf{1.04} & \textbf{0.80} \\
    Random Forest & view cone       & 0.59 & \textbf{0.85} & 1.14 & 0.81 \\
    \addlinespace
    PointNet++    & canopy cylinder & \textbf{\boldmath$-0.93$} & 0.82 & \textbf{2.35} & 0.90 \\
    PointNet++    & view cone       & $-0.94$ & \textbf{0.84} & 2.43 & \textbf{0.85} \\
    \addlinespace
    KPConv        & canopy cylinder & \textbf{\boldmath$-0.28$} & 0.82 & \textbf{1.95} & 0.89 \\
    KPConv        & view cone       & $-0.30$ & \textbf{0.84} & 2.01 & \textbf{0.85} \\
    \bottomrule
  \end{tabular}}
\end{table}

%% file: tables/stand_inventory_all.tex
\begin{table}[htbp]
  \centering
  \small
  \caption{Synthetic stand inventory of the full stand set, the $51$ training stands of Table~\ref{tab:stand-inventory}
    and the $22$ fully foliated stands (foliation $100$\,\%), one row per composition type at one mesh
    simplification setting.
    The columns are those of Table~\ref{tab:stand-inventory}, and LAI is the whole-stand LAI.}
  \label{tab:stand-inventory-all}
  \setlength{\tabcolsep}{4pt}
  \resizebox{\ifdim\width>\linewidth\linewidth\else\width\fi}{!}{%
  \begin{tabular}{lccccclrc}
    \toprule
    Composition & Trees & Spacing [m] & Target height [m] & Side-twig density [\%] & Simplification & Foliation [\%] & $n$ & LAI (min--max) \\
    \midrule
    2 beech                             & 2 & 5 & 15         & 50         & major & 25, 50, 75, 100    &  4 & 2.2--8.7 \\
    \addlinespace
    2 maple                             & 2 & 5 & 30         & 50         & minor & 33                 &  1 & 8.5 \\
    \addlinespace
    beech + 3 maple                     & 4 & 5 & 22, 25     & 30         & major & 10, 40, 70, 100    &  8 & 1.6--19.8 \\
    \addlinespace
    beech, oak, birch, maple            & 4 & 4 & 10, 15     & 0, 50, 100 & minor & 20, 60, 100        & 18 & 1.5--20.1 \\
    beech, oak, birch, maple            & 4 & 4 & 20, 25     & 50         & major & 20, 60, 100        &  6 & 2.9--14.8 \\
    \addlinespace
    beech + 4 maple                     & 5 & 5 & 20         & 20, 60     & minor & 33, 67, 100        &  6 & 5.5--19.3 \\
    beech + 4 maple                     & 5 & 5 & 30         & 50         & major & 1, 34, 67, 100     &  4 & 0.1--13.2 \\
    \addlinespace
    fir, beech, birch, oak, maple       & 5 & 3 & 15         & 20, 50     & minor & 1, 34, 67, 100     &  8 & 0.1--13.9 \\
    \addlinespace
    beech, oak, birch, maple, fir, pine & 6 & 5 & 5, 10      & 0, 50, 100 & minor & 20, 60, 100        & 18 & 1.1--17.7 \\
    \midrule
    \textbf{Total} & & & & & & & \textbf{73} & 0.1--20.1 \\
    \bottomrule
  \end{tabular}}
\end{table}

%% file: tables/dataset_subsets.tex
\begin{table}[htbp]
  \centering
  \small
  \caption{Leaf area of the full synthetic stand set and of the training set, which excludes the $22$ fully foliated stands.
    \emph{Stand LAI} is the whole-stand LAI, one value per stand.
    \emph{Sample LAI} is the label of one synthetic sample, the total LAI of its 2\,m $\times$ 2\,m prediction column, over the $7{,}573$ and $5{,}431$ samples of the two sets without augmentation variants.}
  \label{tab:datasets}
  \setlength{\tabcolsep}{5pt}
  \begin{tabular}{lrcc}
    \toprule
    Stand set & Stands & Stand LAI & Sample LAI \\
              &        & (min/med/max) & (med/p99/max) \\
    \midrule
    Full stand set & 73 & 0.11 / 7.21 / 20.13 & 7.1 / 54 / 113 \\
    Foliation $\le$ 75\,\% (adopted) & 51 & 0.11 / 4.71 / 13.87 & 5.1 / 38 / 68 \\
    \bottomrule
  \end{tabular}
\end{table}

%% file: tables/subset_selection_full.tex
\begin{table}[htbp]
  \centering
  \small
  \caption{Training-set comparison: model performance on real data against the three field references after training on the full stand set and on the adopted set with foliation $\le$ 75\,\%, with otherwise identical settings. All values are total LAI, errors and bias are in LAI units, and the $\text{fit}$ subscript marks the calibrated value. Positive bias is overprediction. $n=96$ for DHP-LAI ($24$ reference positions on $4$ dates), $n=60$ for LT-LAI ($15$ deciduous positions on $4$ dates) and $n=600$ for HDHP-LAI ($24$ positions on $25$ dates).}
  \label{tab:subset-full}
  \resizebox{\ifdim\width>\linewidth\linewidth\else\width\fi}{!}{%
  \begin{tabular}{llccccc}
    \toprule
    Model & Training set & $R^2_{1:1}$ & $R^2_\text{fit}$ & $\mathrm{MAE}_{1:1}$ & $\mathrm{MAE}_\text{fit}$ & Bias \\
    \midrule
    \multicolumn{7}{l}{\emph{DHP-LAI}} \\
    Feature-MLP   & full stand set       & 0.56 & 0.66 & \textbf{0.87} & 0.85 & \textbf{0.13} \\
    Feature-MLP   & foliation $\le$ 75\,\% & \textbf{0.62} & \textbf{0.68} & \textbf{0.87} & \textbf{0.83} & $-0.16$ \\
    \addlinespace
    Random Forest & full stand set       & 0.28 & 0.67 & 1.05 & 0.83 & 0.69 \\
    Random Forest & foliation $\le$ 75\,\% & \textbf{0.55} & \textbf{0.68} & \textbf{0.87} & \textbf{0.82} & \textbf{0.30} \\
    \addlinespace
    PointNet++    & full stand set       & $-3.46$ & 0.72 & 2.96 & 0.76 & 2.88 \\
    PointNet++    & foliation $\le$ 75\,\% & \textbf{\boldmath$-0.22$} & \textbf{0.75} & \textbf{1.51} & \textbf{0.72} & \textbf{1.31} \\
    \addlinespace
    \multicolumn{7}{l}{\emph{LT-LAI}} \\
    Feature-MLP   & full stand set       & 0.70 & 0.79 & 0.70 & 0.59 & \textbf{\boldmath$-0.11$} \\
    Feature-MLP   & foliation $\le$ 75\,\% & \textbf{0.73} & \textbf{0.81} & \textbf{0.66} & \textbf{0.56} & $-0.35$ \\
    \addlinespace
    Random Forest & full stand set       & 0.53 & 0.81 & 0.88 & 0.56 & 0.38 \\
    Random Forest & foliation $\le$ 75\,\% & \textbf{0.75} & \textbf{0.85} & \textbf{0.67} & \textbf{0.49} & \textbf{0.11} \\
    \addlinespace
    PointNet++    & full stand set       & $-2.54$ & 0.84 & 2.39 & 0.53 & 2.21 \\
    PointNet++    & foliation $\le$ 75\,\% & \textbf{0.02} & \textbf{0.87} & \textbf{1.23} & \textbf{0.47} & \textbf{0.96} \\
    \addlinespace
    \multicolumn{7}{l}{\emph{HDHP-LAI}} \\
    Feature-MLP   & full stand set       & 0.59 & 0.82 & 1.13 & 0.90 & 0.48 \\
    Feature-MLP   & foliation $\le$ 75\,\% & \textbf{0.77} & \textbf{0.84} & \textbf{0.90} & \textbf{0.83} & \textbf{0.08} \\
    \addlinespace
    Random Forest & full stand set       & 0.20 & 0.83 & 1.55 & 0.88 & 1.06 \\
    Random Forest & foliation $\le$ 75\,\% & \textbf{0.68} & \textbf{0.85} & \textbf{1.04} & \textbf{0.80} & \textbf{0.42} \\
    \addlinespace
    PointNet++    & full stand set       & $-6.71$ & 0.79 & 4.61 & 1.00 & 4.36 \\
    PointNet++    & foliation $\le$ 75\,\% & \textbf{\boldmath$-0.93$} & \textbf{0.82} & \textbf{2.35} & \textbf{0.90} & \textbf{1.99} \\
    \bottomrule
  \end{tabular}}
\end{table}

%% file: tables/return_distributions.tex
\begin{table}[htbp]
\centering
\small
\caption{Return statistics of the synthetic and the real point clouds, compared inside the five LAI bins in which both domains have at least $15$ samples, which together span an LAI of $0$ to $6$. Binning by LAI removes most of the decline of the returns per pulse with canopy density from the comparison, but the two domains weight the bins differently.
Every quantity is computed over points, so a pulse counts once for each of its returns.
The multi-return share is an input of the hand-crafted descriptor, and the other quantities describe the per-point return channels of the raw-point encoders.
The ratio is the synthetic value divided by the real one.
$n=353$ synthetic and $n=354$ ECOSENSE samples.}
\label{tab:returndist}
\begin{tabular}{lccc}
\toprule
Quantity & Synthetic & ECOSENSE & Ratio \\
\midrule
    Single-return share & 0.38 & 0.33 & 1.2$\times$ \\
    Multi-return share ($>1$) & 0.62 & 0.67 & 0.9$\times$ \\
    Five-return share & 0.07 & 0.05 & 1.3$\times$ \\
    Mean return count of the source pulse & 2.29 & 2.29 & 1.0$\times$ \\
    Share that are the fifth return & 0.008 & 0.004 & 1.9$\times$ \\
\bottomrule
\end{tabular}
\end{table}

%% file: tables/return_channels.tex
\begin{table}[htbp]
  \centering
  \small
  \caption{Return-channel ablation: model performance on synthetic stands in (a) and on real data against the three field references in (b).
    \emph{Without} drops both per-point return channels and the multi-return fraction of the descriptor and is otherwise identical to \emph{with}.
    All values are total LAI, errors are in LAI units, and the $\text{fit}$ subscript marks the calibrated value.}
  \label{tab:returnchannels}

  \begin{subtable}{\linewidth}
    \centering
    \small
    \caption{Synthetic test stands.}
    \label{tab:returnchannels-syn}
    \resizebox{\ifdim\width>\linewidth\linewidth\else\width\fi}{!}{%
  \begin{tabular}{llcccc}
    \toprule
    Model & Returns & $R^2_{1:1}$ & $R^2_\text{fit}$ & $\mathrm{MAE}_{1:1}$ & $\mathrm{MAE}_\text{fit}$ \\
    \midrule
    Feature-MLP   & with    & \textbf{0.68} & \textbf{0.69} & \textbf{1.92} & \textbf{2.07} \\
    Feature-MLP   & without & 0.40 & 0.41 & 3.02 & 3.24 \\
    \addlinespace
    Random Forest & with    & \textbf{0.67} & \textbf{0.67} & \textbf{2.10} & \textbf{2.23} \\
    Random Forest & without & 0.32 & 0.36 & 3.41 & 3.50 \\
    \addlinespace
    PointNet++    & with    & \textbf{0.86} & \textbf{0.86} & \textbf{1.10} & \textbf{1.27} \\
    PointNet++    & without & 0.81 & 0.82 & 1.27 & 1.42 \\
    \bottomrule
  \end{tabular}}
  \end{subtable}

  \vspace{0.4em}

  \begin{subtable}{\linewidth}
    \centering
    \small
    \caption{Real data, against each field reference.}
    \label{tab:returnchannels-eco}
    \resizebox{\ifdim\width>\linewidth\linewidth\else\width\fi}{!}{%
  \begin{tabular}{llcccc}
    \toprule
    Model & Returns & $R^2_{1:1}$ & $R^2_\text{fit}$ & $\mathrm{MAE}_{1:1}$ & $\mathrm{MAE}_\text{fit}$ \\
    \midrule
    \multicolumn{6}{l}{\emph{DHP-LAI}} \\
    Feature-MLP   & with    & \textbf{0.62} & \textbf{0.68} & \textbf{0.87} & \textbf{0.83} \\
    Feature-MLP   & without & $-0.31$ & 0.56 & 1.71 & 0.98 \\
    \addlinespace
    Random Forest & with    & \textbf{0.55} & \textbf{0.68} & \textbf{0.87} & \textbf{0.82} \\
    Random Forest & without & $-4.61$ & 0.62 & 4.07 & 0.93 \\
    \addlinespace
    PointNet++    & with    & \textbf{\boldmath$-0.22$} & \textbf{0.75} & \textbf{1.51} & \textbf{0.72} \\
    PointNet++    & without & \textbf{\boldmath$-0.22$} & 0.66 & 1.56 & 0.83 \\
    \addlinespace
    \multicolumn{6}{l}{\emph{LT-LAI}} \\
    Feature-MLP   & with    & \textbf{0.73} & \textbf{0.81} & \textbf{0.66} & \textbf{0.56} \\
    Feature-MLP   & without & $-0.68$ & 0.73 & 2.01 & 0.63 \\
    \addlinespace
    Random Forest & with    & \textbf{0.75} & \textbf{0.85} & \textbf{0.67} & \textbf{0.49} \\
    Random Forest & without & $-5.65$ & 0.79 & 4.19 & 0.57 \\
    \addlinespace
    PointNet++    & with    & 0.02 & \textbf{0.87} & 1.23 & \textbf{0.47} \\
    PointNet++    & without & \textbf{0.25} & 0.73 & \textbf{1.15} & 0.68 \\
    \addlinespace
    \multicolumn{6}{l}{\emph{HDHP-LAI}} \\
    Feature-MLP   & with    & \textbf{0.77} & \textbf{0.84} & \textbf{0.90} & \textbf{0.83} \\
    Feature-MLP   & without & 0.23 & 0.73 & 1.89 & 1.08 \\
    \addlinespace
    Random Forest & with    & \textbf{0.68} & \textbf{0.85} & \textbf{1.04} & \textbf{0.80} \\
    Random Forest & without & $-1.76$ & 0.77 & 3.88 & 0.97 \\
    \addlinespace
    PointNet++    & with    & $-0.93$ & \textbf{0.82} & 2.35 & \textbf{0.90} \\
    PointNet++    & without & \textbf{\boldmath$-0.05$} & 0.80 & \textbf{1.83} & 0.92 \\
    \bottomrule
  \end{tabular}}
  \end{subtable}
\end{table}

%% file: tables/evergreen.tex
\begin{table}[htbp]
  \centering
  \small
  \caption{Evergreen share of the crown returns and ratio of the LAI in the Low-LAI season to the LAI in the High-LAI season, at the $9$ mixed/coniferous positions and on average at the $15$ deciduous positions. The view cone is the aggregation of Appendix~\ref{app:cone}.}
  \label{tab:evergreen}
  \resizebox{\ifdim\width>\linewidth\linewidth\else\width\fi}{!}{%
  \begin{tabular}{lccccccccc}
    \toprule
    & \multicolumn{2}{c}{Evergreen share} & & \multicolumn{3}{c}{LAI ratio, cylinder} & \multicolumn{3}{c}{LAI ratio, view cone} \\
    \cmidrule(lr){2-3}\cmidrule(lr){5-7}\cmidrule(lr){8-10}
    Position & Cylinder & View cone & HDHP-LAI & Gap fraction & Feature-MLP & PointNet++ & Feature-MLP & Random Forest & PointNet++ \\
    \midrule
    LT12 & 0.92 & 0.99 & 1.02 & 0.55 & 0.69 & 0.57 & 0.83 & 0.87 & 0.86 \\
    LT42 & 0.79 & 0.94 & 1.09 & 0.62 & 0.66 & 0.58 & 0.83 & 0.84 & 0.85 \\
    LT32 & 0.83 & 0.94 & 1.02 & 0.58 & 0.73 & 0.64 & 0.82 & 0.83 & 0.71 \\
    LT22 & 0.72 & 0.89 & 0.55 & 0.50 & 0.51 & 0.35 & 0.62 & 0.54 & 0.45 \\
    LT21 & 0.32 & 0.46 & 0.52 & 0.35 & 0.15 & 0.13 & 0.19 & 0.19 & 0.17 \\
    LT54 & 0.30 & 0.33 & 0.17 & 0.45 & 0.19 & 0.11 & 0.17 & 0.11 & 0.12 \\
    LT64 & 0.14 & 0.12 & 0.52 & 0.43 & 0.09 & 0.08 & 0.05 & 0.04 & 0.04 \\
    LT31 & 0.11 & 0.11 & 0.09 & 0.39 & 0.10 & 0.05 & 0.07 & 0.05 & 0.04 \\
    LT43 & 0.10 & 0.08 & 0.08 & 0.36 & 0.08 & 0.05 & 0.05 & 0.03 & 0.03 \\
    \midrule
    $15$ deciduous (mean) & 0.03 & 0.02 & 0.03 & 0.36 & 0.02 & 0.01 & 0.02 & 0.01 & 0.01 \\
    \bottomrule
  \end{tabular}}
\end{table}

%% file: tables/saturation.tex
\begin{table}[htbp]
  \centering
  \small
  \caption{Correlation with LAI at the standard deviation of the position means of HDHP-LAI in the High-LAI season, observed between the means of the $24$ reference positions against HDHP-LAI and simulated with exact labels on synthetic stands not used in training (gap fraction: all stands), by aggregation unit. For the cylinder of $109$ columns, the gap fraction is simulated directly and the trained models are extrapolated from the square units, with a fitted exponent and with exponent~$1$. Second line: $95$\,\% interval from a bootstrap of the positions (observed) and of the stands (simulated).}
  \label{tab:saturation}
  \resizebox{\ifdim\width>\linewidth\linewidth\else\width\fi}{!}{%
  \begin{tabular}{lccccc}
    \toprule
    & & \multicolumn{4}{c}{Simulated} \\
    \cmidrule(lr){3-6}
    & & & & \multicolumn{2}{c}{Cylinder ($109$ columns)} \\
    \cmidrule(lr){5-6}
    Model & Observed & $1$ column & $9 \times 9$ columns & fitted exponent & exponent~$1$ \\
    \midrule
    Gap fraction & 0.19 & 0.08 & 0.22 & \multicolumn{2}{c}{0.26} \\
    & {\footnotesize $-0.31$ to 0.55} & {\footnotesize 0.05 to 0.12} & {\footnotesize 0.03 to 0.38} & \multicolumn{2}{c}{{\footnotesize 0.03 to 0.50}} \\
    \addlinespace[3pt]
    Feature-MLP & 0.19 & 0.30 & 0.69 & 0.61 & 0.53 \\
    & {\footnotesize $-0.21$ to 0.62} & {\footnotesize 0.22 to 0.37} & {\footnotesize 0.49 to 1.00} & {\footnotesize 0.28 to 0.89} & {\footnotesize 0.23 to 0.85} \\
    \addlinespace[3pt]
    Random Forest & 0.33 & 0.27 & 0.79 & 0.66 & 0.58 \\
    & {\footnotesize $-0.02$ to 0.65} & {\footnotesize 0.22 to 0.33} & {\footnotesize 0.68 to 0.98} & {\footnotesize 0.55 to 0.76} & {\footnotesize 0.48 to 0.68} \\
    \addlinespace[3pt]
    PointNet++ & 0.47 & 0.61 & 0.89 & 0.77 & 0.72 \\
    & {\footnotesize 0.05 to 0.76} & {\footnotesize 0.56 to 0.69} & {\footnotesize 0.77 to 1.00} & {\footnotesize 0.48 to 0.92} & {\footnotesize 0.46 to 0.88} \\
    \addlinespace[3pt]
    KPConv & 0.34 & 0.52 & 0.89 & 0.82 & 0.76 \\
    & {\footnotesize $-0.06$ to 0.72} & {\footnotesize 0.47 to 0.60} & {\footnotesize 0.83 to 1.00} & {\footnotesize 0.72 to 0.94} & {\footnotesize 0.67 to 0.92} \\
    \bottomrule
  \end{tabular}}
\end{table}

%% file: tables/lower_canopy.tex
\begin{table}[htbp]
  \centering
  \small
  \caption{Spearman correlation between the $15$ deciduous reference positions: optical depth of the lower canopy ($1.8$ to $10$\,m) in the Low-LAI season, field references, and predictions as means over the $8$ dates of the High-LAI season. HDHP-LAI 2025 is the mean of the five campaigns from 2025-05-21 to 2025-10-01. The interval is the 95\,\% bootstrap interval over the positions.}
  \label{tab:lower-canopy}
  \resizebox{\ifdim\width>\linewidth\linewidth\else\width\fi}{!}{%
  \begin{tabular}{lcccc}
    \toprule
    & \multicolumn{2}{c}{Lower canopy, Low-LAI season} & LT-LAI & HDHP-LAI \\
    \cmidrule(lr){2-3}
    & $\rho$ & 95\,\% interval & 2024-09-20 & 2025 \\
    \midrule
    \multicolumn{5}{l}{\emph{Field references}} \\
    LT-LAI 2024-09-20 & 0.79 & 0.46 to 0.93 & -- & 0.64 \\
    LT-LAI 2024-09-30 & 0.77 & 0.42 to 0.91 & 0.96 & 0.64 \\
    HDHP-LAI 2025 & 0.81 & 0.46 to 0.96 & 0.64 & -- \\
    DHP-LAI 2024-09-20 & 0.03 & $-0.48$ to 0.52 & 0.16 & 0.28 \\
    \midrule
    \multicolumn{5}{l}{\emph{Predictions, High-LAI season}} \\
    Gap fraction & $-0.54$ & $-0.85$ to 0.00 & $-0.54$ & $-0.41$ \\
    Feature-MLP & $-0.12$ & $-0.61$ to 0.51 & $-0.02$ & 0.01 \\
    Random Forest & 0.12 & $-0.39$ to 0.61 & 0.17 & 0.32 \\
    PointNet++ & 0.25 & $-0.30$ to 0.67 & 0.11 & 0.42 \\
    KPConv & 0.09 & $-0.48$ to 0.62 & 0.02 & 0.19 \\
    \bottomrule
  \end{tabular}}
\end{table}

%% file: tables/profile_shape.tex
\begin{table}[htbp]
  \centering
  \small
  \caption{Vertical shape of the predicted LAI profile on the $8$ dates of the High-LAI season and on the $490$ base columns of the synthetic test stands. The distance is half the summed absolute difference of the shares per height bin of two profiles, and $r$ the correlation between the prediction columns of the mean height of the profile with that of the returns.}
  \label{tab:profile-shape}
  \resizebox{\ifdim\width>\linewidth\linewidth\else\width\fi}{!}{%
  \begin{tabular}{lcccccccccc}
    \toprule
    & \multicolumn{4}{c}{Share per height (m)} & Mean & \multicolumn{2}{c}{Distance to} & Columns & \multicolumn{2}{c}{Synthetic stands} \\
    \cmidrule(lr){2-5}\cmidrule(lr){7-8}\cmidrule(lr){10-11}
    & $<10$ & $10$--$20$ & $20$--$28$ & $\geq 28$ & height (m) & returns & gap fraction & $r$ & mean height MAE (m) & $R^2_{1:1}$ \\
    \midrule
    \multicolumn{11}{l}{\emph{$15$ deciduous positions}} \\
    Returns & 0.01 & 0.08 & 0.68 & 0.22 & 25.2 &  & 0.38 &  &  &  \\
    Gap-fraction profile & 0.11 & 0.30 & 0.52 & 0.07 & 20.1 & 0.38 &  &  &  &  \\
    Feature-MLP & 0.01 & 0.11 & 0.71 & 0.16 & 24.5 & 0.08 & 0.33 & 0.87 & 1.04 & 0.70 \\
    Random Forest & 0.02 & 0.23 & 0.62 & 0.13 & 23.0 & 0.20 & 0.19 & 0.82 & 1.37 & 0.56 \\
    PointNet++ & 0.01 & 0.15 & 0.72 & 0.12 & 23.9 & 0.19 & 0.27 & 0.93 & 0.41 & 0.84 \\
    PointNet & 0.00 & 0.15 & 0.71 & 0.13 & 24.1 & 0.16 & 0.26 & 0.92 & 0.41 & 0.77 \\
    KPConv & 0.01 & 0.15 & 0.80 & 0.05 & 23.1 & 0.33 & 0.28 & 0.86 & 0.61 & 0.82 \\
    \midrule
    \multicolumn{11}{l}{\emph{$9$ mixed/coniferous positions}} \\
    Returns & 0.02 & 0.15 & 0.62 & 0.21 & 24.2 &  & 0.34 &  &  &  \\
    Gap-fraction profile & 0.12 & 0.37 & 0.44 & 0.07 & 19.2 & 0.34 &  &  &  &  \\
    Feature-MLP & 0.02 & 0.16 & 0.64 & 0.18 & 24.0 & 0.04 & 0.33 & 0.93 &  &  \\
    Random Forest & 0.03 & 0.24 & 0.57 & 0.15 & 22.7 & 0.11 & 0.23 & 0.91 &  &  \\
    PointNet++ & 0.02 & 0.22 & 0.63 & 0.13 & 23.0 & 0.13 & 0.27 & 0.94 &  &  \\
    PointNet & 0.01 & 0.19 & 0.64 & 0.16 & 23.8 & 0.08 & 0.30 & 0.94 &  &  \\
    KPConv & 0.02 & 0.23 & 0.70 & 0.05 & 22.1 & 0.25 & 0.27 & 0.90 &  &  \\
    \bottomrule
  \end{tabular}}
\end{table}

%% file: tables/calibration_oos.tex
\begin{table}[htbp]
  \centering
  \small
  \caption{Linear calibration against HDHP-LAI fitted on part of the observations and scored about the $1{:}1$ line on the others, over all $24$ reference positions. For the random subsets, the calibration is fitted on the chosen positions and dates and scored on all other positions and dates, and the table gives the median of $2{,}000$ draws. The last row uses no field data, and rescales each model by one factor to the mean of the gap-fraction baseline over all positions and dates.}
  \label{tab:calibration-oos}
  \resizebox{\ifdim\width>\linewidth\linewidth\else\width\fi}{!}{%
  \begin{tabular}{lccccc}
    \toprule
    Calibration & Gap fraction & Feature-MLP & Random Forest & PointNet++ & KPConv \\
    \midrule
    \multicolumn{6}{l}{\emph{$R^2_{1:1}$}} \\
    All observations (in-sample, $R^2_\text{fit}$) & 0.65 & 0.84 & 0.85 & 0.82 & 0.82 \\
    Leave one position out & 0.63 & 0.83 & 0.84 & 0.82 & 0.81 \\
    Leave one date out & 0.65 & 0.84 & 0.85 & 0.82 & 0.81 \\
    5 positions, 1 High-LAI and 1 Low-LAI date & 0.56 & 0.80 & 0.82 & 0.76 & 0.77 \\
    10 positions, 1 High-LAI and 1 Low-LAI date & 0.60 & 0.81 & 0.82 & 0.77 & 0.77 \\
    5 positions, 2 High-LAI and 2 Low-LAI dates & 0.57 & 0.80 & 0.82 & 0.77 & 0.77 \\
    Fitted on 2024/25, scored on the later dates & 0.54 & 0.79 & 0.81 & 0.53 & 0.62 \\
    Fitted on the later dates, scored on 2024/25 & 0.60 & 0.79 & 0.80 & 0.75 & 0.76 \\
    Scaled to the mean of the gap-fraction baseline & -- & 0.80 & 0.81 & 0.74 & 0.74 \\
    \midrule
    \multicolumn{6}{l}{\emph{$\mathrm{RMSE}_{1:1}$ (LAI units)}} \\
    All observations (in-sample, $\mathrm{RMSE}_\text{fit}$) & 1.48 & 1.00 & 0.97 & 1.06 & 1.07 \\
    Leave one position out & 1.54 & 1.03 & 0.99 & 1.08 & 1.10 \\
    Leave one date out & 1.49 & 1.02 & 0.98 & 1.08 & 1.09 \\
    5 positions, 1 High-LAI and 1 Low-LAI date & 1.67 & 1.11 & 1.07 & 1.21 & 1.20 \\
    10 positions, 1 High-LAI and 1 Low-LAI date & 1.58 & 1.08 & 1.04 & 1.19 & 1.17 \\
    5 positions, 2 High-LAI and 2 Low-LAI dates & 1.62 & 1.10 & 1.05 & 1.16 & 1.17 \\
    Fitted on 2024/25, scored on the later dates & 1.75 & 1.19 & 1.11 & 1.76 & 1.59 \\
    Fitted on the later dates, scored on 2024/25 & 1.42 & 1.03 & 1.00 & 1.13 & 1.10 \\
    Scaled to the mean of the gap-fraction baseline & -- & 1.11 & 1.09 & 1.29 & 1.29 \\
    \bottomrule
  \end{tabular}}
\end{table}

%% file: tables/appendix_synthetic.tex
\begin{table}[htbp]
  \centering
  \small
  \caption{Model performance on the synthetic test stands for the total LAI in (a) and the vertical LAI profile in (b).
    The $\text{fit}$ subscript marks the value after the linear calibration.
    Errors in LAI units, for the profile in partial LAI per height bin.
    $n=4410$ (Section~\ref{sec:eval-synth}).}
  \label{tab:synthetic}

  \begin{subtable}{\linewidth}
    \centering
    \small
    \caption{Total LAI.}
    \label{tab:synthetic-total}
    \resizebox{\ifdim\width>\linewidth\linewidth\else\width\fi}{!}{%
  \begin{tabular}{llcccccc}
    \toprule
    Model & Group & $R^2_{1:1}$ & $R^2_\text{fit}$ & $\mathrm{MAE}_{1:1}$ & $\mathrm{MAE}_\text{fit}$ & $\mathrm{RMSE}_{1:1}$ & $\mathrm{RMSE}_\text{fit}$ \\
    \midrule
    Feature-MLP   & hand-crafted features & 0.68 & 0.69 & 1.92 & 2.07 & 3.75 & 3.67 \\
    Random Forest & hand-crafted features & 0.67 & 0.67 & 2.10 & 2.23 & 3.84 & 3.82 \\
    PointNet++    & raw-point encoder     & \underline{0.86} & 0.86 & 1.10 & 1.27 & 2.53 & 2.47 \\
    PointNet      & raw-point encoder     & 0.82 & 0.84 & 1.14 & 1.43 & 2.82 & 2.69 \\
    KPConv        & raw-point encoder     & 0.85 & 0.85 & 1.19 & 1.28 & 2.57 & 2.55 \\
    Fusion-A      & fusion                & 0.85 & 0.86 & \textbf{1.02} & 1.26 & 2.56 & 2.45 \\
    Fusion-B      & fusion                & \textbf{0.87} & \underline{0.87} & \underline{1.03} & \textbf{1.17} & \textbf{2.40} & \underline{2.37} \\
    Fusion-C      & fusion                & \underline{0.86} & \textbf{0.88} & 1.05 & \underline{1.19} & \underline{2.46} & \textbf{2.34} \\
    \bottomrule
  \end{tabular}}
  \end{subtable}

  \vspace{1.1em}

  \begin{subtable}{\linewidth}
    \centering
    \small
    \caption{Vertical LAI profile, as partial LAI per 2\,m height bin.}
    \label{tab:synthetic-profile}
    \resizebox{\ifdim\width>\linewidth\linewidth\else\width\fi}{!}{%
  \begin{tabular}{llcccccc}
    \toprule
    Model & Group & $R^2_{1:1}$ & $R^2_\text{fit}$ & $\mathrm{MAE}_{1:1}$ & $\mathrm{MAE}_\text{fit}$ & $\mathrm{RMSE}_{1:1}$ & $\mathrm{RMSE}_\text{fit}$ \\
    \midrule
    Feature-MLP   & hand-crafted features & 0.70 & 0.71 & 0.11 & 0.13 & 0.48 & 0.47 \\
    Random Forest & hand-crafted features & 0.57 & 0.57 & 0.14 & 0.15 & 0.57 & 0.57 \\
    PointNet++    & raw-point encoder     & \textbf{0.85} & 0.85 & \underline{0.07} & \underline{0.10} & \textbf{0.33} & 0.33 \\
    PointNet      & raw-point encoder     & 0.79 & 0.82 & \underline{0.07} & 0.11 & 0.39 & 0.37 \\
    KPConv        & raw-point encoder     & 0.82 & 0.82 & 0.08 & \textbf{0.09} & 0.37 & 0.37 \\
    Fusion-A      & fusion                & \underline{0.84} & \underline{0.86} & \textbf{0.06} & \textbf{0.09} & \underline{0.34} & \underline{0.32} \\
    Fusion-B      & fusion                & \textbf{0.85} & \underline{0.86} & \underline{0.07} & \textbf{0.09} & \textbf{0.33} & \underline{0.32} \\
    Fusion-C      & fusion                & \textbf{0.85} & \textbf{0.87} & \textbf{0.06} & \textbf{0.09} & \underline{0.34} & \textbf{0.31} \\
    \bottomrule
  \end{tabular}}
  \end{subtable}
\end{table}

%% file: tables/synthetic_base_only.tex
\begin{table}[htbp]
\centering
\small
\caption{$R^2_{1:1}$ on the full synthetic test partition ($n=4{,}410$) and on the $490$ base prediction columns alone, with the eight augmentation variants of each removed (Section~\ref{sec:eval-synth}).}
\label{tab:baseonly}
\setlength{\tabcolsep}{5pt}
\resizebox{\ifdim\width>\linewidth\linewidth\else\width\fi}{!}{%
\begin{tabular}{lcccccc}
\toprule
 & \multicolumn{3}{c}{Total LAI, $R^2_{1:1}$} & \multicolumn{3}{c}{Vertical profile, $R^2_{1:1}$} \\
\cmidrule(lr){2-4}\cmidrule(lr){5-7}
Model & all & base & $\Delta$ & all & base & $\Delta$ \\
\midrule
Feature-MLP & 0.68 & 0.69 & $+0.004$ & 0.70 & 0.70 & $+0.006$ \\
Random Forest & 0.67 & 0.66 & $-0.001$ & 0.57 & 0.56 & $-0.009$ \\
PointNet++ & 0.86 & 0.84 & $-0.014$ & 0.85 & 0.84 & $-0.015$ \\
PointNet & 0.82 & 0.80 & $-0.016$ & 0.79 & 0.77 & $-0.019$ \\
KPConv & 0.85 & 0.84 & $-0.006$ & 0.82 & 0.82 & $+0.001$ \\
Fusion-A & 0.85 & 0.84 & $-0.009$ & 0.84 & 0.83 & $-0.010$ \\
Fusion-B & 0.87 & 0.86 & $-0.013$ & 0.85 & 0.84 & $-0.015$ \\
Fusion-C & 0.86 & 0.85 & $-0.016$ & 0.85 & 0.83 & $-0.013$ \\
\bottomrule
\end{tabular}}
\end{table}

%% file: tables/transfer_error.tex
\begin{subtable}{\linewidth}
  \centering
  \small
  \caption{Error magnitude, as MAE in LAI units.}
  \label{tab:transfer-mae}
  \resizebox{\ifdim\width>\linewidth\linewidth\else\width\fi}{!}{%
  \begin{tabular}{llcccccc}
    \toprule
    & & \multicolumn{3}{c}{$\mathrm{MAE}_{1:1}$ (uncalibrated)} & \multicolumn{3}{c}{$\mathrm{MAE}_\text{fit}$ (calibrated)} \\
    \cmidrule(lr){3-5}\cmidrule(lr){6-8}
    Model & Group & DHP-LAI & LT-LAI & HDHP-LAI & DHP-LAI & LT-LAI & HDHP-LAI \\
    \midrule
    Gap fraction  & parametric baseline   & \underline{1.11} & 0.86 & 1.36 & 0.88 & 0.56 & 1.23 \\
    \softsep{8}
    Feature-MLP   & hand-crafted features & \textbf{0.87} & \textbf{0.66} & \textbf{0.90} & 0.83 & 0.56 & 0.83 \\
    Random Forest & hand-crafted features & \textbf{0.87} & \underline{0.67} & \underline{1.04} & 0.82 & 0.49 & \textbf{0.80} \\
    PointNet++    & raw-point encoder     & 1.51 & 1.23 & 2.35 & 0.72 & \underline{0.47} & 0.90 \\
    PointNet      & raw-point encoder     & 1.51 & 1.26 & 2.14 & 0.76 & 0.50 & 0.89 \\
    KPConv        & raw-point encoder     & 1.31 & 1.13 & 1.95 & 0.76 & 0.49 & 0.89 \\
    Fusion-A      & fusion                & 1.27 & 1.04 & 2.00 & 0.72 & 0.49 & 0.86 \\
    Fusion-B      & fusion                & 1.13 & 0.89 & 1.76 & \textbf{0.67} & \textbf{0.43} & \underline{0.82} \\
    Fusion-C      & fusion                & 1.38 & 1.12 & 2.13 & \underline{0.70} & \underline{0.47} & 0.86 \\
    \bottomrule
  \end{tabular}}
\end{subtable}

%% file: tables/transfer_rmse.tex
\begin{subtable}{\linewidth}
  \centering
  \small
  \caption{Error magnitude, as RMSE in LAI units.}
  \label{tab:transfer-rmse}
  \resizebox{\ifdim\width>\linewidth\linewidth\else\width\fi}{!}{%
  \begin{tabular}{llcccccc}
    \toprule
    & & \multicolumn{3}{c}{$\mathrm{RMSE}_{1:1}$ (uncalibrated)} & \multicolumn{3}{c}{$\mathrm{RMSE}_\text{fit}$ (calibrated)} \\
    \cmidrule(lr){3-5}\cmidrule(lr){6-8}
    Model & Group & DHP-LAI & LT-LAI & HDHP-LAI & DHP-LAI & LT-LAI & HDHP-LAI \\
    \midrule
    Gap fraction  & parametric baseline   & 1.32 & 1.02 & 1.60 & 1.10 & 0.75 & 1.48 \\
    \softsep{8}
    Feature-MLP   & hand-crafted features & \textbf{1.11} & \underline{0.87} & \textbf{1.20} & 1.03 & 0.73 & 1.00 \\
    Random Forest & hand-crafted features & \underline{1.21} & \textbf{0.84} & \underline{1.43} & 1.02 & 0.66 & \textbf{0.97} \\
    PointNet++    & raw-point encoder     & 1.99 & 1.67 & 3.50 & \underline{0.90} & \underline{0.62} & 1.06 \\
    PointNet      & raw-point encoder     & 1.98 & 1.64 & 3.07 & 0.93 & 0.63 & 1.04 \\
    KPConv        & raw-point encoder     & 1.74 & 1.51 & 2.85 & 0.94 & 0.64 & 1.07 \\
    Fusion-A      & fusion                & 1.70 & 1.36 & 2.92 & 0.92 & 0.65 & 1.01 \\
    Fusion-B      & fusion                & 1.47 & 1.12 & 2.58 & \textbf{0.87} & \textbf{0.58} & \underline{0.98} \\
    Fusion-C      & fusion                & 1.83 & 1.47 & 3.12 & \underline{0.90} & \underline{0.62} & 1.02 \\
    \bottomrule
  \end{tabular}}
\end{subtable}

%% file: tables/hdhp_groups.tex
\begin{table}[htbp]
  \centering
  \small
  \caption{Model performance on real data against HDHP-LAI for every method, by group of reference positions: all $24$ positions ($n=600$), the $15$ deciduous ($n=375$) and the $9$ mixed/coniferous positions ($n=225$), each on $25$ dates.
    The uncalibrated metrics are $R^2_{1:1}$, $\mathrm{RMSE}_{1:1}$, $\mathrm{MAE}_{1:1}$, the bias and the slope $a$ (Table~\ref{tab:metrics}), and the calibrated ones $R^2_\text{fit}$, $\mathrm{RMSE}_\text{fit}$ and $\mathrm{MAE}_\text{fit}$, with the calibration fitted within each group.
    Errors and bias are in LAI units.}
  \label{tab:hdhp-groups}
  \resizebox{\ifdim\width>\linewidth\linewidth\else\width\fi}{!}{%
  \begin{tabular}{lcccccccc}
    \toprule
    & \multicolumn{5}{c}{Uncalibrated} & \multicolumn{3}{c}{Calibrated} \\
    \cmidrule(lr){2-6}\cmidrule(lr){7-9}
    Model & $R^2_{1:1}$ & $\mathrm{RMSE}_{1:1}$ & $\mathrm{MAE}_{1:1}$ & Bias & Slope $a$ & $R^2_\text{fit}$ & $\mathrm{RMSE}_\text{fit}$ & $\mathrm{MAE}_\text{fit}$ \\
    \midrule
    \multicolumn{9}{l}{\emph{All $24$ reference positions ($n=600$)}} \\
    \addlinespace[2pt]
    Gap fraction  & 0.59 & 1.60 & 1.36 & $-0.14$ & 0.46 & 0.65 & 1.48 & 1.23 \\
    \softsep{9}
    Feature-MLP   & \textbf{0.77} & \textbf{1.20} & \textbf{0.90} & 0.08 & 1.07 & \underline{0.84} & 1.00 & 0.83 \\
    Random Forest & \underline{0.68} & \underline{1.43} & \underline{1.04} & 0.42 & 1.20 & \textbf{0.85} & \textbf{0.97} & \textbf{0.80} \\
    PointNet++    & $-0.93$ & 3.50 & 2.35 & 1.99 & 1.79 & 0.82 & 1.06 & 0.90 \\
    PointNet      & $-0.49$ & 3.07 & 2.14 & 1.67 & 1.69 & 0.83 & 1.04 & 0.89 \\
    KPConv        & $-0.28$ & 2.85 & 1.95 & 1.47 & 1.61 & 0.82 & 1.07 & 0.89 \\
    Fusion-A      & $-0.35$ & 2.92 & 2.00 & 1.62 & 1.64 & \underline{0.84} & 1.01 & 0.86 \\
    Fusion-B      & $-0.05$ & 2.58 & 1.76 & 1.41 & 1.55 & \textbf{0.85} & \underline{0.98} & \underline{0.82} \\
    Fusion-C      & $-0.54$ & 3.12 & 2.13 & 1.73 & 1.70 & \underline{0.84} & 1.02 & 0.86 \\
    \midrule
    \multicolumn{9}{l}{\emph{$15$ deciduous positions ($n=375$)}} \\
    \addlinespace[2pt]
    Gap fraction  & 0.71 & 1.47 & 1.27 & 0.40 & 0.52 & 0.86 & 1.01 & 0.77 \\
    \softsep{9}
    Feature-MLP   & \textbf{0.85} & \textbf{1.06} & \textbf{0.75} & 0.21 & 1.11 & \underline{0.90} & \underline{0.85} & \underline{0.66} \\
    Random Forest & \underline{0.76} & \underline{1.33} & \underline{0.91} & 0.54 & 1.24 & \textbf{0.92} & \textbf{0.79} & \textbf{0.60} \\
    PointNet++    & $-0.76$ & 3.61 & 2.33 & 2.05 & 1.87 & 0.89 & 0.89 & 0.71 \\
    PointNet      & $-0.29$ & 3.10 & 2.06 & 1.67 & 1.73 & 0.89 & 0.91 & 0.73 \\
    KPConv        & $-0.18$ & 2.97 & 1.93 & 1.59 & 1.69 & 0.89 & 0.92 & 0.72 \\
    Fusion-A      & $-0.22$ & 3.01 & 1.95 & 1.65 & 1.71 & 0.89 & 0.89 & 0.70 \\
    Fusion-B      & 0.05 & 2.66 & 1.71 & 1.44 & 1.61 & \underline{0.90} & 0.88 & 0.69 \\
    Fusion-C      & $-0.41$ & 3.24 & 2.09 & 1.79 & 1.78 & 0.89 & 0.89 & 0.70 \\
    \midrule
    \multicolumn{9}{l}{\emph{$9$ mixed/coniferous positions ($n=225$)}} \\
    \addlinespace[2pt]
    Gap fraction  & 0.05 & 1.80 & 1.50 & $-1.05$ & 0.42 & 0.37 & 1.46 & 1.19 \\
    \softsep{9}
    Feature-MLP   & \textbf{0.43} & \textbf{1.39} & \textbf{1.14} & $-0.14$ & 1.06 & 0.67 & 1.06 & 0.90 \\
    Random Forest & \underline{0.27} & \underline{1.57} & \underline{1.26} & 0.23 & 1.21 & 0.69 & 1.03 & 0.88 \\
    PointNet++    & $-2.20$ & 3.30 & 2.40 & 1.88 & 1.78 & 0.67 & 1.06 & 0.91 \\
    PointNet      & $-1.71$ & 3.03 & 2.29 & 1.67 & 1.75 & \underline{0.70} & 1.02 & 0.88 \\
    KPConv        & $-1.04$ & 2.63 & 1.97 & 1.27 & 1.58 & 0.67 & 1.06 & 0.91 \\
    Fusion-A      & $-1.26$ & 2.77 & 2.07 & 1.57 & 1.64 & \underline{0.70} & \underline{1.00} & \underline{0.86} \\
    Fusion-B      & $-0.74$ & 2.43 & 1.83 & 1.37 & 1.54 & \textbf{0.72} & \textbf{0.97} & \textbf{0.83} \\
    Fusion-C      & $-1.51$ & 2.92 & 2.18 & 1.63 & 1.71 & \underline{0.70} & \underline{1.00} & \underline{0.86} \\
    \bottomrule
  \end{tabular}}
\end{table}

%% file: sections/backmatter.tex
\section*{Code and data availability}
The data of this study are available at FreiData under CC BY 4.0 (\url{https://doi.org/10.60493/14ecd-63209}): the synthetic point clouds with their LAI labels and training samples, the ECOSENSE UAV LiDAR point clouds around the 24 reference positions with the HDHP-LAI reference, the trained models and the model results.
The tree meshes are not included because of the license of The Grove.
The code, including the HELIOS++ scan script of Appendix~\ref{app:vls}, is available at \url{https://github.com/tommots/ml_lidar_lai} under the MIT license.

The interactive LAI canopy viewer is available at \url{https://tommots.github.io/ml_lidar_lai_viewer/}, and its code at \url{https://github.com/tommots/ml_lidar_lai_viewer} (code under the MIT license, data under CC BY 4.0).

\section*{CRediT authorship contribution statement}
\textbf{Tom Jaksztat:} Conceptualization, Data curation, Formal analysis, Investigation (synthetic data generation, real data acquisition), Methodology, Software, Visualization, Writing -- original draft, Writing -- review \& editing.
\textbf{Maximilian Sperlich:} Investigation (synthetic data generation), Writing -- review \& editing.
\textbf{Matthias Gassilloud:} Investigation (real data acquisition).
\textbf{Hannah Weiser:} Investigation (synthetic data generation), Writing -- review \& editing.
\textbf{Bernhard Höfle:} Writing -- review \& editing.
\textbf{Simon Lotz:} Investigation (synthetic data generation, real data acquisition), Writing -- review \& editing.
\textbf{Salim Soltani:} Investigation (real data acquisition), Writing -- review \& editing.
\textbf{Anna Göritz:} Investigation (real data acquisition), Writing -- review \& editing.
\textbf{Julian Frey:} Investigation (real data acquisition), Writing -- review \& editing.
\textbf{Thomas Seifert:} Funding acquisition, Writing -- review \& editing.
\textbf{Teja Kattenborn:} Conceptualization, Formal analysis, Funding acquisition, Methodology, Supervision, Visualization, Writing -- review \& editing.

\section*{Declaration of generative AI and AI-assisted technologies in the manuscript preparation process}
The authors used Claude (Anthropic, San Francisco, USA) as a language support tool to improve grammar, clarity and readability during manuscript preparation, and as a programming assistant in the development of the analysis code.
All text and code were reviewed, validated and edited by the authors, who confirm that the content reflects their original research and conclusions and take full responsibility for the final article.

\section*{Declaration of competing interest}
The authors declare that they have no known competing financial interests or personal relationships that could have appeared to influence the work reported in this paper.

\section*{Acknowledgments}
The study was funded by the Eva Mayr-Stihl Foundation through the XR Future Forests Lab at the Faculty of Environment and Natural Resources, University of Freiburg. Moreover, funding was received from the German Research Foundation (DFG) under the project UAV-mounted dual-wavelength LiDAR for leaf water content retrieval (LeafH2O, project-no. 541018379) and the collaborative Research Centre ECOSENSE (SFB1537).

%% file: main.bbl
\begin{thebibliography}{101}
\expandafter\ifx\csname natexlab\endcsname\relax\def\natexlab#1{#1}\fi
\providecommand{\url}[1]{\texttt{#1}}
\providecommand{\href}[2]{#2}
\providecommand{\path}[1]{#1}
\providecommand{\DOIprefix}{doi:}
\providecommand{\ArXivprefix}{arXiv:}
\providecommand{\URLprefix}{URL: }
\providecommand{\Pubmedprefix}{pmid:}
\providecommand{\doi}[1]{\href{http://dx.doi.org/#1}{\path{#1}}}
\providecommand{\Pubmed}[1]{\href{pmid:#1}{\path{#1}}}
\providecommand{\bibinfo}[2]{#2}
\ifx\xfnm\relax \def\xfnm[#1]{\unskip,\space#1}\fi
\bibitem[{\AA{}kerblom et~al.(2018)\AA{}kerblom, Raumonen, Casella, Disney,
  Danson, Gaulton, Schofield and Kaasalainen}]{Akerblom2018}
\bibinfo{author}{\AA{}kerblom, M.}, \bibinfo{author}{Raumonen, P.},
  \bibinfo{author}{Casella, E.}, \bibinfo{author}{Disney, M.I.},
  \bibinfo{author}{Danson, F.M.}, \bibinfo{author}{Gaulton, R.},
  \bibinfo{author}{Schofield, L.A.}, \bibinfo{author}{Kaasalainen, M.},
  \bibinfo{year}{2018}.
\newblock \bibinfo{title}{Non-intersecting leaf insertion algorithm for tree
  structure models}.
\newblock \bibinfo{journal}{Interface Focus} \bibinfo{volume}{8},
  \bibinfo{pages}{20170045}.
\newblock \URLprefix
  \url{https://royalsocietypublishing.org/doi/10.1098/rsfs.2017.0045},
  \DOIprefix\doi{10.1098/rsfs.2017.0045}.
\bibitem[{Almeida et~al.(2019)Almeida, Stark, Shao, Schietti, Nelson, Silva,
  Gorgens, Valbuena, Papa and Brancalion}]{Almeida2019}
\bibinfo{author}{Almeida, D.R.A.d.}, \bibinfo{author}{Stark, S.C.},
  \bibinfo{author}{Shao, G.}, \bibinfo{author}{Schietti, J.},
  \bibinfo{author}{Nelson, B.W.}, \bibinfo{author}{Silva, C.A.},
  \bibinfo{author}{Gorgens, E.B.}, \bibinfo{author}{Valbuena, R.},
  \bibinfo{author}{Papa, D.d.A.}, \bibinfo{author}{Brancalion, P.H.S.},
  \bibinfo{year}{2019}.
\newblock \bibinfo{title}{Optimizing the {Remote} {Detection} of {Tropical}
  {Rainforest} {Structure} with {Airborne} {Lidar}: {Leaf} {Area} {Profile}
  {Sensitivity} to {Pulse} {Density} and {Spatial} {Sampling}}.
\newblock \bibinfo{journal}{Remote Sensing} \bibinfo{volume}{11},
  \bibinfo{pages}{92}.
\newblock \URLprefix \url{https://www.mdpi.com/2072-4292/11/1/92},
  \DOIprefix\doi{10.3390/rs11010092}.
\bibitem[{Anderegg et~al.(2019)Anderegg, Anderegg and Huang}]{Anderegg2019}
\bibinfo{author}{Anderegg, W.R.L.}, \bibinfo{author}{Anderegg, L.D.L.},
  \bibinfo{author}{Huang, C.y.}, \bibinfo{year}{2019}.
\newblock \bibinfo{title}{Testing early warning metrics for drought-induced
  tree physiological stress and mortality}.
\newblock \bibinfo{journal}{Global Change Biology} \bibinfo{volume}{25},
  \bibinfo{pages}{2459--2469}.
\newblock \URLprefix
  \url{https://onlinelibrary.wiley.com/doi/abs/10.1111/gcb.14655},
  \DOIprefix\doi{10.1111/gcb.14655}.
\bibitem[{von Arx et~al.(2013)von Arx, Graf~Pannatier, Thimonier and
  Rebetez}]{vonArx2013}
\bibinfo{author}{von Arx, G.}, \bibinfo{author}{Graf~Pannatier, E.},
  \bibinfo{author}{Thimonier, A.}, \bibinfo{author}{Rebetez, M.},
  \bibinfo{year}{2013}.
\newblock \bibinfo{title}{Microclimate in forests with varying leaf area index
  and soil moisture: potential implications for seedling establishment in a
  changing climate}.
\newblock \bibinfo{journal}{Journal of Ecology} \bibinfo{volume}{101},
  \bibinfo{pages}{1201--1213}.
\newblock \URLprefix
  \url{https://onlinelibrary.wiley.com/doi/abs/10.1111/1365-2745.12121},
  \DOIprefix\doi{10.1111/1365-2745.12121}.
\bibitem[{B\'eland et~al.(2014)B\'eland, Baldocchi, Widlowski, Fournier and
  Verstraete}]{Beland2014}
\bibinfo{author}{B\'eland, M.}, \bibinfo{author}{Baldocchi, D.D.},
  \bibinfo{author}{Widlowski, J.L.}, \bibinfo{author}{Fournier, R.A.},
  \bibinfo{author}{Verstraete, M.M.}, \bibinfo{year}{2014}.
\newblock \bibinfo{title}{On seeing the wood from the leaves and the role of
  voxel size in determining leaf area distribution of forests with terrestrial
  {LiDAR}}.
\newblock \bibinfo{journal}{Agricultural and Forest Meteorology}
  \bibinfo{volume}{184}, \bibinfo{pages}{82--97}.
\newblock \URLprefix
  \url{https://www.sciencedirect.com/science/article/pii/S0168192313002608},
  \DOIprefix\doi{10.1016/j.agrformet.2013.09.005}.
\bibitem[{B\'eland et~al.(2011)B\'eland, Widlowski, Fournier, C\^ot\'e and
  Verstraete}]{Beland2011}
\bibinfo{author}{B\'eland, M.}, \bibinfo{author}{Widlowski, J.L.},
  \bibinfo{author}{Fournier, R.A.}, \bibinfo{author}{C\^ot\'e, J.F.},
  \bibinfo{author}{Verstraete, M.M.}, \bibinfo{year}{2011}.
\newblock \bibinfo{title}{Estimating leaf area distribution in savanna trees
  from terrestrial {LiDAR} measurements}.
\newblock \bibinfo{journal}{Agricultural and Forest Meteorology}
  \bibinfo{volume}{151}, \bibinfo{pages}{1252--1266}.
\newblock \URLprefix
  \url{https://www.sciencedirect.com/science/article/pii/S0168192311001481},
  \DOIprefix\doi{10.1016/j.agrformet.2011.05.004}.
\bibitem[{Bhatta et~al.(2026)Bhatta, Chaity and Van~Aardt}]{Bhatta2026}
\bibinfo{author}{Bhatta, R.}, \bibinfo{author}{Chaity, M.D.},
  \bibinfo{author}{Van~Aardt, J.}, \bibinfo{year}{2026}.
\newblock \bibinfo{title}{A {Novel} {Data}-{Driven} {Approach} to {Leaf} {Area}
  {Index} {Modeling} {Using} {High}-{Fidelity} {Simulation}-{Based}
  {Full}-{Waveform} {LiDAR} {Data}}.
\newblock \bibinfo{journal}{IEEE Journal of Selected Topics in Applied Earth
  Observations and Remote Sensing} \bibinfo{volume}{19},
  \bibinfo{pages}{4693--4716}.
\newblock \URLprefix \url{https://ieeexplore.ieee.org/document/11344787/},
  \DOIprefix\doi{10.1109/JSTARS.2026.3652921}.
\bibitem[{Bonan(2008)}]{Bonan2008}
\bibinfo{author}{Bonan, G.B.}, \bibinfo{year}{2008}.
\newblock \bibinfo{title}{Forests and {Climate} {Change}: {Forcings},
  {Feedbacks}, and the {Climate} {Benefits} of {Forests}}.
\newblock \bibinfo{journal}{Science} \bibinfo{volume}{320},
  \bibinfo{pages}{1444--1449}.
\newblock \URLprefix \url{https://www.science.org/doi/10.1126/science.1155121},
  \DOIprefix\doi{10.1126/science.1155121}.
\bibitem[{Bornand et~al.(2024)Bornand, Abegg, Morsdorf and
  Rehush}]{Bornand2024}
\bibinfo{author}{Bornand, A.}, \bibinfo{author}{Abegg, M.},
  \bibinfo{author}{Morsdorf, F.}, \bibinfo{author}{Rehush, N.},
  \bibinfo{year}{2024}.
\newblock \bibinfo{title}{Completing {3D} point clouds of individual trees
  using deep learning}.
\newblock \bibinfo{journal}{Methods in Ecology and Evolution}
  \bibinfo{volume}{15}, \bibinfo{pages}{2010--2023}.
\newblock \URLprefix
  \url{https://onlinelibrary.wiley.com/doi/abs/10.1111/2041-210X.14412},
  \DOIprefix\doi{10.1111/2041-210X.14412}.
\bibitem[{Br\'eda(2003)}]{Breda2003}
\bibinfo{author}{Br\'eda, N.J.J.}, \bibinfo{year}{2003}.
\newblock \bibinfo{title}{Ground-based measurements of leaf area index: a
  review of methods, instruments and current controversies}.
\newblock \bibinfo{journal}{Journal of Experimental Botany}
  \bibinfo{volume}{54}, \bibinfo{pages}{2403--2417}.
\newblock \URLprefix \url{https://doi.org/10.1093/jxb/erg263},
  \DOIprefix\doi{10.1093/jxb/erg263}.
\bibitem[{Breiman(2001)}]{Breiman2001}
\bibinfo{author}{Breiman, L.}, \bibinfo{year}{2001}.
\newblock \bibinfo{title}{Random {Forests}}.
\newblock \bibinfo{journal}{Machine Learning} \bibinfo{volume}{45},
  \bibinfo{pages}{5--32}.
\newblock \URLprefix \url{https://doi.org/10.1023/A:1010933404324},
  \DOIprefix\doi{10.1023/A:1010933404324}.
\bibitem[{Bryson et~al.(2024)Bryson, Ravendran, Mercier, Frickey, Jayathunga,
  Pearse and Hartley}]{Bryson2024}
\bibinfo{author}{Bryson, M.}, \bibinfo{author}{Ravendran, A.},
  \bibinfo{author}{Mercier, C.}, \bibinfo{author}{Frickey, T.},
  \bibinfo{author}{Jayathunga, S.}, \bibinfo{author}{Pearse, G.},
  \bibinfo{author}{Hartley, R.J.L.}, \bibinfo{year}{2024}.
\newblock \bibinfo{title}{Domain adaptation of deep neural networks for tree
  part segmentation using synthetic forest trees}.
\newblock \bibinfo{journal}{ISPRS Open Journal of Photogrammetry and Remote
  Sensing} \bibinfo{volume}{14}, \bibinfo{pages}{100078}.
\newblock \URLprefix
  \url{https://www.sciencedirect.com/science/article/pii/S266739322400022X},
  \DOIprefix\doi{10.1016/j.ophoto.2024.100078}.
\bibitem[{Calders et~al.(2018)Calders, Origo, Burt, Disney, Nightingale,
  Raumonen, \AA{}kerblom, Malhi and Lewis}]{Calders2018}
\bibinfo{author}{Calders, K.}, \bibinfo{author}{Origo, N.},
  \bibinfo{author}{Burt, A.}, \bibinfo{author}{Disney, M.},
  \bibinfo{author}{Nightingale, J.}, \bibinfo{author}{Raumonen, P.},
  \bibinfo{author}{\AA{}kerblom, M.}, \bibinfo{author}{Malhi, Y.},
  \bibinfo{author}{Lewis, P.}, \bibinfo{year}{2018}.
\newblock \bibinfo{title}{Realistic {Forest} {Stand} {Reconstruction} from
  {Terrestrial} {LiDAR} for {Radiative} {Transfer} {Modelling}}.
\newblock \bibinfo{journal}{Remote Sensing} \bibinfo{volume}{10},
  \bibinfo{pages}{933}.
\newblock \URLprefix \url{https://www.mdpi.com/2072-4292/10/6/933},
  \DOIprefix\doi{10.3390/rs10060933}.
\bibitem[{Campbell(1986)}]{Campbell1986}
\bibinfo{author}{Campbell, G.S.}, \bibinfo{year}{1986}.
\newblock \bibinfo{title}{Extinction coefficients for radiation in plant
  canopies calculated using an ellipsoidal inclination angle distribution}.
\newblock \bibinfo{journal}{Agricultural and Forest Meteorology}
  \bibinfo{volume}{36}, \bibinfo{pages}{317--321}.
\newblock \URLprefix
  \url{https://www.sciencedirect.com/science/article/pii/0168192386900109},
  \DOIprefix\doi{10.1016/0168-1923(86)90010-9}.
\bibitem[{Carion et~al.(2020)Carion, Massa, Synnaeve, Usunier, Kirillov and
  Zagoruyko}]{Carion2020}
\bibinfo{author}{Carion, N.}, \bibinfo{author}{Massa, F.},
  \bibinfo{author}{Synnaeve, G.}, \bibinfo{author}{Usunier, N.},
  \bibinfo{author}{Kirillov, A.}, \bibinfo{author}{Zagoruyko, S.},
  \bibinfo{year}{2020}.
\newblock \bibinfo{title}{End-to-{End} {Object} {Detection} with
  {Transformers}}, in: \bibinfo{editor}{Vedaldi, A.}, \bibinfo{editor}{Bischof,
  H.}, \bibinfo{editor}{Brox, T.}, \bibinfo{editor}{Frahm, J.M.} (Eds.),
  \bibinfo{booktitle}{Computer {Vision} -- {ECCV} 2020},
  \bibinfo{publisher}{Springer International Publishing},
  \bibinfo{address}{Cham}. pp. \bibinfo{pages}{213--229}.
\newblock \DOIprefix\doi{10.1007/978-3-030-58452-8_13}.
\bibitem[{Chen(1996)}]{Chen1996}
\bibinfo{author}{Chen, J.M.}, \bibinfo{year}{1996}.
\newblock \bibinfo{title}{Optically-based methods for measuring seasonal
  variation of leaf area index in boreal conifer stands}.
\newblock \bibinfo{journal}{Agricultural and Forest Meteorology}
  \bibinfo{volume}{80}, \bibinfo{pages}{135--163}.
\newblock \URLprefix
  \url{https://www.sciencedirect.com/science/article/pii/0168192395022910},
  \DOIprefix\doi{10.1016/0168-1923(95)02291-0}.
\bibitem[{Chen and Black(1992)}]{Chen1992}
\bibinfo{author}{Chen, J.M.}, \bibinfo{author}{Black, T.A.},
  \bibinfo{year}{1992}.
\newblock \bibinfo{title}{Defining leaf area index for non-flat leaves}.
\newblock \bibinfo{journal}{Plant, Cell \& Environment} \bibinfo{volume}{15},
  \bibinfo{pages}{421--429}.
\newblock \URLprefix
  \url{https://onlinelibrary.wiley.com/doi/abs/10.1111/j.1365-3040.1992.tb00992.x},
  \DOIprefix\doi{10.1111/j.1365-3040.1992.tb00992.x}.
\bibitem[{Chen and Cihlar(1995)}]{Chen1995}
\bibinfo{author}{Chen, J.M.}, \bibinfo{author}{Cihlar, J.},
  \bibinfo{year}{1995}.
\newblock \bibinfo{title}{Plant canopy gap-size analysis theory for improving
  optical measurements of leaf-area index}.
\newblock \bibinfo{journal}{Applied Optics} \bibinfo{volume}{34},
  \bibinfo{pages}{6211--6222}.
\newblock \URLprefix
  \url{https://opg.optica.org/ao/abstract.cfm?uri=ao-34-27-6211},
  \DOIprefix\doi{10.1364/AO.34.006211}.
\bibitem[{Chen et~al.(1997)Chen, Rich, Gower, Norman and Plummer}]{Chen1997}
\bibinfo{author}{Chen, J.M.}, \bibinfo{author}{Rich, P.M.},
  \bibinfo{author}{Gower, S.T.}, \bibinfo{author}{Norman, J.M.},
  \bibinfo{author}{Plummer, S.}, \bibinfo{year}{1997}.
\newblock \bibinfo{title}{Leaf area index of boreal forests: {Theory},
  techniques, and measurements}.
\newblock \bibinfo{journal}{Journal of Geophysical Research: Atmospheres}
  \bibinfo{volume}{102}, \bibinfo{pages}{29429--29443}.
\newblock \URLprefix
  \url{https://onlinelibrary.wiley.com/doi/abs/10.1029/97JD01107},
  \DOIprefix\doi{10.1029/97JD01107}.
\bibitem[{Chianucci(2022)}]{Chianucci2022}
\bibinfo{author}{Chianucci, F.}, \bibinfo{year}{2022}.
\newblock \bibinfo{title}{{bRaw}: an {R} package for digital raw canopy
  imagery}.
\newblock \URLprefix
  \url{https://www.biorxiv.org/content/10.1101/2022.10.25.513518v1},
  \DOIprefix\doi{10.1101/2022.10.25.513518}.
\bibitem[{Chianucci and Cutini(2012)}]{Chianucci2012}
\bibinfo{author}{Chianucci, F.}, \bibinfo{author}{Cutini, A.},
  \bibinfo{year}{2012}.
\newblock \bibinfo{title}{Digital hemispherical photography for estimating
  forest canopy properties: current controversies and opportunities}.
\newblock \bibinfo{journal}{iForest - Biogeosciences and Forestry}
  \bibinfo{volume}{5}, \bibinfo{pages}{290}.
\newblock \URLprefix \url{https://iforest.sisef.org/contents/?id=ifor0775-005},
  \DOIprefix\doi{10.3832/ifor0775-005}.
\bibitem[{Deng et~al.(2026)Deng, Chen, Adamowski, Cheng, Zhang, Gao, Alizadeh
  and Wu}]{Deng2026}
\bibinfo{author}{Deng, Y.}, \bibinfo{author}{Chen, Y.},
  \bibinfo{author}{Adamowski, J.F.}, \bibinfo{author}{Cheng, Y.},
  \bibinfo{author}{Zhang, J.}, \bibinfo{author}{Gao, Z.},
  \bibinfo{author}{Alizadeh, M.R.}, \bibinfo{author}{Wu, J.},
  \bibinfo{year}{2026}.
\newblock \bibinfo{title}{Leaf area index estimation using {3D} modeling and
  end-to-end deep regression}.
\newblock \bibinfo{journal}{Smart Agricultural Technology}
  \bibinfo{volume}{14}, \bibinfo{pages}{102379}.
\newblock \URLprefix
  \url{https://www.sciencedirect.com/science/article/pii/S2772375526006040},
  \DOIprefix\doi{10.1016/j.atech.2026.102379}.
\bibitem[{Esmor\'is et~al.(2024)Esmor\'is, Weiser, Winiwarter, Cabaleiro and
  H\"ofle}]{Esmoris2024}
\bibinfo{author}{Esmor\'is, A.M.}, \bibinfo{author}{Weiser, H.},
  \bibinfo{author}{Winiwarter, L.}, \bibinfo{author}{Cabaleiro, J.C.},
  \bibinfo{author}{H\"ofle, B.}, \bibinfo{year}{2024}.
\newblock \bibinfo{title}{Deep learning with simulated laser scanning data for
  {3D} point cloud classification}.
\newblock \bibinfo{journal}{ISPRS Journal of Photogrammetry and Remote Sensing}
  \bibinfo{volume}{215}, \bibinfo{pages}{192--213}.
\newblock \URLprefix
  \url{https://www.sciencedirect.com/science/article/pii/S0924271624002569},
  \DOIprefix\doi{10.1016/j.isprsjprs.2024.06.018}.
\bibitem[{Fang(2021)}]{Fang2021}
\bibinfo{author}{Fang, H.}, \bibinfo{year}{2021}.
\newblock \bibinfo{title}{Canopy clumping index ({CI}): {A} review of methods,
  characteristics, and applications}.
\newblock \bibinfo{journal}{Agricultural and Forest Meteorology}
  \bibinfo{volume}{303}, \bibinfo{pages}{108374}.
\newblock \URLprefix
  \url{https://www.sciencedirect.com/science/article/pii/S0168192321000575},
  \DOIprefix\doi{10.1016/j.agrformet.2021.108374}.
\bibitem[{Garc\'ia-Guti\'errez et~al.(2015)Garc\'ia-Guti\'errez,
  Mart\'inez-\'Alvarez, Troncoso and Riquelme}]{Garcia-Gutierrez2015}
\bibinfo{author}{Garc\'ia-Guti\'errez, J.},
  \bibinfo{author}{Mart\'inez-\'Alvarez, F.}, \bibinfo{author}{Troncoso, A.},
  \bibinfo{author}{Riquelme, J.C.}, \bibinfo{year}{2015}.
\newblock \bibinfo{title}{A comparison of machine learning regression
  techniques for {LiDAR}-derived estimation of forest variables}.
\newblock \bibinfo{journal}{Neurocomputing} \bibinfo{volume}{167},
  \bibinfo{pages}{24--31}.
\newblock \URLprefix
  \url{https://www.sciencedirect.com/science/article/pii/S0925231215005524},
  \DOIprefix\doi{10.1016/j.neucom.2014.09.091}.
\bibitem[{Gassilloud et~al.(2026)Gassilloud, Koch and Goeritz}]{Gassilloud2026}
\bibinfo{author}{Gassilloud, M.}, \bibinfo{author}{Koch, B.},
  \bibinfo{author}{Goeritz, A.}, \bibinfo{year}{2026}.
\newblock \bibinfo{title}{Tracking {3D} forest density dynamics in a mixed
  temperate forest using occlusion-aware voxel transmittance and consistent
  multitemporal {UAV}-{LiDAR}}.
\newblock \URLprefix
  \url{https://www.biorxiv.org/content/10.64898/2026.09.16.751970v1},
  \DOIprefix\doi{10.64898/2026.09.16.751970}.
\bibitem[{Gower et~al.(1999)Gower, Kucharik and Norman}]{Gower1999}
\bibinfo{author}{Gower, S.T.}, \bibinfo{author}{Kucharik, C.J.},
  \bibinfo{author}{Norman, J.M.}, \bibinfo{year}{1999}.
\newblock \bibinfo{title}{Direct and {Indirect} {Estimation} of {Leaf} {Area}
  {Index}, \textit{f}{APAR}, and {Net} {Primary} {Production} of {Terrestrial}
  {Ecosystems}}.
\newblock \bibinfo{journal}{Remote Sensing of Environment}
  \bibinfo{volume}{70}, \bibinfo{pages}{29--51}.
\newblock \URLprefix
  \url{https://www.sciencedirect.com/science/article/pii/S0034425799000565},
  \DOIprefix\doi{10.1016/S0034-4257(99)00056-5}.
\bibitem[{Grau et~al.(2017)Grau, Durrieu, Fournier, Gastellu-Etchegorry and
  Yin}]{Grau2017}
\bibinfo{author}{Grau, E.}, \bibinfo{author}{Durrieu, S.},
  \bibinfo{author}{Fournier, R.}, \bibinfo{author}{Gastellu-Etchegorry, J.P.},
  \bibinfo{author}{Yin, T.}, \bibinfo{year}{2017}.
\newblock \bibinfo{title}{Estimation of {3D} vegetation density with
  {Terrestrial} {Laser} {Scanning} data using voxels. {A} sensitivity analysis
  of influencing parameters}.
\newblock \bibinfo{journal}{Remote Sensing of Environment}
  \bibinfo{volume}{191}, \bibinfo{pages}{373--388}.
\newblock \URLprefix
  \url{https://www.sciencedirect.com/science/article/pii/S0034425717300433},
  \DOIprefix\doi{10.1016/j.rse.2017.01.032}.
\bibitem[{Hanousek et~al.(2025)Hanousek, Novotn\'y, Navr\'atilov\'a, \v{S}vik,
  Krejza and Janoutov\'a}]{Hanousek2025}
\bibinfo{author}{Hanousek, T.}, \bibinfo{author}{Novotn\'y, J.},
  \bibinfo{author}{Navr\'atilov\'a, B.}, \bibinfo{author}{\v{S}vik, M.},
  \bibinfo{author}{Krejza, J.}, \bibinfo{author}{Janoutov\'a, R.},
  \bibinfo{year}{2025}.
\newblock \bibinfo{title}{Complete workflow for detailed {3D} forest
  reconstruction: from terrestrial laser scanning to complex {3D} radiative
  transfer modelling}.
\newblock \bibinfo{journal}{in silico Plants} \bibinfo{volume}{7},
  \bibinfo{pages}{diaf019}.
\newblock \URLprefix
  \url{https://academic.oup.com/insilicoplants/article/doi/10.1093/insilicoplants/diaf019/8266334},
  \DOIprefix\doi{10.1093/insilicoplants/diaf019}.
\bibitem[{Hosoi and Omasa(2006)}]{Hosoi2006}
\bibinfo{author}{Hosoi, F.}, \bibinfo{author}{Omasa, K.}, \bibinfo{year}{2006}.
\newblock \bibinfo{title}{Voxel-{Based} 3-{D} {Modeling} of {Individual}
  {Trees} for {Estimating} {Leaf} {Area} {Density} {Using} {High}-{Resolution}
  {Portable} {Scanning} {Lidar}}.
\newblock \bibinfo{journal}{IEEE Transactions on Geoscience and Remote Sensing}
  \bibinfo{volume}{44}, \bibinfo{pages}{3610--3618}.
\newblock \URLprefix \url{https://ieeexplore.ieee.org/document/4014317},
  \DOIprefix\doi{10.1109/TGRS.2006.881743}.
\bibitem[{Jacquemoud et~al.(2009)Jacquemoud, Verhoef, Baret, Bacour,
  Zarco-Tejada, Asner, Fran\c{c}ois and Ustin}]{Jacquemoud2009}
\bibinfo{author}{Jacquemoud, S.}, \bibinfo{author}{Verhoef, W.},
  \bibinfo{author}{Baret, F.}, \bibinfo{author}{Bacour, C.},
  \bibinfo{author}{Zarco-Tejada, P.J.}, \bibinfo{author}{Asner, G.P.},
  \bibinfo{author}{Fran\c{c}ois, C.}, \bibinfo{author}{Ustin, S.L.},
  \bibinfo{year}{2009}.
\newblock \bibinfo{title}{{PROSPECT} ~ + ~ {SAIL} models: {A} review of use for
  vegetation characterization}.
\newblock \bibinfo{journal}{Remote Sensing of Environment}
  \bibinfo{volume}{113}, \bibinfo{pages}{S56--S66}.
\newblock \URLprefix
  \url{https://www.sciencedirect.com/science/article/pii/S0034425709000765},
  \DOIprefix\doi{10.1016/j.rse.2008.01.026}.
\bibitem[{Janoutov\'a et~al.(2021)Janoutov\'a, Homolov\'a, Novotn\'y,
  Navr\'atilov\'a, Pikl and Malenovsk\'y}]{Janoutova2021}
\bibinfo{author}{Janoutov\'a, R.}, \bibinfo{author}{Homolov\'a, L.},
  \bibinfo{author}{Novotn\'y, J.}, \bibinfo{author}{Navr\'atilov\'a, B.},
  \bibinfo{author}{Pikl, M.}, \bibinfo{author}{Malenovsk\'y, Z.},
  \bibinfo{year}{2021}.
\newblock \bibinfo{title}{Detailed reconstruction of trees from terrestrial
  laser scans for remote sensing and radiative transfer modelling
  applications}.
\newblock \bibinfo{journal}{in silico Plants} \bibinfo{volume}{3},
  \bibinfo{pages}{diab026}.
\newblock \URLprefix
  \url{https://academic.oup.com/insilicoplants/article/doi/10.1093/insilicoplants/diab026/6358408},
  \DOIprefix\doi{10.1093/insilicoplants/diab026}.
\bibitem[{Jonckheere et~al.(2004)Jonckheere, Fleck, Nackaerts, Muys, Coppin,
  Weiss and Baret}]{Jonckheere2004}
\bibinfo{author}{Jonckheere, I.}, \bibinfo{author}{Fleck, S.},
  \bibinfo{author}{Nackaerts, K.}, \bibinfo{author}{Muys, B.},
  \bibinfo{author}{Coppin, P.}, \bibinfo{author}{Weiss, M.},
  \bibinfo{author}{Baret, F.}, \bibinfo{year}{2004}.
\newblock \bibinfo{title}{Review of methods for in situ leaf area index
  determination: {Part} {I}. {Theories}, sensors and hemispherical
  photography}.
\newblock \bibinfo{journal}{Agricultural and Forest Meteorology}
  \bibinfo{volume}{121}, \bibinfo{pages}{19--35}.
\newblock \URLprefix
  \url{https://www.sciencedirect.com/science/article/pii/S0168192303001643},
  \DOIprefix\doi{10.1016/j.agrformet.2003.08.027}.
\bibitem[{Kattenborn et~al.(2019)Kattenborn, Fassnacht and
  Schmidtlein}]{Kattenborn2019a}
\bibinfo{author}{Kattenborn, T.}, \bibinfo{author}{Fassnacht, F.E.},
  \bibinfo{author}{Schmidtlein, S.}, \bibinfo{year}{2019}.
\newblock \bibinfo{title}{Differentiating plant functional types using
  reflectance: which traits make the difference?}
\newblock \bibinfo{journal}{Remote Sensing in Ecology and Conservation}
  \bibinfo{volume}{5}, \bibinfo{pages}{5--19}.
\newblock \URLprefix
  \url{https://onlinelibrary.wiley.com/doi/abs/10.1002/rse2.86},
  \DOIprefix\doi{10.1002/rse2.86}.
\bibitem[{Kattenborn et~al.(2021)Kattenborn, Leitloff, Schiefer and
  Hinz}]{Kattenborn2021}
\bibinfo{author}{Kattenborn, T.}, \bibinfo{author}{Leitloff, J.},
  \bibinfo{author}{Schiefer, F.}, \bibinfo{author}{Hinz, S.},
  \bibinfo{year}{2021}.
\newblock \bibinfo{title}{Review on {Convolutional} {Neural} {Networks} ({CNN})
  in vegetation remote sensing}.
\newblock \bibinfo{journal}{ISPRS Journal of Photogrammetry and Remote Sensing}
  \bibinfo{volume}{173}, \bibinfo{pages}{24--49}.
\newblock \URLprefix
  \url{https://www.sciencedirect.com/science/article/pii/S0924271620303488},
  \DOIprefix\doi{10.1016/j.isprsjprs.2020.12.010}.
\bibitem[{Kattenborn and Schmidtlein(2019)}]{Kattenborn2019}
\bibinfo{author}{Kattenborn, T.}, \bibinfo{author}{Schmidtlein, S.},
  \bibinfo{year}{2019}.
\newblock \bibinfo{title}{Radiative transfer modelling reveals why canopy
  reflectance follows function}.
\newblock \bibinfo{journal}{Scientific Reports} \bibinfo{volume}{9},
  \bibinfo{pages}{6541}.
\newblock \URLprefix \url{https://www.nature.com/articles/s41598-019-43011-1},
  \DOIprefix\doi{10.1038/s41598-019-43011-1}.
\bibitem[{Kattenborn et~al.(2024)Kattenborn, Wieneke, Loaiza, Mahecha, Richter,
  Guimaraes, Wirth, Ferlian, Feilhauer, Sachsenmaier, Eisenhauer and
  Dechant}]{Kattenborn2024}
\bibinfo{author}{Kattenborn, T.}, \bibinfo{author}{Wieneke, S.},
  \bibinfo{author}{Loaiza, D.}, \bibinfo{author}{Mahecha, M.},
  \bibinfo{author}{Richter, R.}, \bibinfo{author}{Guimaraes, C.},
  \bibinfo{author}{Wirth, C.}, \bibinfo{author}{Ferlian, O.},
  \bibinfo{author}{Feilhauer, H.}, \bibinfo{author}{Sachsenmaier, L.},
  \bibinfo{author}{Eisenhauer, N.}, \bibinfo{author}{Dechant, B.},
  \bibinfo{year}{2024}.
\newblock \bibinfo{title}{Temporal dynamics in vertical leaf angles can
  confound vegetation indices widely used in {Earth} observations}.
\newblock \bibinfo{journal}{Communications Earth \& Environment}
  \bibinfo{volume}{5}, \bibinfo{pages}{550}.
\newblock \DOIprefix\doi{10.1038/s43247-024-01712-0}.
\bibitem[{Keenan et~al.(2014)Keenan, Darby, Felts, Sonnentag, Friedl, Hufkens,
  O'Keefe, Klosterman, Munger, Toomey and Richardson}]{Keenan2014}
\bibinfo{author}{Keenan, T.F.}, \bibinfo{author}{Darby, B.},
  \bibinfo{author}{Felts, E.}, \bibinfo{author}{Sonnentag, O.},
  \bibinfo{author}{Friedl, M.A.}, \bibinfo{author}{Hufkens, K.},
  \bibinfo{author}{O'Keefe, J.}, \bibinfo{author}{Klosterman, S.},
  \bibinfo{author}{Munger, J.W.}, \bibinfo{author}{Toomey, M.},
  \bibinfo{author}{Richardson, A.D.}, \bibinfo{year}{2014}.
\newblock \bibinfo{title}{Tracking forest phenology and seasonal physiology
  using digital repeat photography: a critical assessment}.
\newblock \bibinfo{journal}{Ecological Applications} \bibinfo{volume}{24},
  \bibinfo{pages}{1478--1489}.
\newblock \URLprefix
  \url{https://onlinelibrary.wiley.com/doi/abs/10.1890/13-0652.1},
  \DOIprefix\doi{10.1890/13-0652.1}.
\bibitem[{van Keulen(2025)}]{vanKeulenWybren2025}
\bibinfo{author}{van Keulen, W.}, \bibinfo{year}{2025}.
\newblock \bibinfo{title}{The {Grove}}.
\newblock \URLprefix \url{https://www.thegrove3d.com/releases/22/}.
\bibitem[{Kremer et~al.(2026)Kremer, Pisek, Richter, Frey, Lusk, Werner, Wirth
  and Kattenborn}]{Kremer2026}
\bibinfo{author}{Kremer, L.}, \bibinfo{author}{Pisek, J.},
  \bibinfo{author}{Richter, R.}, \bibinfo{author}{Frey, J.},
  \bibinfo{author}{Lusk, D.}, \bibinfo{author}{Werner, C.},
  \bibinfo{author}{Wirth, C.}, \bibinfo{author}{Kattenborn, T.},
  \bibinfo{year}{2026}.
\newblock \bibinfo{title}{{AngleCam} {V2}: {Predicting} leaf inclination angles
  across taxa from daytime and nighttime photos}.
\newblock \bibinfo{journal}{Biogeosciences} \bibinfo{volume}{23},
  \bibinfo{pages}{5607--5624}.
\newblock \URLprefix \url{https://bg.copernicus.org/articles/23/5607/2026/},
  \DOIprefix\doi{10.5194/bg-23-5607-2026}.
\bibitem[{Kunneke et~al.(2014)Kunneke, Van~Aardt, Roberts and
  Seifert}]{Kunneke2014}
\bibinfo{author}{Kunneke, A.}, \bibinfo{author}{Van~Aardt, J.},
  \bibinfo{author}{Roberts, W.}, \bibinfo{author}{Seifert, T.},
  \bibinfo{year}{2014}.
\newblock \bibinfo{title}{Localisation of {Biomass} {Potentials}}, in:
  \bibinfo{editor}{Seifert, T.} (Ed.), \bibinfo{booktitle}{Bioenergy from
  {Wood}}. \bibinfo{publisher}{Springer Netherlands},
  \bibinfo{address}{Dordrecht}. volume~\bibinfo{volume}{26} of
  \textit{\bibinfo{series}{Managing {Forest} {Ecosystems}}}, pp.
  \bibinfo{pages}{11--41}.
\newblock \URLprefix
  \url{https://link.springer.com/10.1007/978-94-007-7448-3_2},
  \DOIprefix\doi{10.1007/978-94-007-7448-3_2}.
\bibitem[{Latifi et~al.(2010)Latifi, Nothdurft and Koch}]{Latifi2010}
\bibinfo{author}{Latifi, H.}, \bibinfo{author}{Nothdurft, A.},
  \bibinfo{author}{Koch, B.}, \bibinfo{year}{2010}.
\newblock \bibinfo{title}{Non-parametric prediction and mapping of standing
  timber volume and biomass in a temperate forest: application of multiple
  optical/{LiDAR}-derived predictors}.
\newblock \bibinfo{journal}{Forestry: An International Journal of Forest
  Research} \bibinfo{volume}{83}, \bibinfo{pages}{395--407}.
\newblock \URLprefix \url{https://doi.org/10.1093/forestry/cpq022},
  \DOIprefix\doi{10.1093/forestry/cpq022}.
\bibitem[{Law et~al.(2001)Law, Cescatti and Baldocchi}]{Law2001}
\bibinfo{author}{Law, B.E.}, \bibinfo{author}{Cescatti, A.},
  \bibinfo{author}{Baldocchi, D.D.}, \bibinfo{year}{2001}.
\newblock \bibinfo{title}{Leaf area distribution and radiative transfer in
  open-canopy forests: implications for mass and energy exchange}.
\newblock \bibinfo{journal}{Tree Physiology} \bibinfo{volume}{21},
  \bibinfo{pages}{777--787}.
\newblock \URLprefix \url{https://doi.org/10.1093/treephys/21.12-13.777},
  \DOIprefix\doi{10.1093/treephys/21.12-13.777}.
\bibitem[{Leblanc et~al.(2005)Leblanc, Chen, Fernandes, Deering and
  Conley}]{Leblanc2005}
\bibinfo{author}{Leblanc, S.G.}, \bibinfo{author}{Chen, J.M.},
  \bibinfo{author}{Fernandes, R.}, \bibinfo{author}{Deering, D.W.},
  \bibinfo{author}{Conley, A.}, \bibinfo{year}{2005}.
\newblock \bibinfo{title}{Methodology comparison for canopy structure
  parameters extraction from digital hemispherical photography in boreal
  forests}.
\newblock \bibinfo{journal}{Agricultural and Forest Meteorology}
  \bibinfo{volume}{129}, \bibinfo{pages}{187--207}.
\newblock \URLprefix
  \url{https://www.sciencedirect.com/science/article/pii/S0168192305000298},
  \DOIprefix\doi{10.1016/j.agrformet.2004.09.006}.
\bibitem[{Lefsky et~al.(2002)Lefsky, Cohen, Parker and Harding}]{Lefsky2002}
\bibinfo{author}{Lefsky, M.A.}, \bibinfo{author}{Cohen, W.B.},
  \bibinfo{author}{Parker, G.G.}, \bibinfo{author}{Harding, D.J.},
  \bibinfo{year}{2002}.
\newblock \bibinfo{title}{Lidar {Remote} {Sensing} for {Ecosystem} {Studies}:
  {Lidar}, an emerging remote sensing technology that directly measures the
  three-dimensional distribution of plant canopies, can accurately estimate
  vegetation structural attributes and should be of particular interest to
  forest, landscape, and global ecologists}.
\newblock \bibinfo{journal}{BioScience} \bibinfo{volume}{52},
  \bibinfo{pages}{19--30}.
\newblock \URLprefix
  \url{https://doi.org/10.1641/0006-3568(2002)052[0019:LRSFES]2.0.CO;2},
  \DOIprefix\doi{10.1641/0006-3568(2002)052[0019:LRSFES]2.0.CO;2}.
\bibitem[{Li et~al.(2026)Li, Chen, Cui, Zhang, Chen, Zhu, Wu, Zhang and
  Yang}]{Li2026}
\bibinfo{author}{Li, Q.}, \bibinfo{author}{Chen, S.}, \bibinfo{author}{Cui,
  L.}, \bibinfo{author}{Zhang, Y.}, \bibinfo{author}{Chen, H.},
  \bibinfo{author}{Zhu, J.}, \bibinfo{author}{Wu, M.}, \bibinfo{author}{Zhang,
  A.}, \bibinfo{author}{Yang, J.}, \bibinfo{year}{2026}.
\newblock \bibinfo{title}{Maize {LAI} {Retrieval} {Using} {PointNet}++ and
  {Transfer} {Learning} with {Integrated} {3D} {Radiative} {Transfer}
  {Modeling} and {LiDAR} {Point} {Clouds}}.
\newblock \bibinfo{journal}{Remote Sensing} \bibinfo{volume}{18},
  \bibinfo{pages}{1660}.
\newblock \URLprefix \url{https://www.mdpi.com/2072-4292/18/10/1660},
  \DOIprefix\doi{10.3390/rs18101660}.
\bibitem[{Li et~al.(2017)Li, Dai, Wang, Wang, He and Lin}]{Li2017}
\bibinfo{author}{Li, S.}, \bibinfo{author}{Dai, L.}, \bibinfo{author}{Wang,
  H.}, \bibinfo{author}{Wang, Y.}, \bibinfo{author}{He, Z.},
  \bibinfo{author}{Lin, S.}, \bibinfo{year}{2017}.
\newblock \bibinfo{title}{Estimating {Leaf} {Area} {Density} of {Individual}
  {Trees} {Using} the {Point} {Cloud} {Segmentation} of {Terrestrial} {LiDAR}
  {Data} and a {Voxel}-{Based} {Model}}.
\newblock \bibinfo{journal}{Remote Sensing} \bibinfo{volume}{9},
  \bibinfo{pages}{1202}.
\newblock \URLprefix \url{https://www.mdpi.com/2072-4292/9/11/1202},
  \DOIprefix\doi{10.3390/rs9111202}.
\bibitem[{Lotz et~al.(2026)Lotz, Kattenborn, Frey, Soltani, G\"oritz, Jaksztat
  and Katal}]{Lotz2026}
\bibinfo{author}{Lotz, S.}, \bibinfo{author}{Kattenborn, T.},
  \bibinfo{author}{Frey, J.}, \bibinfo{author}{Soltani, S.},
  \bibinfo{author}{G\"oritz, A.}, \bibinfo{author}{Jaksztat, T.},
  \bibinfo{author}{Katal, N.}, \bibinfo{year}{2026}.
\newblock \bibinfo{title}{Litter vs. {Lens}: {Evaluating} {LAI} from {Litter}
  {Traps} and {Hemispherical} {Photos} {Across} {View} {Zenith} {Angles} and
  {Leaf} {Fall} {Phases}}.
\newblock \bibinfo{journal}{Biogeosciences} \bibinfo{volume}{23},
  \bibinfo{pages}{1949--1963}.
\newblock \URLprefix \url{https://bg.copernicus.org/articles/23/1949/2026/},
  \DOIprefix\doi{10.5194/bg-23-1949-2026}.
\bibitem[{Ma et~al.(2017)Ma, Zheng, Eitel, Magney and Moskal}]{Ma2017}
\bibinfo{author}{Ma, L.}, \bibinfo{author}{Zheng, G.}, \bibinfo{author}{Eitel,
  J.U.H.}, \bibinfo{author}{Magney, T.S.}, \bibinfo{author}{Moskal, L.M.},
  \bibinfo{year}{2017}.
\newblock \bibinfo{title}{Retrieving forest canopy extinction coefficient from
  terrestrial and airborne lidar}.
\newblock \bibinfo{journal}{Agricultural and Forest Meteorology}
  \bibinfo{volume}{236}, \bibinfo{pages}{1--21}.
\newblock \URLprefix
  \url{https://www.sciencedirect.com/science/article/pii/S0168192317300047},
  \DOIprefix\doi{10.1016/j.agrformet.2017.01.004}.
\bibitem[{MacArthur and Horn(1969)}]{MacArthur1969}
\bibinfo{author}{MacArthur, R.H.}, \bibinfo{author}{Horn, H.S.},
  \bibinfo{year}{1969}.
\newblock \bibinfo{title}{Foliage {Profile} by {Vertical} {Measurements}}.
\newblock \bibinfo{journal}{Ecology} \bibinfo{volume}{50},
  \bibinfo{pages}{802--804}.
\newblock \URLprefix
  \url{https://onlinelibrary.wiley.com/doi/abs/10.2307/1933693},
  \DOIprefix\doi{10.2307/1933693}.
\bibitem[{Makowski et~al.(2019)Makowski, H\"adrich, Scheffczyk, Michels, Pirk
  and Pa\l{}ubicki}]{Makowski2019}
\bibinfo{author}{Makowski, M.}, \bibinfo{author}{H\"adrich, T.},
  \bibinfo{author}{Scheffczyk, J.}, \bibinfo{author}{Michels, D.L.},
  \bibinfo{author}{Pirk, S.}, \bibinfo{author}{Pa\l{}ubicki, W.},
  \bibinfo{year}{2019}.
\newblock \bibinfo{title}{Synthetic silviculture: multi-scale modeling of plant
  ecosystems}.
\newblock \bibinfo{journal}{ACM Transactions on Graphics (TOG)}
  \bibinfo{volume}{38}, \bibinfo{pages}{131:1--131:14}.
\newblock \URLprefix \url{https://dl.acm.org/doi/10.1145/3306346.3323039},
  \DOIprefix\doi{10.1145/3306346.3323039}.
\bibitem[{Mensah et~al.(2016)Mensah, Gl\`el\`e~Kaka\"i and
  Seifert}]{Mensah2016}
\bibinfo{author}{Mensah, S.}, \bibinfo{author}{Gl\`el\`e~Kaka\"i, R.},
  \bibinfo{author}{Seifert, T.}, \bibinfo{year}{2016}.
\newblock \bibinfo{title}{Patterns of biomass allocation between foliage and
  woody structure: the effects of tree size and specific functional traits}.
\newblock \bibinfo{journal}{Annals of Forest Research} \bibinfo{volume}{59},
  \bibinfo{pages}{49--60}.
\newblock \URLprefix
  \url{https://www.afrjournal.org/index.php/afr/article/view/458},
  \DOIprefix\doi{10.15287/afr.2016.458}.
\bibitem[{M\"onkk\"onen et~al.(2025)M\"onkk\"onen, Van Den~Broeck,
  Ali-L\"oytty, Calders and Raumonen}]{Monkkonen2025}
\bibinfo{author}{M\"onkk\"onen, P.}, \bibinfo{author}{Van Den~Broeck, W.},
  \bibinfo{author}{Ali-L\"oytty, S.}, \bibinfo{author}{Calders, K.},
  \bibinfo{author}{Raumonen, P.}, \bibinfo{year}{2025}.
\newblock \bibinfo{title}{{LeafGen}: {Leaf} generation in {3D} tree models}.
\newblock \bibinfo{journal}{Methods in Ecology and Evolution}
  \bibinfo{volume}{16}, \bibinfo{pages}{1733--1748}.
\newblock \URLprefix
  \url{https://besjournals.onlinelibrary.wiley.com/doi/10.1111/2041-210X.70080},
  \DOIprefix\doi{10.1111/2041-210X.70080}.
\bibitem[{Morhart et~al.(2024)Morhart, Schindler, Frey, Sheppard, Calders,
  Disney, Morsdorf, Raumonen and Seifert}]{Morhart2024}
\bibinfo{author}{Morhart, C.}, \bibinfo{author}{Schindler, Z.},
  \bibinfo{author}{Frey, J.}, \bibinfo{author}{Sheppard, J.P.},
  \bibinfo{author}{Calders, K.}, \bibinfo{author}{Disney, M.},
  \bibinfo{author}{Morsdorf, F.}, \bibinfo{author}{Raumonen, P.},
  \bibinfo{author}{Seifert, T.}, \bibinfo{year}{2024}.
\newblock \bibinfo{title}{Limitations of estimating branch volume from
  terrestrial laser scanning}.
\newblock \bibinfo{journal}{European Journal of Forest Research}
  \bibinfo{volume}{143}, \bibinfo{pages}{687--702}.
\newblock \URLprefix
  \url{https://link.springer.com/10.1007/s10342-023-01651-z},
  \DOIprefix\doi{10.1007/s10342-023-01651-z}.
\bibitem[{Morsdorf et~al.(2006)Morsdorf, K\"otz, Meier, Itten and
  Allg\"ower}]{Morsdorf2006}
\bibinfo{author}{Morsdorf, F.}, \bibinfo{author}{K\"otz, B.},
  \bibinfo{author}{Meier, E.}, \bibinfo{author}{Itten, K.I.},
  \bibinfo{author}{Allg\"ower, B.}, \bibinfo{year}{2006}.
\newblock \bibinfo{title}{Estimation of {LAI} and fractional cover from small
  footprint airborne laser scanning data based on gap fraction}.
\newblock \bibinfo{journal}{Remote Sensing of Environment}
  \bibinfo{volume}{104}, \bibinfo{pages}{50--61}.
\newblock \URLprefix
  \url{https://www.sciencedirect.com/science/article/pii/S0034425706001751},
  \DOIprefix\doi{10.1016/j.rse.2006.04.019}.
\bibitem[{N\ae{}sset(2002)}]{Naesset2002}
\bibinfo{author}{N\ae{}sset, E.}, \bibinfo{year}{2002}.
\newblock \bibinfo{title}{Predicting forest stand characteristics with airborne
  scanning laser using a practical two-stage procedure and field data}.
\newblock \bibinfo{journal}{Remote Sensing of Environment}
  \bibinfo{volume}{80}, \bibinfo{pages}{88--99}.
\newblock \URLprefix
  \url{https://www.sciencedirect.com/science/article/pii/S0034425701002905},
  \DOIprefix\doi{10.1016/S0034-4257(01)00290-5}.
\bibitem[{Nash and Sutcliffe(1970)}]{Nash1970}
\bibinfo{author}{Nash, J.E.}, \bibinfo{author}{Sutcliffe, J.V.},
  \bibinfo{year}{1970}.
\newblock \bibinfo{title}{River flow forecasting through conceptual models part
  {I} --- {A} discussion of principles}.
\newblock \bibinfo{journal}{Journal of Hydrology} \bibinfo{volume}{10},
  \bibinfo{pages}{282--290}.
\newblock \URLprefix
  \url{https://www.sciencedirect.com/science/article/pii/0022169470902556},
  \DOIprefix\doi{10.1016/0022-1694(70)90255-6}.
\bibitem[{Naudts et~al.(2015)Naudts, Ryder, McGrath, Otto, Chen, Valade,
  Bellasen, Berhongaray, B\"onisch, Campioli, Ghattas, De~Groote, Haverd,
  Kattge, MacBean, Maignan, Meril\"a, Penuelas, Peylin, Pinty, Pretzsch,
  Schulze, Solyga, Vuichard, Yan and Luyssaert}]{Naudts2015}
\bibinfo{author}{Naudts, K.}, \bibinfo{author}{Ryder, J.},
  \bibinfo{author}{McGrath, M.J.}, \bibinfo{author}{Otto, J.},
  \bibinfo{author}{Chen, Y.}, \bibinfo{author}{Valade, A.},
  \bibinfo{author}{Bellasen, V.}, \bibinfo{author}{Berhongaray, G.},
  \bibinfo{author}{B\"onisch, G.}, \bibinfo{author}{Campioli, M.},
  \bibinfo{author}{Ghattas, J.}, \bibinfo{author}{De~Groote, T.},
  \bibinfo{author}{Haverd, V.}, \bibinfo{author}{Kattge, J.},
  \bibinfo{author}{MacBean, N.}, \bibinfo{author}{Maignan, F.},
  \bibinfo{author}{Meril\"a, P.}, \bibinfo{author}{Penuelas, J.},
  \bibinfo{author}{Peylin, P.}, \bibinfo{author}{Pinty, B.},
  \bibinfo{author}{Pretzsch, H.}, \bibinfo{author}{Schulze, E.D.},
  \bibinfo{author}{Solyga, D.}, \bibinfo{author}{Vuichard, N.},
  \bibinfo{author}{Yan, Y.}, \bibinfo{author}{Luyssaert, S.},
  \bibinfo{year}{2015}.
\newblock \bibinfo{title}{A vertically discretised canopy description for
  {ORCHIDEE} ({SVN} r2290) and the modifications to the energy, water and
  carbon fluxes}.
\newblock \bibinfo{journal}{Geoscientific Model Development}
  \bibinfo{volume}{8}, \bibinfo{pages}{2035--2065}.
\newblock \URLprefix \url{https://gmd.copernicus.org/articles/8/2035/2015/},
  \DOIprefix\doi{10.5194/gmd-8-2035-2015}.
\bibitem[{Nguyen et~al.(2022)Nguyen, Fournier, C\^ot\'e and
  Pimont}]{Nguyen2022}
\bibinfo{author}{Nguyen, V.T.}, \bibinfo{author}{Fournier, R.A.},
  \bibinfo{author}{C\^ot\'e, J.F.}, \bibinfo{author}{Pimont, F.},
  \bibinfo{year}{2022}.
\newblock \bibinfo{title}{Estimation of vertical plant area density from single
  return terrestrial laser scanning point clouds acquired in forest
  environments}.
\newblock \bibinfo{journal}{Remote Sensing of Environment}
  \bibinfo{volume}{279}, \bibinfo{pages}{113115}.
\newblock \URLprefix
  \url{https://www.sciencedirect.com/science/article/pii/S0034425722002292},
  \DOIprefix\doi{10.1016/j.rse.2022.113115}.
\bibitem[{Nilson(1971)}]{Nilson1971}
\bibinfo{author}{Nilson, T.}, \bibinfo{year}{1971}.
\newblock \bibinfo{title}{A theoretical analysis of the frequency of gaps in
  plant stands}.
\newblock \bibinfo{journal}{Agricultural Meteorology} \bibinfo{volume}{8},
  \bibinfo{pages}{25--38}.
\newblock \URLprefix
  \url{https://www.sciencedirect.com/science/article/pii/0002157171900926},
  \DOIprefix\doi{10.1016/0002-1571(71)90092-6}.
\bibitem[{Oehmcke et~al.(2024)Oehmcke, Li, Trepekli, Revenga, Nord-Larsen,
  Gieseke and Igel}]{Oehmcke2024}
\bibinfo{author}{Oehmcke, S.}, \bibinfo{author}{Li, L.},
  \bibinfo{author}{Trepekli, K.}, \bibinfo{author}{Revenga, J.C.},
  \bibinfo{author}{Nord-Larsen, T.}, \bibinfo{author}{Gieseke, F.},
  \bibinfo{author}{Igel, C.}, \bibinfo{year}{2024}.
\newblock \bibinfo{title}{Deep point cloud regression for above-ground forest
  biomass estimation from airborne {LiDAR}}.
\newblock \bibinfo{journal}{Remote Sensing of Environment}
  \bibinfo{volume}{302}, \bibinfo{pages}{113968}.
\newblock \URLprefix
  \url{https://www.sciencedirect.com/science/article/pii/S0034425723005205},
  \DOIprefix\doi{10.1016/j.rse.2023.113968}.
\bibitem[{Oshio et~al.(2015)Oshio, Asawa, Hoyano and Miyasaka}]{Oshio2015}
\bibinfo{author}{Oshio, H.}, \bibinfo{author}{Asawa, T.},
  \bibinfo{author}{Hoyano, A.}, \bibinfo{author}{Miyasaka, S.},
  \bibinfo{year}{2015}.
\newblock \bibinfo{title}{Estimation of the leaf area density distribution of
  individual trees using high-resolution and multi-return airborne {LiDAR}
  data}.
\newblock \bibinfo{journal}{Remote Sensing of Environment}
  \bibinfo{volume}{166}, \bibinfo{pages}{116--125}.
\newblock \URLprefix
  \url{https://www.sciencedirect.com/science/article/pii/S0034425715300018},
  \DOIprefix\doi{10.1016/j.rse.2015.05.001}.
\bibitem[{Palubicki et~al.(2009)Palubicki, Horel, Longay, Runions, Lane,
  M\v{e}ch and Prusinkiewicz}]{Palubicki2009}
\bibinfo{author}{Palubicki, W.}, \bibinfo{author}{Horel, K.},
  \bibinfo{author}{Longay, S.}, \bibinfo{author}{Runions, A.},
  \bibinfo{author}{Lane, B.}, \bibinfo{author}{M\v{e}ch, R.},
  \bibinfo{author}{Prusinkiewicz, P.}, \bibinfo{year}{2009}.
\newblock \bibinfo{title}{Self-organizing tree models for image synthesis}.
\newblock \bibinfo{journal}{ACM Transactions on Graphics (TOG)}
  \bibinfo{volume}{28}, \bibinfo{pages}{58:1--58:10}.
\newblock \URLprefix \url{https://dl.acm.org/doi/10.1145/1531326.1531364},
  \DOIprefix\doi{10.1145/1531326.1531364}.
\bibitem[{Pourdelan et~al.(2026)Pourdelan, Xiang, Stewart, Nicholson, Tomko and
  Khoshelham}]{Pourdelan2026}
\bibinfo{author}{Pourdelan, H.}, \bibinfo{author}{Xiang, Z.},
  \bibinfo{author}{Stewart, H.}, \bibinfo{author}{Nicholson, C.},
  \bibinfo{author}{Tomko, M.}, \bibinfo{author}{Khoshelham, K.},
  \bibinfo{year}{2026}.
\newblock \bibinfo{title}{Direct estimation of tree volume and aboveground
  biomass using deep regression with synthetic lidar data}.
\newblock \bibinfo{journal}{Science of Remote Sensing} \bibinfo{volume}{14},
  \bibinfo{pages}{100499}.
\newblock \URLprefix
  \url{https://www.sciencedirect.com/science/article/pii/S2666017226001379},
  \DOIprefix\doi{10.1016/j.srs.2026.100499}.
\bibitem[{Prusinkiewicz and Lindenmayer(1990)}]{Prusinkiewicz1990}
\bibinfo{author}{Prusinkiewicz, P.}, \bibinfo{author}{Lindenmayer, A.},
  \bibinfo{year}{1990}.
\newblock \bibinfo{title}{The {Algorithmic} {Beauty} of {Plants}}.
\newblock The {Virtual} {Laboratory}, \bibinfo{publisher}{Springer},
  \bibinfo{address}{New York, NY}.
\newblock \URLprefix \url{http://link.springer.com/10.1007/978-1-4613-8476-2},
  \DOIprefix\doi{10.1007/978-1-4613-8476-2}.
\bibitem[{Qi et~al.(2017a)Qi, Su, Mo and Guibas}]{Qi2017a}
\bibinfo{author}{Qi, C.R.}, \bibinfo{author}{Su, H.}, \bibinfo{author}{Mo, K.},
  \bibinfo{author}{Guibas, L.J.}, \bibinfo{year}{2017}a.
\newblock \bibinfo{title}{{PointNet}: {Deep} {Learning} on {Point} {Sets} for
  {3D} {Classification} and {Segmentation}}.
\newblock \URLprefix \url{http://arxiv.org/abs/1612.00593},
  \DOIprefix\doi{10.48550/arXiv.1612.00593}. \bibinfo{note}{arXiv:1612.00593
  [cs.CV]}.
\bibitem[{Qi et~al.(2017b)Qi, Yi, Su and Guibas}]{Qi2017}
\bibinfo{author}{Qi, C.R.}, \bibinfo{author}{Yi, L.}, \bibinfo{author}{Su, H.},
  \bibinfo{author}{Guibas, L.J.}, \bibinfo{year}{2017}b.
\newblock \bibinfo{title}{{PointNet}++: {Deep} {Hierarchical} {Feature}
  {Learning} on {Point} {Sets} in a {Metric} {Space}}.
\newblock \URLprefix \url{http://arxiv.org/abs/1706.02413},
  \DOIprefix\doi{10.48550/arXiv.1706.02413}. \bibinfo{note}{arXiv:1706.02413
  [cs.CV]}.
\bibitem[{Richardson et~al.(2009)Richardson, Moskal and Kim}]{Richardson2009}
\bibinfo{author}{Richardson, J.J.}, \bibinfo{author}{Moskal, L.M.},
  \bibinfo{author}{Kim, S.H.}, \bibinfo{year}{2009}.
\newblock \bibinfo{title}{Modeling approaches to estimate effective leaf area
  index from aerial discrete-return {LIDAR}}.
\newblock \bibinfo{journal}{Agricultural and Forest Meteorology}
  \bibinfo{volume}{149}, \bibinfo{pages}{1152--1160}.
\newblock \URLprefix
  \url{https://www.sciencedirect.com/science/article/pii/S0168192309000409},
  \DOIprefix\doi{10.1016/j.agrformet.2009.02.007}.
\bibitem[{Roberts et~al.(2020)Roberts, Bunting, Hardy and
  McInerney}]{Roberts2020}
\bibinfo{author}{Roberts, O.}, \bibinfo{author}{Bunting, P.},
  \bibinfo{author}{Hardy, A.}, \bibinfo{author}{McInerney, D.},
  \bibinfo{year}{2020}.
\newblock \bibinfo{title}{Sensitivity {Analysis} of the {DART} {Model} for
  {Forest} {Mensuration} with {Airborne} {Laser} {Scanning}}.
\newblock \bibinfo{journal}{Remote Sensing} \bibinfo{volume}{12},
  \bibinfo{pages}{247}.
\newblock \URLprefix \url{https://www.mdpi.com/2072-4292/12/2/247},
  \DOIprefix\doi{10.3390/rs12020247}.
\bibitem[{Runions et~al.(2007)Runions, Lane and Prusinkiewicz}]{Runions2007}
\bibinfo{author}{Runions, A.}, \bibinfo{author}{Lane, B.},
  \bibinfo{author}{Prusinkiewicz, P.}, \bibinfo{year}{2007}.
\newblock \bibinfo{title}{Modeling {Trees} with a {Space} {Colonization}
  {Algorithm}}, in: \bibinfo{booktitle}{Natural {Phenomena}}, pp.
  \bibinfo{pages}{63--70}.
\newblock \DOIprefix\doi{10.2312/NPH/NPH07/063-070}.
\bibitem[{Sch\"afer et~al.(2023a)Sch\"afer, Weiser, Winiwarter, H\"ofle,
  Schmidtlein and Fassnacht}]{Schafer2023a}
\bibinfo{author}{Sch\"afer, J.}, \bibinfo{author}{Weiser, H.},
  \bibinfo{author}{Winiwarter, L.}, \bibinfo{author}{H\"ofle, B.},
  \bibinfo{author}{Schmidtlein, S.}, \bibinfo{author}{Fassnacht, F.E.},
  \bibinfo{year}{2023}a.
\newblock \bibinfo{title}{Generating synthetic laser scanning data of forests
  by combining forest inventory information, a tree point cloud database and an
  open-source laser scanning simulator}.
\newblock \bibinfo{journal}{Forestry: An International Journal of Forest
  Research} \bibinfo{volume}{96}, \bibinfo{pages}{653--671}.
\newblock \URLprefix \url{https://doi.org/10.1093/forestry/cpad006},
  \DOIprefix\doi{10.1093/forestry/cpad006}.
\bibitem[{Sch\"afer et~al.(2023b)Sch\"afer, Winiwarter, Weiser, Novotn\'y,
  H\"ofle, Schmidtlein, Henniger, Krok, Stere\'nczak and
  Fassnacht}]{Schafer2023}
\bibinfo{author}{Sch\"afer, J.}, \bibinfo{author}{Winiwarter, L.},
  \bibinfo{author}{Weiser, H.}, \bibinfo{author}{Novotn\'y, J.},
  \bibinfo{author}{H\"ofle, B.}, \bibinfo{author}{Schmidtlein, S.},
  \bibinfo{author}{Henniger, H.}, \bibinfo{author}{Krok, G.},
  \bibinfo{author}{Stere\'nczak, K.}, \bibinfo{author}{Fassnacht, F.E.},
  \bibinfo{year}{2023}b.
\newblock \bibinfo{title}{Assessing the potential of synthetic and ex situ
  airborne laser scanning and ground plot data to train forest biomass models}.
\newblock \bibinfo{journal}{Forestry: An International Journal of Forest
  Research} \bibinfo{volume}{97}, \bibinfo{pages}{512--530}.
\newblock \URLprefix \url{https://doi.org/10.1093/forestry/cpad061},
  \DOIprefix\doi{10.1093/forestry/cpad061}.
\bibitem[{Schindler et~al.(2024)Schindler, Larysch, Frey, Sheppard, Obladen,
  Kr\"oner, Seifert and Morhart}]{Schindler2024}
\bibinfo{author}{Schindler, Z.}, \bibinfo{author}{Larysch, E.},
  \bibinfo{author}{Frey, J.}, \bibinfo{author}{Sheppard, J.P.},
  \bibinfo{author}{Obladen, N.}, \bibinfo{author}{Kr\"oner, K.},
  \bibinfo{author}{Seifert, T.}, \bibinfo{author}{Morhart, C.},
  \bibinfo{year}{2024}.
\newblock \bibinfo{title}{From {Dawn} to {Dusk}: {High}-{Resolution} {Tree}
  {Shading} {Model} {Based} on {Terrestrial} {LiDAR} {Data}}.
\newblock \bibinfo{journal}{Remote Sensing} \bibinfo{volume}{16},
  \bibinfo{pages}{2189}.
\newblock \URLprefix \url{https://www.mdpi.com/2072-4292/16/12/2189},
  \DOIprefix\doi{10.3390/rs16122189}.
\bibitem[{Schraik et~al.(2023)Schraik, Wang, Hovi and Rautiainen}]{Schraik2023}
\bibinfo{author}{Schraik, D.}, \bibinfo{author}{Wang, D.},
  \bibinfo{author}{Hovi, A.}, \bibinfo{author}{Rautiainen, M.},
  \bibinfo{year}{2023}.
\newblock \bibinfo{title}{Quantifying stand-level clumping of boreal,
  hemiboreal and temperate {European} forest stands using terrestrial laser
  scanning}.
\newblock \bibinfo{journal}{Agricultural and Forest Meteorology}
  \bibinfo{volume}{339}, \bibinfo{pages}{109564}.
\newblock \URLprefix
  \url{https://www.sciencedirect.com/science/article/pii/S0168192323002551},
  \DOIprefix\doi{10.1016/j.agrformet.2023.109564}.
\bibitem[{Sellers et~al.(1997)Sellers, Dickinson, Randall, Betts, Hall, Berry,
  Collatz, Denning, Mooney, Nobre, Sato, Field and
  Henderson-Sellers}]{Sellers1997}
\bibinfo{author}{Sellers, P.J.}, \bibinfo{author}{Dickinson, R.E.},
  \bibinfo{author}{Randall, D.A.}, \bibinfo{author}{Betts, A.K.},
  \bibinfo{author}{Hall, F.G.}, \bibinfo{author}{Berry, J.A.},
  \bibinfo{author}{Collatz, G.J.}, \bibinfo{author}{Denning, A.S.},
  \bibinfo{author}{Mooney, H.A.}, \bibinfo{author}{Nobre, C.A.},
  \bibinfo{author}{Sato, N.}, \bibinfo{author}{Field, C.B.},
  \bibinfo{author}{Henderson-Sellers, A.}, \bibinfo{year}{1997}.
\newblock \bibinfo{title}{Modeling the {Exchanges} of {Energy}, {Water}, and
  {Carbon} {Between} {Continents} and the {Atmosphere}}.
\newblock \bibinfo{journal}{Science} \bibinfo{volume}{275},
  \bibinfo{pages}{502--509}.
\newblock \URLprefix
  \url{https://www.science.org/doi/10.1126/science.275.5299.502},
  \DOIprefix\doi{10.1126/science.275.5299.502}.
\bibitem[{She et~al.(2026)She, Blake, Coomes and Keshav}]{She2026}
\bibinfo{author}{She, Y.}, \bibinfo{author}{Blake, A.},
  \bibinfo{author}{Coomes, D.}, \bibinfo{author}{Keshav, S.},
  \bibinfo{year}{2026}.
\newblock \bibinfo{title}{Scaling {Up} {Forest} {Vision} with {Synthetic}
  {Data}}.
\newblock \bibinfo{journal}{International Journal of Computer Vision}
  \bibinfo{volume}{134}, \bibinfo{pages}{343}.
\newblock \URLprefix \url{https://doi.org/10.1007/s11263-026-02923-y},
  \DOIprefix\doi{10.1007/s11263-026-02923-y}.
\bibitem[{Soma et~al.(2021)Soma, Pimont and Dupuy}]{Soma2021}
\bibinfo{author}{Soma, M.}, \bibinfo{author}{Pimont, F.},
  \bibinfo{author}{Dupuy, J.L.}, \bibinfo{year}{2021}.
\newblock \bibinfo{title}{Sensitivity of voxel-based estimations of leaf area
  density with terrestrial {LiDAR} to vegetation structure and sampling
  limitations: {A} simulation experiment}.
\newblock \bibinfo{journal}{Remote Sensing of Environment}
  \bibinfo{volume}{257}, \bibinfo{pages}{112354}.
\newblock \URLprefix
  \url{https://linkinghub.elsevier.com/retrieve/pii/S0034425721000729},
  \DOIprefix\doi{10.1016/j.rse.2021.112354}.
\bibitem[{Sperlich and Jaksztat(2026)}]{Sperlich2026}
\bibinfo{author}{Sperlich, M.}, \bibinfo{author}{Jaksztat, T.},
  \bibinfo{year}{2026}.
\newblock \bibinfo{title}{{GrowPy} - {A} {3D} {Tree} {Model} {Library}
  {Generator} for {Unreal} {Engine} using {The} {Grove}}.
\newblock \URLprefix \url{https://zenodo.org/doi/10.5281/zenodo.21509857},
  \DOIprefix\doi{10.5281/ZENODO.21509857}.
\bibitem[{Stark et~al.(2012)Stark, Leitold, Wu, Hunter, de~Castilho, Costa,
  McMahon, Parker, Shimabukuro, Lefsky, Keller, Alves, Schietti, Shimabukuro,
  Brand\~ao, Woodcock, Higuchi, de~Camargo, de~Oliveira and
  Saleska}]{Stark2012}
\bibinfo{author}{Stark, S.C.}, \bibinfo{author}{Leitold, V.},
  \bibinfo{author}{Wu, J.L.}, \bibinfo{author}{Hunter, M.O.},
  \bibinfo{author}{de~Castilho, C.V.}, \bibinfo{author}{Costa, F.R.C.},
  \bibinfo{author}{McMahon, S.M.}, \bibinfo{author}{Parker, G.G.},
  \bibinfo{author}{Shimabukuro, M.T.}, \bibinfo{author}{Lefsky, M.A.},
  \bibinfo{author}{Keller, M.}, \bibinfo{author}{Alves, L.F.},
  \bibinfo{author}{Schietti, J.}, \bibinfo{author}{Shimabukuro, Y.E.},
  \bibinfo{author}{Brand\~ao, D.O.}, \bibinfo{author}{Woodcock, T.K.},
  \bibinfo{author}{Higuchi, N.}, \bibinfo{author}{de~Camargo, P.B.},
  \bibinfo{author}{de~Oliveira, R.C.}, \bibinfo{author}{Saleska, S.R.},
  \bibinfo{year}{2012}.
\newblock \bibinfo{title}{Amazon forest carbon dynamics predicted by profiles
  of canopy leaf area and light environment}.
\newblock \bibinfo{journal}{Ecology Letters} \bibinfo{volume}{15},
  \bibinfo{pages}{1406--1414}.
\newblock \URLprefix
  \url{https://onlinelibrary.wiley.com/doi/abs/10.1111/j.1461-0248.2012.01864.x},
  \DOIprefix\doi{10.1111/j.1461-0248.2012.01864.x}.
\bibitem[{Stava et~al.(2014)Stava, Pirk, Kratt, Chen, Mech, Deussen and
  Benes}]{Stava2014}
\bibinfo{author}{Stava, O.}, \bibinfo{author}{Pirk, S.},
  \bibinfo{author}{Kratt, J.}, \bibinfo{author}{Chen, B.},
  \bibinfo{author}{Mech, R.}, \bibinfo{author}{Deussen, O.},
  \bibinfo{author}{Benes, B.}, \bibinfo{year}{2014}.
\newblock \bibinfo{title}{Inverse {Procedural} {Modeling} of {Trees}}.
\newblock \bibinfo{journal}{Computer Graphics Forum} \bibinfo{volume}{33},
  \bibinfo{pages}{118--131}.
\newblock \URLprefix \url{https://doi.org/10.1111/cgf.12282},
  \DOIprefix\doi{10.1111/cgf.12282}.
\bibitem[{Sterba et~al.(2019)Sterba, Dirnberger and Ritter}]{Sterba2019}
\bibinfo{author}{Sterba, H.}, \bibinfo{author}{Dirnberger, G.},
  \bibinfo{author}{Ritter, T.}, \bibinfo{year}{2019}.
\newblock \bibinfo{title}{Vertical {Distribution} of {Leaf} {Area} of
  {European} {Larch} ({Larix} decidua {Mill}.) and {Norway} {Spruce} ({Picea}
  abies ({L}.) {Karst}.) in {Pure} and {Mixed} {Stands}}.
\newblock \bibinfo{journal}{Forests} \bibinfo{volume}{10},
  \bibinfo{pages}{570}.
\newblock \URLprefix \url{https://www.mdpi.com/1999-4907/10/7/570},
  \DOIprefix\doi{10.3390/f10070570}.
\bibitem[{Tesch et~al.(2026)Tesch, K\"uhnhammer, Wagner, Christen, Dormann,
  Frey, Grote, Kattenborn, Sulzer, Wallrabe, Weiler, Werner, Baghbani, Brzozon,
  Comella, Dedden, Dumberger, Frey, Gassilloud, Gerach, G\"oritz, Haberstroh,
  Kl\"uppel, Kremer, Kreuzwieser, Lee, Maack, M\"uller, Prucker, Rajak, R\"uhe,
  Rupitsch, Schack-Kirchner, Scharinger, Shinde, Steinmann, Stock and
  Strack}]{Tesch2026}
\bibinfo{author}{Tesch, J.}, \bibinfo{author}{K\"uhnhammer, K.},
  \bibinfo{author}{Wagner, D.}, \bibinfo{author}{Christen, A.},
  \bibinfo{author}{Dormann, C.}, \bibinfo{author}{Frey, J.},
  \bibinfo{author}{Grote, R.}, \bibinfo{author}{Kattenborn, T.},
  \bibinfo{author}{Sulzer, M.}, \bibinfo{author}{Wallrabe, U.},
  \bibinfo{author}{Weiler, M.}, \bibinfo{author}{Werner, C.},
  \bibinfo{author}{Baghbani, S.}, \bibinfo{author}{Brzozon, J.},
  \bibinfo{author}{Comella, L.M.}, \bibinfo{author}{Dedden, L.},
  \bibinfo{author}{Dumberger, S.}, \bibinfo{author}{Frey, Y.},
  \bibinfo{author}{Gassilloud, M.}, \bibinfo{author}{Gerach, T.},
  \bibinfo{author}{G\"oritz, A.}, \bibinfo{author}{Haberstroh, S.},
  \bibinfo{author}{Kl\"uppel, J.}, \bibinfo{author}{Kremer, L.},
  \bibinfo{author}{Kreuzwieser, J.}, \bibinfo{author}{Lee, H.},
  \bibinfo{author}{Maack, J.}, \bibinfo{author}{M\"uller, J.},
  \bibinfo{author}{Prucker, O.}, \bibinfo{author}{Rajak, S.K.},
  \bibinfo{author}{R\"uhe, J.}, \bibinfo{author}{Rupitsch, S.J.},
  \bibinfo{author}{Schack-Kirchner, H.}, \bibinfo{author}{Scharinger, C.},
  \bibinfo{author}{Shinde, U.}, \bibinfo{author}{Steinmann, T.},
  \bibinfo{author}{Stock, C.}, \bibinfo{author}{Strack, J.},
  \bibinfo{year}{2026}.
\newblock \bibinfo{title}{The {ECOSENSE} forest: a distributed sensor and data
  management system for real-time monitoring of ecosystem processes and
  stresses}.
\newblock \bibinfo{journal}{Geoscientific Instrumentation, Methods and Data
  Systems} \bibinfo{volume}{15}, \bibinfo{pages}{253--272}.
\newblock \URLprefix \url{https://gi.copernicus.org/articles/15/253/2026/},
  \DOIprefix\doi{10.5194/gi-15-253-2026}.
\bibitem[{Thomas et~al.(2019)Thomas, Qi, Deschaud, Marcotegui, Goulette and
  Guibas}]{Thomas2019}
\bibinfo{author}{Thomas, H.}, \bibinfo{author}{Qi, C.R.},
  \bibinfo{author}{Deschaud, J.E.}, \bibinfo{author}{Marcotegui, B.},
  \bibinfo{author}{Goulette, F.}, \bibinfo{author}{Guibas, L.J.},
  \bibinfo{year}{2019}.
\newblock \bibinfo{title}{{KPConv}: {Flexible} and {Deformable} {Convolution}
  for {Point} {Clouds}}.
\newblock \URLprefix \url{http://arxiv.org/abs/1904.08889},
  \DOIprefix\doi{10.48550/arXiv.1904.08889}. \bibinfo{note}{arXiv:1904.08889
  [cs.CV]}.
\bibitem[{Tian et~al.(2021)Tian, Qu and Qi}]{Tian2021}
\bibinfo{author}{Tian, L.}, \bibinfo{author}{Qu, Y.}, \bibinfo{author}{Qi, J.},
  \bibinfo{year}{2021}.
\newblock \bibinfo{title}{Estimation of {Forest} {LAI} {Using} {Discrete}
  {Airborne} {LiDAR}: {A} {Review}}.
\newblock \bibinfo{journal}{Remote Sensing} \bibinfo{volume}{13},
  \bibinfo{pages}{2408}.
\newblock \URLprefix \url{https://www.mdpi.com/2072-4292/13/12/2408},
  \DOIprefix\doi{10.3390/rs13122408}.
\bibitem[{Ussyshkin and Theriault(2011)}]{Ussyshkin2011}
\bibinfo{author}{Ussyshkin, V.}, \bibinfo{author}{Theriault, L.},
  \bibinfo{year}{2011}.
\newblock \bibinfo{title}{Airborne {Lidar}: {Advances} in {Discrete} {Return}
  {Technology} for {3D} {Vegetation} {Mapping}}.
\newblock \bibinfo{journal}{Remote Sensing} \bibinfo{volume}{3},
  \bibinfo{pages}{416--434}.
\newblock \URLprefix \url{https://www.mdpi.com/2072-4292/3/3/416},
  \DOIprefix\doi{10.3390/rs3030416}.
\bibitem[{Vaswani et~al.(2017)Vaswani, Shazeer, Parmar, Uszkoreit, Jones,
  Gomez, Kaiser and Polosukhin}]{Vaswani2017}
\bibinfo{author}{Vaswani, A.}, \bibinfo{author}{Shazeer, N.},
  \bibinfo{author}{Parmar, N.}, \bibinfo{author}{Uszkoreit, J.},
  \bibinfo{author}{Jones, L.}, \bibinfo{author}{Gomez, A.N.},
  \bibinfo{author}{Kaiser, L.}, \bibinfo{author}{Polosukhin, I.},
  \bibinfo{year}{2017}.
\newblock \bibinfo{title}{Attention {Is} {All} {You} {Need}}, in:
  \bibinfo{booktitle}{Advances in {Neural} {Information} {Processing} {Systems}
  30}, \bibinfo{publisher}{Curran Associates, Inc.}
\newblock \URLprefix
  \url{https://proceedings.neurips.cc/paper_files/paper/2017/file/3f5ee243547dee91fbd053c1c4a845aa-Paper.pdf},
  \DOIprefix\doi{10.48550/arXiv.1706.03762}. \bibinfo{note}{arXiv:1706.03762
  [cs.CL]}.
\bibitem[{Verger et~al.(2016)Verger, Filella, Baret and
  Pe\~nuelas}]{Verger2016}
\bibinfo{author}{Verger, A.}, \bibinfo{author}{Filella, I.},
  \bibinfo{author}{Baret, F.}, \bibinfo{author}{Pe\~nuelas, J.},
  \bibinfo{year}{2016}.
\newblock \bibinfo{title}{Vegetation baseline phenology from kilometric global
  {LAI} satellite products}.
\newblock \bibinfo{journal}{Remote Sensing of Environment}
  \bibinfo{volume}{178}, \bibinfo{pages}{1--14}.
\newblock \URLprefix
  \url{https://www.sciencedirect.com/science/article/pii/S0034425716300864},
  \DOIprefix\doi{10.1016/j.rse.2016.02.057}.
\bibitem[{Vincent et~al.(2017)Vincent, Antin, Laurans, Heurtebize, Durrieu,
  Lavalley and Dauzat}]{Vincent2017}
\bibinfo{author}{Vincent, G.}, \bibinfo{author}{Antin, C.},
  \bibinfo{author}{Laurans, M.}, \bibinfo{author}{Heurtebize, J.},
  \bibinfo{author}{Durrieu, S.}, \bibinfo{author}{Lavalley, C.},
  \bibinfo{author}{Dauzat, J.}, \bibinfo{year}{2017}.
\newblock \bibinfo{title}{Mapping plant area index of tropical evergreen forest
  by airborne laser scanning. {A} cross-validation study using {LAI2200}
  optical sensor}.
\newblock \bibinfo{journal}{Remote Sensing of Environment}
  \bibinfo{volume}{198}, \bibinfo{pages}{254--266}.
\newblock \URLprefix
  \url{https://www.sciencedirect.com/science/article/pii/S003442571730233X},
  \DOIprefix\doi{10.1016/j.rse.2017.05.034}.
\bibitem[{Vincent et~al.(2023)Vincent, Verley, Brede, Delaitre, Maurent, Ball,
  Clocher and Barbier}]{Vincent2023}
\bibinfo{author}{Vincent, G.}, \bibinfo{author}{Verley, P.},
  \bibinfo{author}{Brede, B.}, \bibinfo{author}{Delaitre, G.},
  \bibinfo{author}{Maurent, E.}, \bibinfo{author}{Ball, J.},
  \bibinfo{author}{Clocher, I.}, \bibinfo{author}{Barbier, N.},
  \bibinfo{year}{2023}.
\newblock \bibinfo{title}{Multi-sensor airborne lidar requires intercalibration
  for consistent estimation of light attenuation and plant area density}.
\newblock \bibinfo{journal}{Remote Sensing of Environment}
  \bibinfo{volume}{286}, \bibinfo{pages}{113442}.
\newblock \URLprefix
  \url{https://www.sciencedirect.com/science/article/pii/S003442572200548X},
  \DOIprefix\doi{10.1016/j.rse.2022.113442}.
\bibitem[{Weber and Penn(1995)}]{Weber1995}
\bibinfo{author}{Weber, J.}, \bibinfo{author}{Penn, J.}, \bibinfo{year}{1995}.
\newblock \bibinfo{title}{Creation and rendering of realistic trees}, in:
  \bibinfo{booktitle}{Proceedings of the 22nd annual conference on {Computer}
  graphics and interactive techniques}, \bibinfo{publisher}{Association for
  Computing Machinery}, \bibinfo{address}{New York, NY, USA}. pp.
  \bibinfo{pages}{119--128}.
\newblock \URLprefix \url{https://dl.acm.org/doi/10.1145/218380.218427},
  \DOIprefix\doi{10.1145/218380.218427}.
\bibitem[{Wei et~al.(2019)Wei, Fang, Schaaf, He and Chen}]{Wei2019}
\bibinfo{author}{Wei, S.}, \bibinfo{author}{Fang, H.}, \bibinfo{author}{Schaaf,
  C.B.}, \bibinfo{author}{He, L.}, \bibinfo{author}{Chen, J.M.},
  \bibinfo{year}{2019}.
\newblock \bibinfo{title}{Global 500~m clumping index product derived from
  {MODIS} {BRDF} data (2001--2017)}.
\newblock \bibinfo{journal}{Remote Sensing of Environment}
  \bibinfo{volume}{232}, \bibinfo{pages}{111296}.
\newblock \URLprefix
  \url{https://www.sciencedirect.com/science/article/pii/S0034425719303153},
  \DOIprefix\doi{10.1016/j.rse.2019.111296}.
\bibitem[{Weiser and H\"ofle(2026)}]{Weiser2026}
\bibinfo{author}{Weiser, H.}, \bibinfo{author}{H\"ofle, B.},
  \bibinfo{year}{2026}.
\newblock \bibinfo{title}{Advancing vegetation monitoring with virtual laser
  scanning of dynamic scenes ({VLS}-{4D}): {Opportunities}, implementations and
  future perspectives}.
\newblock \bibinfo{journal}{Methods in Ecology and Evolution}
  \bibinfo{volume}{17}, \bibinfo{pages}{33--51}.
\newblock \URLprefix
  \url{https://onlinelibrary.wiley.com/doi/abs/10.1111/2041-210x.70189},
  \DOIprefix\doi{10.1111/2041-210x.70189}.
\bibitem[{Weiser et~al.(2021)Weiser, Winiwarter, Anders, Fassnacht and
  H\"ofle}]{Weiser2021}
\bibinfo{author}{Weiser, H.}, \bibinfo{author}{Winiwarter, L.},
  \bibinfo{author}{Anders, K.}, \bibinfo{author}{Fassnacht, F.E.},
  \bibinfo{author}{H\"ofle, B.}, \bibinfo{year}{2021}.
\newblock \bibinfo{title}{Opaque voxel-based tree models for virtual laser
  scanning in forestry applications}.
\newblock \bibinfo{journal}{Remote Sensing of Environment}
  \bibinfo{volume}{265}, \bibinfo{pages}{112641}.
\newblock \URLprefix
  \url{https://www.sciencedirect.com/science/article/pii/S0034425721003618},
  \DOIprefix\doi{10.1016/j.rse.2021.112641}.
\bibitem[{Weiss et~al.(2004)Weiss, Baret, Smith, Jonckheere and
  Coppin}]{Weiss2004}
\bibinfo{author}{Weiss, M.}, \bibinfo{author}{Baret, F.},
  \bibinfo{author}{Smith, G.J.}, \bibinfo{author}{Jonckheere, I.},
  \bibinfo{author}{Coppin, P.}, \bibinfo{year}{2004}.
\newblock \bibinfo{title}{Review of methods for in situ leaf area index ({LAI})
  determination: {Part} {II}. {Estimation} of {LAI}, errors and sampling}.
\newblock \bibinfo{journal}{Agricultural and Forest Meteorology}
  \bibinfo{volume}{121}, \bibinfo{pages}{37--53}.
\newblock \URLprefix
  \url{https://www.sciencedirect.com/science/article/pii/S0168192303001631},
  \DOIprefix\doi{10.1016/j.agrformet.2003.08.001}.
\bibitem[{Winiwarter et~al.(2022)Winiwarter, Esmor\'is~Pena, Weiser, Anders,
  Mart\'inez~S\'anchez, Searle and H\"ofle}]{Winiwarter2022}
\bibinfo{author}{Winiwarter, L.}, \bibinfo{author}{Esmor\'is~Pena, A.M.},
  \bibinfo{author}{Weiser, H.}, \bibinfo{author}{Anders, K.},
  \bibinfo{author}{Mart\'inez~S\'anchez, J.}, \bibinfo{author}{Searle, M.},
  \bibinfo{author}{H\"ofle, B.}, \bibinfo{year}{2022}.
\newblock \bibinfo{title}{Virtual laser scanning with {HELIOS}++: {A} novel
  take on ray tracing-based simulation of topographic full-waveform {3D} laser
  scanning}.
\newblock \bibinfo{journal}{Remote Sensing of Environment}
  \bibinfo{volume}{269}, \bibinfo{pages}{112772}.
\newblock \URLprefix
  \url{https://www.sciencedirect.com/science/article/pii/S0034425721004922},
  \DOIprefix\doi{10.1016/j.rse.2021.112772}.
\bibitem[{Xiang et~al.(2024)Xiang, Wielgosz, Kontogianni, Peters, Puliti,
  Astrup and Schindler}]{Xiang2024}
\bibinfo{author}{Xiang, B.}, \bibinfo{author}{Wielgosz, M.},
  \bibinfo{author}{Kontogianni, T.}, \bibinfo{author}{Peters, T.},
  \bibinfo{author}{Puliti, S.}, \bibinfo{author}{Astrup, R.},
  \bibinfo{author}{Schindler, K.}, \bibinfo{year}{2024}.
\newblock \bibinfo{title}{Automated forest inventory: {Analysis} of
  high-density airborne {LiDAR} point clouds with {3D} deep learning}.
\newblock \bibinfo{journal}{Remote Sensing of Environment}
  \bibinfo{volume}{305}, \bibinfo{pages}{114078}.
\newblock \URLprefix
  \url{https://www.sciencedirect.com/science/article/pii/S0034425724000890},
  \DOIprefix\doi{10.1016/j.rse.2024.114078}.
\bibitem[{Zahnd et~al.(2023)Zahnd, Arend, Kahmen and Hoch}]{Zahnd2023}
\bibinfo{author}{Zahnd, C.}, \bibinfo{author}{Arend, M.},
  \bibinfo{author}{Kahmen, A.}, \bibinfo{author}{Hoch, G.},
  \bibinfo{year}{2023}.
\newblock \bibinfo{title}{Microclimatic gradients cause phenological variations
  within temperate tree canopies in autumn but not in spring}.
\newblock \bibinfo{journal}{Agricultural and Forest Meteorology}
  \bibinfo{volume}{331}, \bibinfo{pages}{109340}.
\newblock \URLprefix
  \url{https://www.sciencedirect.com/science/article/pii/S0168192323000345},
  \DOIprefix\doi{10.1016/j.agrformet.2023.109340}.
\bibitem[{Zeng et~al.(2026)Zeng, Li, Chen, Miao, Wang and Xiong}]{Zeng2026}
\bibinfo{author}{Zeng, H.D.}, \bibinfo{author}{Li, Y.F.},
  \bibinfo{author}{Chen, J.M.}, \bibinfo{author}{Miao, G.F.},
  \bibinfo{author}{Wang, R.}, \bibinfo{author}{Xiong, J.F.},
  \bibinfo{year}{2026}.
\newblock \bibinfo{title}{Estimating forest leaf area index using discrete
  point clouds from {UAV}-{LiDAR} systems with different canopy penetration
  capacities}.
\newblock \bibinfo{journal}{Remote Sensing of Environment}
  \bibinfo{volume}{344}, \bibinfo{pages}{115512}.
\newblock \URLprefix
  \url{https://www.sciencedirect.com/science/article/pii/S0034425726002828},
  \DOIprefix\doi{10.1016/j.rse.2026.115512}.
\bibitem[{Zheng and Moskal(2009)}]{Zheng2009}
\bibinfo{author}{Zheng, G.}, \bibinfo{author}{Moskal, L.M.},
  \bibinfo{year}{2009}.
\newblock \bibinfo{title}{Retrieving {Leaf} {Area} {Index} ({LAI}) {Using}
  {Remote} {Sensing}: {Theories}, {Methods} and {Sensors}}.
\newblock \bibinfo{journal}{Sensors} \bibinfo{volume}{9},
  \bibinfo{pages}{2719--2745}.
\newblock \URLprefix \url{https://www.mdpi.com/1424-8220/9/4/2719},
  \DOIprefix\doi{10.3390/s90402719}.
\bibitem[{Zhu et~al.(2020)Zhu, Liu, Skidmore, Premier and Heurich}]{Zhu2020}
\bibinfo{author}{Zhu, X.}, \bibinfo{author}{Liu, J.},
  \bibinfo{author}{Skidmore, A.K.}, \bibinfo{author}{Premier, J.},
  \bibinfo{author}{Heurich, M.}, \bibinfo{year}{2020}.
\newblock \bibinfo{title}{A voxel matching method for effective leaf area index
  estimation in temperate deciduous forests from leaf-on and leaf-off airborne
  {LiDAR} data}.
\newblock \bibinfo{journal}{Remote Sensing of Environment}
  \bibinfo{volume}{240}, \bibinfo{pages}{111696}.
\newblock \URLprefix
  \url{https://www.sciencedirect.com/science/article/pii/S0034425720300651},
  \DOIprefix\doi{10.1016/j.rse.2020.111696}.
\bibitem[{Zou et~al.(2018)Zou, Leng, Hou, Zhong, Chen, Mai, Qian and
  Zuo}]{Zou2018}
\bibinfo{author}{Zou, J.}, \bibinfo{author}{Leng, P.}, \bibinfo{author}{Hou,
  W.}, \bibinfo{author}{Zhong, P.}, \bibinfo{author}{Chen, L.},
  \bibinfo{author}{Mai, C.}, \bibinfo{author}{Qian, Y.}, \bibinfo{author}{Zuo,
  Y.}, \bibinfo{year}{2018}.
\newblock \bibinfo{title}{Evaluating {Two} {Optical} {Methods} of
  {Woody}-to-{Total} {Area} {Ratio} with {Destructive} {Measurements} at {Five}
  {Larix} gmelinii {Rupr}. {Forest} {Plots} in {China}}.
\newblock \bibinfo{journal}{Forests} \bibinfo{volume}{9}, \bibinfo{pages}{746}.
\newblock \URLprefix \url{https://www.mdpi.com/1999-4907/9/12/746},
  \DOIprefix\doi{10.3390/f9120746}.

\end{thebibliography}
